\documentclass{article}

\usepackage{microtype}
\usepackage{graphicx}
\usepackage{subcaption}
\usepackage{booktabs} % for professional tables
\usepackage{multirow}
\usepackage{xurl}
\usepackage{stfloats}
\AtBeginDocument{%
  \setlength{\abovedisplayskip}{5pt plus 2pt minus 2pt}%
  \setlength{\belowdisplayskip}{5pt plus 2pt minus 2pt}%
  \setlength{\abovedisplayshortskip}{3pt plus 1pt minus 1pt}%
  \setlength{\belowdisplayshortskip}{3pt plus 1pt minus 1pt}%
}

\usepackage{hyperref}

\usepackage[preprint]{icml2026}
\hypersetup{pdfsubject={Preprint}}

\usepackage{amsmath}
\usepackage{amssymb}
\usepackage{mathtools}
\usepackage{amsthm}

\usepackage[capitalize,noabbrev]{cleveref}

\theoremstyle{plain}
\newtheorem{theorem}{Theorem}[section]

\theoremstyle{definition}

\theoremstyle{remark}

\usepackage[textsize=tiny]{todonotes}

\icmltitlerunning{B-TreeWM: A Watermark for LLM-Based Structured Decision Models}

\begin{document}

\twocolumn[
  \icmltitle{B-TreeWM: A Watermark for LLM-Based Structured Decision Models}

  \begin{icmlauthorlist}
    \icmlauthor{Sirui He}{xmum}
    \icmlauthor{Yuzhe Wang}{xmum}
    \icmlauthor{Chi Zhang}{nus}
  \end{icmlauthorlist}

  \icmlaffiliation{xmum}{School of Computing and Data Science, Xiamen University Malaysia}
  \icmlaffiliation{nus}{Department of Mathematics, National University of Singapore}

  \icmlcorrespondingauthor{Chi Zhang}{czhang24@nus.edu.sg}

  \icmlkeywords{Machine Learning, Watermarking, Structured Decision Models}

  \vskip 0.3in
]

\makeatletter
\g@addto@macro\icmlcorrespondingauthor@text{. Emails: Sirui He \textless{}swe.hesirui@gmail.com\textgreater{}, Yuzhe Wang \textless{}wang.yuzhe006@gmail.com\textgreater{}}
\makeatother
\printAffiliationsAndNotice{}

\begin{abstract}
Structured Decision Models (SDMs) evaluate multiple schema-constrained sub-problems in a single forward pass to emit compact discrete decision tuples. Existing text, trajectory, and classifier watermarks fail in this setting because single-pass tuples lack sequential token length, stateless gateways reorder or truncate sub-problem logs, and uncoordinated label flips violate domain rules. Watermark capacity in SDMs instead lies in near-tie decision margins and topological constraint frustration. We introduce \textsc{B-TreeWM}, a boundary-conditioned watermarking framework that preserves relational constraints over tree factor graphs. A key-blind min-marginal sweep computes the clean constrained optimum, isolates boundary nodes, and short-circuits confident queries. On remaining boundary traffic, Joint Key Decoding executes exact tree dynamic programming inside a pointwise $\epsilon$-trust region over factorizable node-local SimHash contexts, paired with exact binomial tests for passive auditing and active probing. Across three constrained decision benchmarks, \textsc{B-TreeWM} outperforms constraint-aware baselines with $1.000$ passive detection power and up to $10^7\times$ stronger median $p$-values at sub-millisecond latency, with zero schema violations and zero high-confidence accuracy loss. On SGD multi-bit attribution, it further maintains full presence detection through $32$ bits and cuts bit error rates by over $10\times$.
\end{abstract}

\section{Introduction}
Structured Decision Models (SDMs), such as Microsoft-Decision-1~\cite{microsoft2026} and Laya~\cite{laya2026}, power latency-critical enterprise routing, content moderation, and dialogue state tracking. Unlike autoregressive language models that emit free-form text over many decoding steps, an SDM evaluates $K$ predefined sub-problems in one forward pass to return a compact tuple of typed decisions. Because these models encode proprietary heuristics and calibrated training data, model owners require output watermarking to verify provenance under unauthorized API proxy resale and log redistribution~\cite{tramer_stealing_2016}, rather than surrogate model distillation.

Existing watermarks succeed in their native domains, yet fail on SDMs for three structural reasons. Autoregressive text watermarks~\cite{kirchenbauer_watermark_2024, kuditipudi_robust_2024, dathathri_scalable_2024} accumulate green-list bias over long token sequences, whereas an SDM emits one tuple without sequential token length. Agent trajectory watermarks~\cite{an_sequential_2026, huang_agentmark_2026} condition keys on Markovian action histories, whereas enterprise gateways process stateless requests that reorder, drop, or truncate sub-problems. Classification watermarks~\cite{szyller_dawn_2021} perturb labels independently per output. When a dialogue intent is paired with incompatible slot values, independent flips yield up to $39.7\%$ illegal configurations that degrade utility and vanish under consistency repair. Single-pass SDMs violate all three assumptions.

Watermark capacity must come from decision geometry. Signals can be embedded within a strict regret budget $\epsilon$ whenever candidate labels have nearly tied calibrated posteriors, or when relational edges force globally valid tuples into near-ties despite locally sharp marginals where per-node entropy gating finds none. Binding each sub-problem to its local context preserves verification across gateway reordering and partial logging.

Building on this observation, we introduce \emph{Boundary-Conditioned Tree Watermarking} (\textsc{B-TreeWM}), a watermarking framework over tree factor graphs (\Cref{fig:method_architecture}). Each sub-problem derives its pseudorandom green list from a node-local context hashed via canonicalized SimHash~\cite{charikar_similarity_2002}, so per-node auditability never depends on sibling retention. A key-blind min-marginal sweep computes the clean constrained optimum and short-circuits roughly $90\%$ of confident queries without touching the secret key. On remaining boundary traffic, Joint Key Decoding (JKD) runs exact tree dynamic programming inside the $\epsilon$-trust region to maximize green hits under a hard regret wall, paired with exact binomial tests for passive auditing and active boundary probing.

Unlike prior lattice watermarks~\cite{venugopal_watermarking_2011} that lack pointwise regret control, or API~\cite{szyller_dawn_2021} and trajectory schemes~\cite{an_sequential_2026} that rely on ad-hoc repairs or unbroken histories, \textsc{B-TreeWM} unifies exact schema invariance, hard worst-case regret bounds, and linear $oK$ truncation retention under sub-problem survival rate $o$. Across SGD, Aegis 2.0, and LLMSQL, \textsc{B-TreeWM} outperforms all six constraint-aware baselines with $1.000$ passive detection power and up to $10^7\times$ stronger median $p$-values, with zero schema violations, zero high-confidence accuracy loss, $0.99$--$1.00$ active probing AUC, and under $0.07\%$ latency overhead.

Our contributions are threefold:
\begin{itemize}\setlength{\itemsep}{1pt}\setlength{\parskip}{0pt}\setlength{\topsep}{2pt}
    \item \textbf{Margin and Frustration Formulation:} We formalize watermarking for SDMs and prove that near-tie margins and constraint frustration supply capacity where sequential entropy vanishes (\Cref{sec:prelim,thm:constructive}).
    \item \textbf{Schema-Invariant Joint Key Decoding:} We pair factorizable node contexts, key-blind min-marginal screening, and exact tree dynamic programming to guarantee schema invariance, a hard regret wall, and linear $oK$ retention (\Cref{sec:method}).
    \item \textbf{Dual-Track Auditing and Multi-Bit Attribution:} We establish exact binomial passive and active tests alongside a payload-invariant multi-bit extension, and validate detection, utility isolation, and runtime gains (\Cref{sec:verification,sec:multibit_method,sec:experiments}).
\end{itemize}

\section{Related Work}

\paragraph{Autoregressive Text Watermarking.}
Generative text watermarks perturb output token distributions during decoding~\cite{zhao_watermarking_2024}. \textsc{KGW}~\cite{kirchenbauer_watermark_2024} introduced green--red logit biasing detected via a one-proportion $z$-test. Subsequent work improved distortion-freeness and selectivity: \textsc{Exp-Edit} (also instantiated with Gumbel-Max)~\cite{kuditipudi_robust_2024} and \textsc{SynthID-Text}~\cite{dathathri_scalable_2024} apply pseudorandom transforms and tournament selection, \textsc{SWEET}~\cite{lee_who_2024} restricts biasing to high-entropy tokens, and \textsc{SemStamp}~\cite{hou_semstamp_2024} with \textsc{SIR}~\cite{liu_semantic_2024} enforce semantic invariance in embedding space. All such schemes accumulate bias over autoregressive token spans, whereas SDMs evaluate sub-problems in one pass.

\paragraph{Discrete Action and Agent Trajectory Watermarking.}
For autonomous agents, \textsc{SeqWM}~\cite{an_sequential_2026} embeds multi-channel partitions conditioned on sliding temporal windows of past actions, \textsc{AgentMark}~\cite{huang_agentmark_2026} performs utility-preserving sampling over planning spaces, and \textsc{AgentWM}~\cite{wang_protecting_2026} exploits semantic equivalence across tool-call chains. Policy watermarks in reinforcement learning similarly perturb actions on low-impact trajectory states~\cite{chen_temporal_2021, behzadan_sequential_2019}. These designs presuppose ordered trajectories and cross-step memory, which break when stateless SDM gateways permute, drop, or truncate sub-problems.

\paragraph{Classification, Boundary Fingerprinting, and Structured Prediction.}
In single-label APIs, \textsc{DAWN}~\cite{szyller_dawn_2021} flips hard labels on pseudorandom trigger queries to detect model theft, while \textsc{PRADA}~\cite{juuti_prada_2019} detects anomalous extraction queries, and \textsc{AFS}~\cite{le_merrer_adversarial_2020}, \textsc{IPGuard}~\cite{cao_ipguard_2020}, and \textsc{MEA-Defender}~\cite{lv_mea-defender_2024} fingerprint or perturb isolated class posteriors. Extending isolated perturbations to multi-head SDMs violates relational schemas unless coupled with global feasibility. Early \textsc{Lattice Watermarking}~\cite{venugopal_watermarking_2011} embedded signals into phrase-based search lattices without pointwise regret control; \textsc{B-TreeWM} combines factorizable node hashing with exact tree dynamic programming inside an $\epsilon$-trust region to guarantee schema compliance and bounded regret.

\section{Preliminaries and Problem Formulation}
\label{sec:prelim}

\subsection{SDMs under Relational Constraints}
\label{sec:prelim_sdm}

Let $\mathcal{S}$ denote the input state space and $\mathcal{Q}$ denote the sub-problem query space. An SDM parameterized by $\theta$ is a deterministic mapping $f_\theta: \mathcal{S} \times \mathcal{Q}^K \to \prod_{k=1}^K \Delta(\mathcal{Y}_k)$ that concurrently evaluates $K$ sub-problems $\mathbf{q} = (q_1, \dots, q_K)$ under state $s \in \mathcal{S}$:
\begin{equation}
    f_\theta(s, \mathbf{q}) = \big( p_1(\cdot \mid s, q_1), \dots, p_K(\cdot \mid s, q_K) \big),
\end{equation}
where $\mathcal{Y}_k$ is the finite action space of sub-problem $k$ with cardinality $n_k = |\mathcal{Y}_k| \ge 2$, and $p_k \in \Delta(\mathcal{Y}_k)$ is the calibrated posterior~\cite{guo_calibration_2017, blasiok_unifying_2023}.

Domain dependencies and mutual-exclusivity rules over the product action space $\mathcal{Y} = \prod_{k=1}^K \mathcal{Y}_k$ are represented by a tree-structured factor graph $\mathcal{G} = (\mathcal{V}, \mathcal{E})$~\cite{kschischang_factor_2001}. The feasible decision set is
\begin{equation}
    \mathcal{C} = \left\{ \mathbf{y} = (y_1, \dots, y_K) \in \mathcal{Y} : \prod_{(j,k) \in \mathcal{E}} \psi_{jk}(y_j, y_k) = 1 \right\},
\end{equation}
where $\psi_{jk}: \mathcal{Y}_j \times \mathcal{Y}_k \to \{0, 1\}$ is the pairwise compatibility indicator on edge $(j,k)$. Any configuration $\mathbf{y} \notin \mathcal{C}$ is illegal.

\subsection{Decision Regret and \texorpdfstring{$\epsilon$}{epsilon}-Trust Regions}
\label{sec:prelim_regret}

Relative to the model's clean posterior, the coordinate-wise regret of selecting $y_k \in \mathcal{Y}_k$ on sub-problem $k \in [K]$ is
\begin{equation}
    r_k(y_k) = \max_{y' \in \mathcal{Y}_k} p_k(y') - p_k(y_k),
\end{equation}
and the aggregate request-level regret of a joint configuration $\mathbf{y} \in \mathcal{Y}$ is strictly additive: $R(\mathbf{y}) = \sum_{k=1}^K r_k(y_k)$. The clean constrained optimum minimizes aggregate regret over $\mathcal{C}$:
\begin{equation}
    \mathbf{y}^\circ = \arg\min_{\mathbf{y} \in \mathcal{C}} R(\mathbf{y}),
\end{equation}
with constrained decision margin $\Delta_{\mathcal{C}} = \min_{\mathbf{y} \in \mathcal{C} \setminus \{\mathbf{y}^\circ\}} (R(\mathbf{y}) - R(\mathbf{y}^\circ))$. Given a per-request regret budget $\epsilon > 0$, the \emph{$\epsilon$-trust region} is
\begin{equation}
    \mathcal{F}_\epsilon(s, \mathbf{q}) = \left\{ \mathbf{y} \in \mathcal{C} : R(\mathbf{y}) \le R(\mathbf{y}^\circ) + \epsilon \right\}.
    \label{eq:trust_region}
\end{equation}
By construction, $\mathcal{F}_\epsilon$ depends solely on the clean posterior $\mathbf{p}$, feasible set $\mathcal{C}$, and budget $\epsilon$, independent of any secret key. Watermark capacity exists whenever $|\mathcal{F}_\epsilon| \ge 2$, arising from single-node posterior ambiguity ($p_{k,(1)} - p_{k,(2)} \le \epsilon$) or constraint frustration~\cite{mezard_information_2009}, where the unconstrained optimum $\mathbf{y}^* \notin \mathcal{C}$ induces near-ties among feasible tuples.

\subsection{Threat Model and Design Objectives}
\label{sec:problem_formulation}

We consider a model owner serving a proprietary SDM $f_\theta$ behind a discrete decision API. An adversary proxies the API or redistributes logged outputs $\hat{\mathbf{y}}$~\cite{tramer_stealing_2016}. The adversary or network gateway may permute or drop requests, truncate individual sub-problem fields from logs, or apply a consistency-repair filter $A: \mathcal{Y} \to \mathcal{C}$ mapping illegal tuples to $\arg\min_{\mathbf{y}' \in \mathcal{C}} R(\mathbf{y}')$. The owner audits with private key $\kappa$, either passively inspecting captured logs or actively probing a suspect endpoint~\cite{szyller_dawn_2021, cao_ipguard_2020}. An admissible SDM watermark must satisfy four criteria:
\begin{enumerate}\setlength{\itemsep}{1pt}\setlength{\parskip}{0pt}\setlength{\topsep}{2pt}
    \item \textbf{Strict Schema Invariance.} Every output satisfies $\hat{\mathbf{y}} \in \mathcal{C}$, so repair leaves it unchanged: $A(\hat{\mathbf{y}}) \equiv \hat{\mathbf{y}}$.
    \item \textbf{Pointwise Hard Regret Wall.} Every output satisfies $R(\hat{\mathbf{y}}) - R(\mathbf{y}^\circ) \le \epsilon$, with zero flips whenever $\Delta_{\mathcal{C}} > \epsilon$.
    \item \textbf{Stateless Truncation Resilience.} Surviving sub-problems remain independently verifiable without cross-request histories or complete $K$-tuple retention.
    \item \textbf{Exact Statistical Soundness.} Under the null hypothesis $H_0$ (a suspect independent of $\kappa$), verification yields an exact, non-asymptotic super-uniform $p$-value~\cite{casella_statistical_2024}.
\end{enumerate}

\section{The \textsc{B-TreeWM} Framework}
\label{sec:method}

\begin{figure*}[t]
\centering
\includegraphics[width=\linewidth]{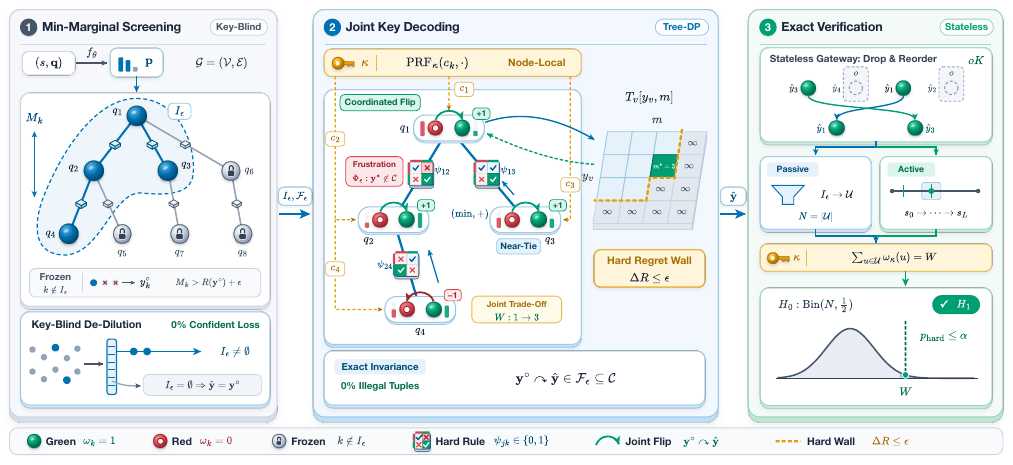}
\caption{\textbf{\textsc{B-TreeWM} embeds schema-invariant watermarks inside a hard $\epsilon$-trust region.}
(1)~Key-blind min-marginal screening ($M_k$) isolates informative nodes $I_\epsilon$, locks $k \notin I_\epsilon$ to $y_k^\circ$ on intact edges, and short-circuits confident queries ($I_\epsilon = \emptyset$).
(2)~Joint Key Decoding derives Red ($\omega_k=0$) and Green ($\omega_k=1$) states via node-local contexts $c_k$; each edge's $2\times 2$ hard-rule tile $\psi_{jk}\in\{0,1\}$ (rows/columns: Red, Green; $\checkmark$ legal, $\times$ forbidden) captures constraint frustration ($\Phi_\epsilon$) and guides $(\min,+)$ Tree-DP on $T_v[y_v, m]$ behind the regret wall ($\Delta R \le \epsilon$) for coordinated trade-offs ($W: 1 \to 3$).
(3)~Stateless verification survives truncation ($oK$) and reordering, testing keyed tallies $W$ against $H_0:\mathrm{Bin}(N,\tfrac{1}{2})$.}
\label{fig:method_architecture}
\end{figure*}

Given state $s$, sub-problems $\mathbf{q} = (q_1, \dots, q_K)$, calibrated posteriors $\mathbf{p}$, factor tree $\mathcal{G}$, secret key $\kappa$, and regret budget $\epsilon > 0$, \textsc{B-TreeWM} outputs a feasible watermarked tuple $\hat{\mathbf{y}} \in \mathcal{F}_\epsilon(s, \mathbf{q})$ (\Cref{fig:method_architecture}). The pipeline pairs factorizable node-local contexts with key-blind min-marginal screening and exact tree dynamic programming (\Cref{sec:jkd}), followed by dual-track exact hypothesis testing (\Cref{sec:verification}). Although structured SDM schemas are predominantly trees or forests (all four benchmarks in our evaluation are acyclic trees), localized constraint cycles can be eliminated by clustering each cycle into a single compound variable via junction-tree decomposition~\cite{kschischang_factor_2001, lauritzen_local_1988}, after which the same exact tree dynamic program applies unaltered.

\subsection{Boundary-Conditioned Joint Key Decoding}
\label{sec:jkd}

\paragraph{Factorizable Node-Local Contexts.}
Because gateways reorder, drop, and partially truncate sub-problem fields, conditioning a node's watermark key on parent decisions or full $K$-tuples causes cascading verification failure whenever any sibling field is missing. To make every sub-problem independently auditable, \textsc{B-TreeWM} hashes lowercased word unigrams and bigrams of the canonicalized state text $s$ into a public $b$-bit SimHash bucket $b(s) \in \{0,1\}^b$ ($b=20$)~\cite{charikar_similarity_2002}. Each sub-problem $k \in [K]$ binds strictly to node-local context $c_k = (b(s), \mathrm{id}(q_k))$ and derives binary green-list indicators $\omega_k(y) = \mathrm{PRF}_\kappa(c_k, y) \in \{0, 1\}$ via length-prefixed, domain-separated HMAC-SHA256~\cite{bellare_keying_1996} (eliminating concatenation collisions across variable-length IDs and labels). Because sibling and ancestor decisions never enter $c_k$, surviving nodes stay auditable under partial logs.

\paragraph{Key-Blind Min-Marginal Screening.}
Evaluating secret keys and running combinatorial optimization on confident queries wastes compute and forces passive audits to test uninformative traffic. Before invoking $\mathrm{PRF}_\kappa$, \textsc{B-TreeWM} performs a single upward-downward min-sum sweep over factor tree $\mathcal{G}$ to obtain the clean constrained optimum $(R(\mathbf{y}^\circ), \mathbf{y}^\circ)$ and exact per-node min-marginals
\begin{equation}
    M_k(y) = \min_{\mathbf{y} \in \mathcal{C} : y_k = y} R(\mathbf{y}) = U_k(y) + D_k(y)
    \label{eq:min_marginals}
\end{equation}
in $O(\sum_{(u,v)\in\mathcal{E}} n_u n_v)$ time, where $U_k(y)$ aggregates optimal subtree regrets bottom-up and $D_k(y)$ propagates complementary outside-subtree regrets top-down across parent and sibling messages. From~\eqref{eq:min_marginals}, the key-independent \emph{informative node set} follows in closed form:
\begin{equation}
\begin{split}
    I_\epsilon(s,\mathbf{q}) = \big\{k \in [K] :\; &\big|\{y \in \mathcal{Y}_k : \\
    &M_k(y) - R(\mathbf{y}^\circ) \le \epsilon\}\big| \ge 2\big\}.
\end{split}
\label{eq:info_nodes}
\end{equation}
Whenever $I_\epsilon(s, \mathbf{q}) = \emptyset$, the trust region $\mathcal{F}_\epsilon(s, \mathbf{q})$ collapses to the singleton $\{\mathbf{y}^\circ\}$, so \textsc{B-TreeWM} short-circuits immediately and returns $\hat{\mathbf{y}} = \mathbf{y}^\circ$ without touching $\kappa$. This fast path bypasses keyed decoding on roughly $90\%$ of queries.

\begin{table*}[t]
\centering
\caption{Main comparison across three constrained SDM domains at a matched $0.50\text{ pp}$ validation accuracy budget ($J=16$, $\alpha = 10^{-6}$). All methods emit $0.0\%$ illegal configurations with zero null false positives. Confident Loss reports the share (\%) of accuracy drop on high-confidence traffic ($\Delta_{\mathcal{C}} > 0.25$) at both $0.50\text{ pp}$ and $1.00\text{ pp}$ budgets; Trunc.\ ($o{=}0.2$) reports power (median $p$) when $80\%$ of sub-problems are dropped.}
\label{tab:main_results}
\small
\setlength{\tabcolsep}{3.6pt}
\resizebox{0.89\textwidth}{!}{%
\begin{tabular}{@{}llcccccc@{}}
\toprule
Domain ($K$, $G^*$) & Method & $\Delta\text{Acc}$ (pp) $\uparrow$ & Power $\uparrow$ & Median $p$ $\downarrow$ & Max $\Delta R$ $\downarrow$ & Confident Loss (0.5 / 1.0\,pp) $\downarrow$ & Trunc.\ $o{=}0.2$: Power (Med.\ $p$) $\uparrow$ \\
\midrule
\multirow{7}{*}{\textbf{SGD} ($K{\in}[2,6]$, $424$)}
 & \textbf{\textsc{B-TreeWM}} ($\epsilon{=}0.175$) & $-0.36$ & \textbf{1.000} & \textbf{8.55e-36} & \textbf{0.175} & \textbf{0.0 / 0.0} & \textbf{0.886} (\textbf{2.31e-9}) \\
 & \textsc{DAWN} & $-0.35$ & 1.000 & 1.12e-28 & 0.565 & 0.0 / 11.9 & 0.586 (3.46e-7) \\
 & \textsc{KGW} & $-0.27$ & 1.000 & 9.96e-27 & 0.905 & 7.3 / 35.7 & 0.552 (5.50e-7) \\
 & \textsc{SWEET} & $-0.26$ & 1.000 & 1.08e-26 & 0.905 & 7.4 / 36.6 & 0.546 (4.84e-7) \\
 & \textsc{SeqWM} & $-0.42$ & 1.000 & 1.97e-23 & 4.661 & 30.2 / 38.0 & 0.406 (2.87e-6) \\
 & \textsc{Gumbel-Max} & $-0.33$ & 1.000 & 4.12e-19 & 1.055 & 17.5 / 31.9 & 0.260 (2.77e-5) \\
 & \textsc{SynthID-Text} & \textbf{$-0.18$} & 0.998 & 3.08e-15 & 0.841 & 12.2 / 30.9 & 0.000 (2.27e-1) \\
\midrule
\multirow{7}{*}{\textbf{Aegis 2.0} ($K{=}3$, $2{,}109$)}
 & \textbf{\textsc{B-TreeWM}} ($\epsilon{=}0.175$) & $-0.24$ & \textbf{1.000} & 2.48e-41 & \textbf{0.175} & \textbf{0.0 / 0.0} & \textbf{0.950} (\textbf{5.25e-10}) \\
 & \textsc{DAWN} & $-0.47$ & 1.000 & \textbf{1.59e-41} & 0.423 & 0.0 / 10.4 & 0.907 (8.09e-10) \\
 & \textsc{SWEET} & $-0.39$ & 1.000 & 9.41e-37 & 0.819 & 23.9 / 37.6 & 0.873 (5.36e-9) \\
 & \textsc{SeqWM} & \textbf{$-0.10$} & 1.000 & 2.13e-33 & 1.999 & 21.4 / 39.2 & 0.280 (1.90e-5) \\
 & \textsc{KGW} & $-0.21$ & 1.000 & 4.09e-31 & 0.666 & 18.6 / 36.8 & 0.663 (1.22e-7) \\
 & \textsc{Gumbel-Max} & $-0.25$ & 1.000 & 1.59e-22 & 0.975 & 13.7 / 24.3 & 0.410 (2.50e-6) \\
 & \textsc{SynthID-Text} & $-0.21$ & 1.000 & 6.01e-17 & 0.639 & 10.0 / 16.9 & 0.000 (3.13e-1) \\
\midrule
\multirow{6}{*}{\textbf{LLMSQL} ($K{=}8$, $345$)}
 & \textbf{\textsc{B-TreeWM}} ($\epsilon{=}0.125$) & $-0.49$ & \textbf{1.000} & \textbf{1.66e-18} & \textbf{0.125} & \textbf{0.0 / 0.0} & \textbf{0.186} (\textbf{3.44e-5}) \\
 & \textsc{DAWN} & $-0.35$ & 1.000 & 1.21e-14 & 0.339 & 0.0 / 6.5 & 0.058 (7.57e-4) \\
 & \textsc{Gumbel-Max} & $-0.36$ & 0.950 & 9.49e-12 & 0.515 & 0.5 / 9.1 & 0.040 (1.63e-3) \\
 & \textsc{SeqWM} & \textbf{$-0.33$} & 0.806 & 1.25e-8 & 2.535 & 2.0 / 14.6 & 0.000 (3.44e-1) \\
 & \textsc{KGW} & $-0.46$ & 0.806 & 1.71e-8 & 0.687 & 16.8 / 45.0 & 0.016 (8.25e-3) \\
 & \textsc{SWEET} & $-0.47$ & 0.740 & 5.24e-8 & 0.687 & 16.6 / 46.1 & 0.004 (1.13e-2) \\
\bottomrule
\end{tabular}%
}
\end{table*}

\paragraph{Exact Tree-DP for Joint Key Decoding.}
One natural alternative to global optimization is greedy sequential chaining along the tree, or single-node flips around $\mathbf{y}^\circ$. However, greedy root decisions can force downstream child violations that multiply regret far beyond $\epsilon$ (\Cref{app:seq_counterexample}), while single-node flips miss coordinated multi-node swaps across incompatible edges. When $I_\epsilon(s, \mathbf{q}) \neq \emptyset$, JKD solves the exact joint objective inside $\mathcal{F}_\epsilon(s, \mathbf{q})$:
\begin{equation}
    \hat{\mathbf{y}} \in \arg\max_{\mathbf{y} \in \mathcal{F}_\epsilon(s,\mathbf{q})} W_\kappa(\mathbf{y}), \qquad W_\kappa(\mathbf{y}) = \sum_{k=1}^K \omega_k(y_k),
    \label{eq:jkd_obj}
\end{equation}
breaking ties by minimum regret $R(\mathbf{y})$ and deterministic lexicographic order. Rooting $\mathcal{G}$ at $r$, let $T_v[y_v, m]$ denote the minimum regret over the subtree at $v$ when $v$ selects $y_v \in \mathcal{Y}_v$ and accrues $m \in \{0, \dots, K\}$ green hits, initialized as $T_v[y_v, \omega_v(y_v)] = r_v(y_v)$ (and $+\infty$ elsewhere). For each child $u \in \mathrm{ch}(v)$, projecting compatible child tables onto parent labels yields $B_u[y_v, m] = \min_{y_u : \psi_{vu}(y_v, y_u)=1} T_u[y_u, m]$, and folding children into $v$ computes the min-plus convolution:
\begin{equation}
    T_v^{\mathrm{new}}[y_v, m] = \min_{m_1 + m_2 = m} \big( T_v[y_v, m_1] + B_u[y_v, m_2] \big).
    \label{eq:tree_dp}
\end{equation}
At root $r$, selecting the maximum feasible green count $m^* = \max\{ m : \min_{y_r} T_r[y_r, m] \le R(\mathbf{y}^\circ) + \epsilon \}$ and backtracking top-down recovers $\hat{\mathbf{y}}$ (\Cref{alg:jkd}, \Cref{app:method_details}). Keyed decoding runs in $O(K^2 \sum_{(u,v)\in\mathcal{E}} n_u n_v)$ worst-case time; using $2^{-40}$ fixed-point regret arithmetic makes sums order-independent across traversal orders and resolves $(m^*, R_{\min})$ ties deterministically in lexicographic node order for bit-exact embedding--audit consistency.

\begin{theorem}[Constructive Guarantees and Frustration Capacity]
\label{thm:constructive}
For any posteriors $\mathbf{p}$, feasible set $\mathcal{C}$ over tree factor graph $\mathcal{G}$, secret key $\kappa$, and regret budget $\epsilon > 0$, \textnormal{\textsc{B-TreeWM}} guarantees three assumption-free properties:
\begin{enumerate}\setlength{\itemsep}{1pt}\setlength{\parskip}{0pt}\setlength{\topsep}{2pt}
    \item \textbf{Schema Invariance.} $\hat{\mathbf{y}} \in \mathcal{C}$ everywhere, so $\hat{\mathbf{y}}$ is an exact fixed point under consistency repair: $A(\hat{\mathbf{y}}) \equiv \hat{\mathbf{y}}$.
    \item \textbf{Pointwise Hard Regret Wall.} Every request satisfies $R(\hat{\mathbf{y}}) - R(\mathbf{y}^\circ) \le \epsilon$, with expected regret $\mathbb{E}[R(\hat{\mathbf{y}}) - R(\mathbf{y}^\circ)] \le \epsilon \Pr(|\mathcal{F}_\epsilon| \ge 2)$. Whenever $\Delta_{\mathcal{C}} > \epsilon$, $\hat{\mathbf{y}} = \mathbf{y}^\circ$ identically (zero flips on confident traffic).
    \item \textbf{Constraint Frustration Capacity.} The frustration event $\Phi_\epsilon = \{ |\mathcal{F}_\epsilon| \ge 2 \text{ and } \forall k \in [K],\, r_k^{(2)} > \epsilon \}$, where $r_k^{(2)}$ denotes node $k$'s second-smallest local regret, has positive probability whenever constraints induce near-ties across multiple globally valid tuples despite confident local marginals, which single-node gating misses.
\end{enumerate}
\end{theorem}
The proof of \Cref{thm:constructive} appears in \Cref{app:method_details}. Note that \Cref{thm:constructive} establishes exact regret bounds relative to the model's own calibrated posteriors without requiring conditional in-band calibration assumptions; we examine the empirical relationship between posterior calibration and downstream label accuracy in \Cref{sec:ablations}.

\subsection{Dual-Track Exact Verification}
\label{sec:verification}

\paragraph{Track A: Owner-Informed Passive Auditing.}
Unscreened log testing dilutes green-hit rates toward $1/2$ because most production requests have $|\mathcal{F}_\epsilon| = 1$. Using its clean model, the owner restricts evaluation to key-independent informative nodes $I_\epsilon(s, \mathbf{q})$ from~\eqref{eq:info_nodes} (or, for cross-method parity without sharing internal decoders, universal capacity screening over $J$ auxiliary keys $\{\tilde{\kappa}_j\}_{j=1}^J \perp \kappa$, retaining node $k$ iff its decoded label varies across $\mathbf{y}^\circ$ and $\{\hat{\mathbf{y}}(\tilde{\kappa}_j)\}$; independence from $\kappa$ preserves exact null calibration). Deduplicating repeated $(b(s), \mathrm{id}(q_k), \hat{y}_k)$ payloads into an order-invariant set $\mathcal{U}$ of size $N = |\mathcal{U}|$ with green tally $W = \sum_{u \in \mathcal{U}} \omega_\kappa(u)$ yields the exact one-sided binomial $p$-value~\cite{casella_statistical_2024}:
\begin{equation}
    p_{\mathrm{hard}} = \sum_{w=W}^{N} \binom{N}{w} 2^{-N}.
    \label{eq:exact_binom}
\end{equation}

\paragraph{Track B: Active Boundary Probing.}
When audit logs are unavailable, the owner inspects a suspect black-box endpoint along atomic edit paths $s_0 \to \dots \to s_L$ connecting contrasting seed queries. Whenever path endpoints differ, binary path bisection locates an adjacent label-flip pair $(s_j, s_{j+1})$ in at most $\lceil \log_2 L \rceil + 2$ evaluations. In \emph{white-box boundary selection}, the owner runs key-blind UCT~\cite{kocsis_bandit_2006} (MCTS) with path bisection on its own clean model at zero suspect cost, filters to states with $I_\epsilon(s) \neq \emptyset$ and distinct SimHash buckets $b(s)$, and queries the suspect API once per kept probe (budget $q$). In \emph{black-box boundary probing}, the auditor bisects directly over suspect responses (via fixed random path order or key-blind UCT (MCTS) rewarding newly discovered flip-pair buckets) under query budget $B$, and evaluates deduplicated informative units from the submitted flip-pair endpoints via~\eqref{eq:exact_binom}.

\begin{theorem}[Statistical Soundness, Margin Excess, and Linear Retention]
\label{thm:verification}
Assume $\mathrm{PRF}_\kappa$ is indistinguishable from uniform bits independent of $H_0$ query generation:
\begin{enumerate}\setlength{\itemsep}{1pt}\setlength{\parskip}{0pt}\setlength{\topsep}{2pt}
    \item \textbf{Exact Super-Uniform Null.} Under $H_0$, $W \mid N \sim \mathrm{Bin}(N, 1/2)$, so $\Pr_{H_0}(p_{\mathrm{hard}} \le \alpha) \le \alpha$ for all $\alpha \in (0,1)$, and deduplication prevents Type-I inflation.
    \item \textbf{Expected Per-Request Excess.} Whenever $|\mathcal{F}_\epsilon(s,\mathbf{q})| \ge 2$, the expected green excess satisfies $\mathbb{E}\big[\sum_{k \in I_\epsilon} (\omega_k(\hat{y}_k) - \tfrac{1}{2})\big] \ge 1/4$.
    \item \textbf{Linear Sub-Problem Retention.} Under independent random sub-problem survival at rate $o \in (0,1]$, expected verifiable evidence scales linearly as $oK$ under factorizable node contexts, versus exponential decay $o^K$ under full-tuple path conditioning.
\end{enumerate}
\end{theorem}
The proof of \Cref{thm:verification} appears in \Cref{app:method_details}.

\subsection{Multi-Bit Payload Attribution}
\label{sec:multibit_method}

\begin{table}[t]
\centering
\caption{Operational resilience across all three domains (SGD / Aegis 2.0 / LLMSQL) at the $0.50\text{ pp}$ budget: selective screening ($p_{\mathrm{scr}}{=}0.25$), canonicalized SimHash under lexical noise, and keyed decoding latency (ms/req); full curves appear in \Cref{app:robustness,app:ablations}.}
\label{tab:resilience_runtime}
\footnotesize
\setlength{\tabcolsep}{2.4pt}
\resizebox{\columnwidth}{!}{%
\begin{tabular}{@{}lccc@{}}
\toprule
Method & Sel.\ Screen $p{=}0.25$ $\uparrow$ & Lex.\ Canon.\ $\uparrow$ & Decode ms $\downarrow$ \\
\midrule
\textbf{\textsc{B-TreeWM}} & \textbf{0.96} / \textbf{0.99} / \textbf{0.32} & \textbf{1.00} / \textbf{1.00} / \textbf{0.95} & \textbf{0.026 / 0.029 / 0.100} \\
\textsc{DAWN} & 0.76 / \textbf{0.99} / 0.16 & \textbf{1.00} / \textbf{1.00} / 0.94 & 0.047 / 0.049 / 0.108 \\
\textsc{KGW} & 0.74 / 0.86 / 0.01 & \textbf{1.00} / \textbf{1.00} / 0.03 & 0.160 / 0.156 / 0.287 \\
\textsc{SWEET} & 0.74 / 0.97 / 0.01 & \textbf{1.00} / \textbf{1.00} / 0.02 & 0.197 / 0.192 / 0.329 \\
\textsc{SeqWM} & 0.62 / 0.87 / 0.02 & 0.97 / \textbf{1.00} / 0.36 & 0.068 / 0.057 / 0.159 \\
\textsc{Gumbel-Max} & 0.45 / 0.50 / 0.10 & \textbf{1.00} / 0.99 / 0.77 & 0.069 / 0.069 / 0.168 \\
\textsc{SynthID-Text} & 0.21 / 0.29 / -- & 0.37 / 0.51 / -- & 0.247 / 0.096 / -- \\
\bottomrule
\end{tabular}%
}
\end{table}

\textsc{B-TreeWM} extends natively to $L$-bit attribution~\cite{yoo_advancing_2024} without relaxing schema feasibility or its $\epsilon$-regret wall via two complementary mechanisms. Under \textbf{Construction A (Message-Bound Keying)}, each tenant $m \in \{0,1\}^L$ uses derived key $\kappa_m = \mathrm{KDF}(\kappa, m)$ with the unmodified JKD encoder, while auditing evaluates all $2^L$ keys on shared screened units $\mathcal{U}$ under Bonferroni threshold~\cite{dunn_multiple_1961} $p_A = \min(1, 2^L \min_m p(m)) \le \alpha$ ($\Pr_{H_0}(p_A \le \alpha) \le \alpha$ by the union bound). Under \textbf{Construction B (Node-Local Context Slotting)}, to embed an arbitrary $L$-bit payload inside one shared stream, each node context $(b(s), \mathrm{id}(q_k))$ hashes deterministically modulo $L$ to coordinate $\ell_k \in \{0,\dots,L-1\}$ and maximizes slot-aligned green hits $\sum_{k=1}^K \mathbb{1}[\omega_k(y_k) = m_{\ell_k}]$ inside $\mathcal{F}_\epsilon$. Because the $L_{\mathrm{ne}} \le L$ non-empty slot subsets partition $\mathcal{U}$ disjointly in a key-blind manner, auditing tests presence via Fisher's $\chi^2_{2L_{\mathrm{ne}}}$ combination~\cite{fisher_statistical_1925} over per-slot two-sided exact $p$-values and recovers $\hat{m}$ by per-slot majority vote.

\section{Experiments}
\label{sec:experiments}

We evaluate \textsc{B-TreeWM} across three constrained SDM benchmarks on passive detection, utility isolation, operational resilience, active probing, ablations, multi-bit attribution, and distillation boundaries.

\begin{figure*}[t]
\centering
\includegraphics[width=\linewidth]{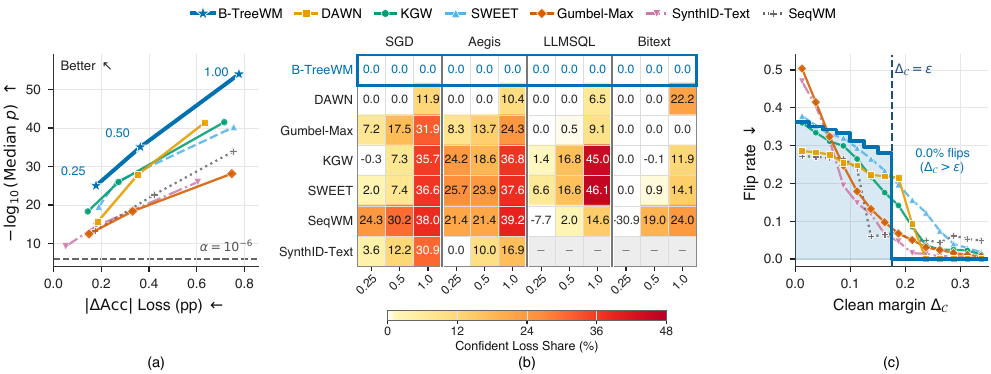}
\caption{\textbf{Hard trust-region decoding dominates the utility and significance frontier with zero high-confidence leakage.} (a)~SGD three-budget Pareto trajectories ($0.25$, $0.50$, and $1.00\text{ pp}$). (b)~Confident-layer accuracy loss share across four domains and three budgets ($\Delta_{\mathcal{C}} > 0.25$), where \textsc{B-TreeWM} holds $0.0\%$ across all $12$ cells. (c)~Empirical flip rates on Aegis 2.0 ($0.50\text{ pp}$), showing an exact Heaviside cutoff at $\Delta_{\mathcal{C}} = \varepsilon$ for \textsc{B-TreeWM} while baselines leak beyond the margin.}
\label{fig:pareto_leakage}
\end{figure*}

\subsection{Experimental Setup}
\label{sec:exp_setup}

\paragraph{Domains and Backbone.}
We evaluate three constrained SDM benchmarks spanning varying tree depths (\Cref{app:protocol}): \textbf{SGD}~\cite{rastogi_towards_2020} ($K \in [2,6]$, intent--slot tracking; $2{,}120$ test dialogues / $21{,}398$ requests), \textbf{Aegis 2.0}~\cite{ghosh_aegis20_2025} ($K=3$, $37$-config safety taxonomy; $6{,}327$ test groups / $8{,}182$ requests), and \textbf{LLMSQL}~\cite{pihulski_llmsql_2025} ($K=8$, SQL clauses; $1{,}725$ test tables / $5{,}311$ requests), plus \textbf{Bitext}~\cite{bitext_innovations_international_bitextbitext-customer-support-llm-chatbot-training-dataset_2026} ($K=2$, $93.89\%$ clean accuracy; \Cref{app:boundary,tab:app_bitext}). Because \textsc{B-TreeWM} depends solely on calibrated posteriors $\mathbf{p}$, all runs fix frozen \texttt{Elephant-1}~\cite{baselabs_baselabselephant-1_nodate} calibrated per role~\cite{guo_calibration_2017}, 20-bit canonicalized SimHash~\cite{charikar_similarity_2002}, and HMAC-SHA256~\cite{bellare_keying_1996} over $100$ keys, testing at $\alpha = 10^{-6}$ over $500$ audits ($300$ on Aegis 2.0) with $0/500$ ($0/300$) null FPs.

\paragraph{Baselines and Matched Budgeting.}
\begin{table*}[t]
\centering
\caption{Active boundary probing across all three domains at the matched $0.50\text{ pp}$ validation budget (full query-budget scaling and deployment shift tables in \Cref{app:e4}). Entries report $\mathrm{AUC} / \mathrm{TPR@1\%\,FPR}$ under white-box ($q=32$) and black-box ($B=512$) probing.}
\label{tab:active_probing}
\small
\setlength{\tabcolsep}{3.6pt}
\resizebox{0.89\textwidth}{!}{%
\begin{tabular}{@{}l|ccc|ccc|ccc@{}}
\toprule
 & \multicolumn{3}{c|}{\textbf{SGD} ($K \in [2,6]$)} & \multicolumn{3}{c|}{\textbf{Aegis 2.0} ($K=3$)} & \multicolumn{3}{c}{\textbf{LLMSQL} ($K=8$)} \\
Method & WB ($q{=}32$) & BB (Bisect) & BB (Random) & WB ($q{=}32$) & BB (Bisect) & BB (Random) & WB ($q{=}32$) & BB (Bisect) & BB (Random) \\
\midrule
\textbf{\textsc{B-TreeWM}} & \textbf{0.99 / 0.94} & \textbf{0.97 / 0.74} & \textbf{0.99 / 0.78} & \textbf{1.00 / 0.96} & \textbf{0.98 / 0.80} & \textbf{1.00 / 0.98} & \textbf{1.00 / 1.00} & \textbf{1.00 / 0.98} & \textbf{1.00 / 1.00} \\
\textsc{KGW} & 0.99 / 0.90 & 0.97 / 0.69 & 0.98 / 0.74 & 0.99 / 0.92 & 0.97 / 0.71 & 1.00 / 0.94 & 0.95 / 0.62 & 0.93 / 0.44 & 0.99 / 0.83 \\
\textsc{SWEET} & 0.99 / 0.90 & 0.97 / 0.68 & 0.98 / 0.74 & 1.00 / 0.95 & 0.97 / 0.69 & 1.00 / 0.96 & 0.94 / 0.58 & 0.92 / 0.39 & 0.99 / 0.77 \\
\textsc{Gumbel-Max} & 0.99 / 0.72 & 0.95 / 0.49 & 0.97 / 0.56 & 1.00 / 0.93 & 0.96 / 0.32 & 0.99 / 0.77 & 1.00 / 0.93 & 1.00 / 0.94 & \textbf{1.00 / 1.00} \\
\textsc{SynthID-Text} & 0.97 / 0.66 & 0.94 / 0.43 & 0.96 / 0.61 & 0.98 / 0.64 & 0.93 / 0.40 & 0.98 / 0.72 & -- & -- & -- \\
\textsc{DAWN} & 0.80 / 0.17 & 0.76 / 0.20 & 0.85 / 0.17 & 0.97 / 0.67 & 0.90 / 0.41 & 0.98 / 0.75 & 0.99 / 0.87 & 0.99 / 0.80 & 1.00 / 0.97 \\
\textsc{SeqWM} & 0.85 / 0.19 & 0.82 / 0.10 & 0.85 / 0.30 & 0.96 / 0.49 & 0.90 / 0.33 & 0.97 / 0.62 & 0.91 / 0.33 & 0.87 / 0.21 & 0.95 / 0.59 \\
\bottomrule
\end{tabular}%
}
\end{table*}

\begin{figure*}[b]
\centering
\includegraphics[width=\linewidth]{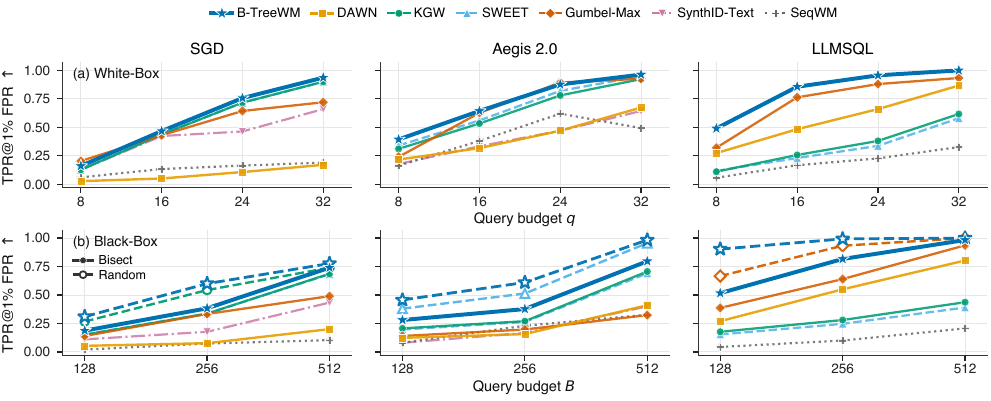}
\caption{\textbf{Active boundary probing achieves top low-false-positive separation across white-box and black-box query budgets.} (a)~White-box boundary selection ($\mathrm{TPR@1\%\,FPR}$) over query budgets $q \in \{8,16,24,32\}$ across SGD, Aegis 2.0, and LLMSQL. (b)~Black-box probing ($\mathrm{TPR@1\%\,FPR}$) over $B \in \{128,256,512\}$ comparing Bisection (solid) and Random sampling (dashed).}
\label{fig:active_probing}
\end{figure*}
Original unconstrained \textsc{DAWN (origin)} violates $18.5\%$--$39.7\%$ of domain constraints and collapses to $0.000$--$0.213$ power after MAP repair, while \textsc{SeqWM (origin)} loses $56.3$--$69.2\text{ pp}$ accuracy (\Cref{app:tier1}, \Cref{tab:app_tier1}). We therefore compare \textsc{B-TreeWM} against \textbf{six $100\%$-legal constraint-aware baselines} respecting $\mathcal{C}$: \textsc{DAWN}~\cite{szyller_dawn_2021}, \textsc{SeqWM}~\cite{an_sequential_2026}, \textsc{KGW}~\cite{kirchenbauer_watermark_2024}, \textsc{SWEET}~\cite{lee_who_2024}, \textsc{SynthID-Text}~\cite{dathathri_scalable_2024} (SGD and Aegis 2.0), and \textsc{Gumbel-Max}~\cite{kuditipudi_robust_2024}. Adaptations and grids appear in \Cref{app:protocol} (\Cref{tab:app_grids}). Block size $G^*$ is sized once on validation ($\epsilon=0.05$ pilot); all methods lock on validation to a \textbf{matched $0.50\text{ pp}$ budget} ($0.25/1.00\text{ pp}$ in \Cref{app:budgets}) under $J=16$ universal screening.

\paragraph{Evaluation Metrics.}
To isolate watermark distortion from base-decoder biases (\Cref{app:clean}, \Cref{tab:app_clean}), $\Delta\text{Acc}$ (pp) measures test joint accuracy change relative to each method's unwatermarked counterpart. We report detection \textbf{Power} and \textbf{Median $p$-value} over $G^*$ groups, worst-case per-request extra regret \textbf{Max $\Delta R$}, and \textbf{Confident Loss Share (\%)}: the accuracy-drop share on high-confidence requests ($\Delta_{\mathcal{C}} > 0.25$, $75.2\%$--$81.4\%$ of main-domain traffic). Operational resilience reports power under $80\%$ random sub-problem truncation ($o=0.2$), selective screening fraction $p_{\mathrm{scr}}$, canonicalized noise recovery, and latency (\Cref{app:protocol}).

\subsection{Passive Detection, Utility Isolation, and Operational Resilience}
\label{sec:main_results}

\begin{table*}[t]
\centering
\caption{Multi-bit attribution extension on SGD ($0.50\text{ pp}$ budget, $\alpha=10^{-6}$, $0.0\%$ illegal outputs, $0/500$ null FPs everywhere; full matrices in \Cref{app:multibit}, \Cref{tab:app_multibit_a,tab:app_multibit_b_small,tab:app_multibit_b,tab:app_multibit_nulls}). Top: Construction A ($L \in \{0,4,8,12\}$; bit error rate, BER, applies for $L \ge 4$); at $G^*{=}424$, the first five methods reach $1.000$ traceable power with $0.000$ BER and unconditional block error rate (BLER) across $L{=}2$--$12$ (\textsc{Gumbel-Max}: $0.996$, \textsc{SynthID-Text}: $0.942$ at $L{=}12$), with $0.000$ conditional BLER across all $551$ detected cells. Bottom: Construction B ($L \in \{8,16,24,32\}$) showing $G{=}212$ strict traceable power, $G^*{=}424$ Fisher presence / strict (deterministic) traceable power / strict BER, and utility ($L{=}8$--$32$).}
\label{tab:multibit}
\footnotesize
\setlength{\tabcolsep}{3.0pt}
\resizebox{0.91\textwidth}{!}{%
\begin{tabular}{@{}lcccc@{}}
\toprule
\multicolumn{5}{l}{\textbf{Construction A (Message-Bound Keys): Non-Saturated Attribution Power ($G{=}106$) and Sample-Size Scaling $G_{90}(L)$}} \\
\midrule
Method ($0.50\text{ pp}$) & $G{=}106$ Trace.\ ($L{=}0/4/8/12$) $\uparrow$ & $G{=}106$ BER ($L{=}4/8/12$) $\downarrow$ & $G_{90}(L)$ Fine ($L{=}0/4/8/12$) $\downarrow$ & $G_{90}(L)$ Main ($L{=}0/4/8/12$) $\downarrow$ \\
\midrule
\textbf{\textsc{B-TreeWM}} ($0.175$) & \textbf{0.926 / 0.808 / 0.656 / 0.476} & \textbf{0.0000 / 0.0000 / 0.0018} & \textbf{106 / 125 / 150 / 175} & \textbf{106 / 150 / 150 / 212} \\
\textsc{DAWN} ($0.2125$) & 0.764 / 0.572 / 0.388 / 0.228 & \textbf{0.0000 / 0.0000} / 0.0200 & 150 / 175 / 175 / 212 & 150 / 212 / 212 / \textbf{212} \\
\textsc{KGW} ($0.5$) & 0.676 / 0.480 / 0.298 / 0.164 & \textbf{0.0000} / 0.0055 / 0.0325 & 150 / 175 / 212 / 212 & 150 / 212 / 212 / \textbf{212} \\
\textsc{SWEET} ($0.5$) & 0.670 / 0.472 / 0.288 / 0.158 & 0.0015 / 0.0057 / 0.0335 & 150 / 175 / 212 / 250 & 150 / 212 / 212 / 300 \\
\textsc{SeqWM} ($0.2$) & 0.596 / 0.406 / 0.224 / 0.100 & 0.0020 / 0.0103 / 0.0398 & 175 / 212 / 212 / 250 & 212 / 212 / 212 / 300 \\
\textsc{Gumbel-Max} ($0.055$) & 0.356 / 0.164 / 0.068 / 0.024 & 0.0025 / 0.0352 / 0.1108 & 212 / 250 / 300 / 360 & 212 / 300 / 300 / 424 \\
\textsc{SynthID-Text} ($0.055$) & 0.190 / 0.054 / 0.022 / 0.006 & 0.0150 / 0.0737 / 0.2080 & 300 / 360 / 360 / 424 & 300 / 424 / 424 / 424 \\
\bottomrule
\end{tabular}%
}\\[1.5pt]
\resizebox{0.91\textwidth}{!}{%
\begin{tabular}{@{}lcccccc@{}}
\toprule
\multicolumn{7}{l}{\textbf{Construction B (Context Slotting): Single-Stream Bit Recovery across $L \in \{8,16,24,32\}$ and Utility Preservation}} \\
\midrule
Method ($0.50\text{ pp}$) & $G{=}212$ Trace.\ ($8/16/24/32$) $\uparrow$ & $G^*{=}424, L{=}8$ (P/T(d)/B) & $G^*{=}424, L{=}16$ (P/T(d)/B) & $G^*{=}424, L{=}24$ (P/T(d)/B) & $G^*{=}424, L{=}32$ (P/T(d)/B) & Utility: $\Delta\text{Acc}$ (pp) / Max $\Delta R$ \\
\midrule
\textbf{\textsc{B-TreeWM}} ($0.175$) & \textbf{0.988 / 0.768 / 0.272 / 0.050} & \textbf{1.000/1.000(1.000)/.0000} & \textbf{1.000/0.986(0.986)/.0009} & \textbf{1.000/0.850(0.884)/.0065} & \textbf{1.000/0.578(0.664)/.0166} & $[-0.37, -0.34]$ / \textbf{0.175} \\
\textsc{DAWN} ($0.2125$) & 0.898 / 0.334 / 0.024 / 0.000 & \textbf{1.000/1.000(1.000)/.0000} & \textbf{1.000}/0.952(0.958)/.0030 & 0.996/0.650(0.740)/.0181 & 0.970/0.330(0.466)/.0337 & $[-0.36, -0.34]$ / 0.497--0.565 \\
\textsc{KGW} ($0.5$) & 0.908 / 0.426 / 0.078 / 0.008 & \textbf{1.000/1.000(1.000)/.0000} & \textbf{1.000}/0.944(0.948)/.0035 & \textbf{1.000}/0.638(0.696)/.0184 & 0.998/0.316(0.384)/.0337 & $[-0.28, -0.26]$ / 0.835--1.048 \\
\textsc{SWEET} ($0.5$) & 0.894 / 0.414 / 0.074 / 0.008 & \textbf{1.000/1.000(1.000)/.0000} & \textbf{1.000}/0.940(0.948)/.0037 & \textbf{1.000}/0.632(0.686)/.0186 & 0.996/0.318(0.378)/.0340 & $[-0.27, -0.25]$ / 0.835--1.048 \\
\textsc{SeqWM} ($0.2$) & 0.754 / 0.314 / 0.038 / 0.000 & \textbf{1.000/1.000(1.000)/.0000} & 0.998/0.850(0.866)/.0097 & 0.994/0.528(0.564)/.0258 & 0.964/0.174(0.218)/.0490 & $[-0.44, -0.42]$ / 4.661 \\
\textsc{Gumbel-Max} ($0.055$) & 0.586 / 0.198 / 0.036 / 0.000 & 0.996/0.988(0.988)/.0010 & 0.986/0.816(0.816)/.0119 & 0.974/0.458(0.458)/.0327 & 0.932/0.166(0.166)/.0538 & $[-0.34, -0.32]$ / 0.990--1.016 \\
\textsc{SynthID-Text} ($0.055$) & 0.236 / 0.020 / 0.002 / 0.000 & 0.952/0.928(0.930)/.0032 & 0.812/0.528(0.546)/.0269 & 0.654/0.168(0.200)/.0602 & 0.434/0.024(0.034)/.0902 & \textbf{$[-0.19, -0.19]$} / 0.818--0.882 \\
\bottomrule
\end{tabular}%
}
\end{table*}

\paragraph{Detection Power, Regime Separation, and Zero Leakage.}
\textsc{B-TreeWM} attains $1.000$ passive detection power with $0.0\%$ high-confidence accuracy loss across all three benchmarks (\Cref{tab:main_results,fig:pareto_leakage}), outperforming all six constraint-aware baselines on statistical strength and worst-case regret. Equipped with our schema-preserving decoders, $J{=}16$ screening (without which confident traffic dilutes \textsc{B-TreeWM} to $0.030/0.210/0.000$), and key-blind probes, baselines still harvest shallow capacity when outer margins dominate (SGD $0.50\text{ pp}$: $70.2\%$ outer-margin vs.\ $17.3\%$ frustration units, \Cref{tab:app_cap_sources}). Even there, \textsc{B-TreeWM} yields up to $10^7\times$ stronger median $p$-values, keeps $\text{Max }\Delta R \le \epsilon$, and cuts SGD $90\%$-power audit size from $150$ to $G_{90}{=}106$ ($29.3\%$ reduction). Conversely, when constraint frustration ($\Phi_\epsilon$) dominates (LLMSQL $K{=}8$: $53.9\%$; SGD $\epsilon{=}0.05$: $60.4\%$), non-DP baselines miss coupled swaps, falling to $0.740$--$0.950$ power on LLMSQL and leaking $6.5\%$--$39.2\%$ of errors into confident traffic with $\text{Max }\Delta R$ up to $4.661$ (\Cref{tab:main_results,tab:app_sgd_budgets,tab:app_layers,fig:pareto_leakage}). Exact ties never occur ($0.0\%$), and $92.5\%$--$94.1\%$ of high-entropy nodes ($H{>}0.6$) lie outside $\mathcal{F}_{0.05}$ while $\Phi_{0.05}$ provides $41.1\%$--$77.5\%$ of units: capacity tracks constrained margins, not entropy.

\paragraph{Truncation Survival, Lexical Noise, and Sub-Millisecond Latency.}
This separation also governs operational robustness. Factorizable node-local SimHash contexts avoid cross-node key entanglement, so every surviving field remains an intact evidence unit: \textsc{B-TreeWM} sustains $0.886$ and $0.950$ power at $80\%$ truncation (\Cref{tab:main_results,tab:app_retention,fig:truncation_format}) and leads under selective screening (\Cref{tab:resilience_runtime,tab:app_screening}; $0.928$ vs.\ $0.748$ on LLMSQL at $p_{\mathrm{scr}}{=}0.50$). Canonicalized unigram--bigram hashing resists lexical noise ($1.000$ bucket survival; LLMSQL $0.39 \to 0.95$ vs.\ $0.02$--$0.03$ for logit baselines, \Cref{tab:app_format}). \Cref{tab:resilience_runtime} reports keyed decoding latency ($0.026$--$0.100\text{ ms/req}$, fastest via short-circuiting); adding uncached key-blind preparation (SimHash and min-marginals: $0.054$--$0.172\text{ ms/req}$, $63\%$--$74\%$ of cost) gives $0.083$--$0.272\text{ ms/req}$ total overhead (mid-pack overall, $<0.07\%$ of an \texttt{Elephant-1} pass; \Cref{tab:app_runtime,fig:runtime_overhead}).

\subsection{Active Boundary Probing}
\label{sec:active_probing}

Without passive logs, \textsc{B-TreeWM} leads all adapted baselines under both white-box ($q{=}32$) and black-box ($B{=}512$) probing, reaching $0.94$--$1.00$ $\mathrm{TPR@1\%\,FPR}$ via white-box selection (\Cref{tab:active_probing,fig:active_probing}). Across baselines, the high black-box ceiling stems from owner-side $I_\epsilon$ screening rather than search geometry: $86.2\%$--$94.0\%$ of pool queries fall outside $I_\epsilon$, so omitting verification screening limits unscreened $B{=}512$ probing to $0.190$--$0.297$ $\mathrm{TPR@1\%\,FPR}$ (\Cref{app:e4}). This also explains why Uniform Random outperforms Bisection in \Cref{tab:active_probing,fig:active_probing}: endpoint-only accounting submits only each completed flip pair and discards $39\%$--$53\%$ of already-billed intermediate in-band units, whereas evaluating all $B{=}512$ queries with $I_\epsilon$ filtering puts Bisection ahead on SGD ($0.863$ vs.\ $0.777$ $\mathrm{TPR@1\%\,FPR}$). White-box probing avoids suspect endpoint queries via offline search and bucket deduplication on the owner's model, while Tree-DP concentrates hits onto coupled edges to hold $0.99$--$1.00$ AUC across temperature drift and prompt rewrites (\Cref{tab:app_e4_wb,tab:app_e4_bb,tab:app_e4_shift}).

\subsection{Ablation Study and Sensitivity Analysis}
\label{sec:ablations}

Ablations (\texttt{w/o}) and sweeps (\Cref{app:ablations}) decouple SDM watermarking into \emph{key-blind trust-region discovery} (calibration, screening, canonicalization) and \emph{key-conditional optimal transport} inside $\mathcal{F}_\epsilon$ (Tree-DP, hard wall, node-local contexts). Removing any transport component breaks frustration capacity ($-14.75$ paired $-\log_{10}p$ on SGD; $-51.2\text{ pp}$ at $\epsilon{=}0.05$, \Cref{tab:app_ablation_dp}), confident isolation (validation-matched soft penalties push $5.7\%$--$12.0\%$ of requests past $\epsilon$, leak $4.2\%$--$21.9\%$ into confident traffic, and lose $10^5$--$10^9\times$ median $p$ vs.\ the hard wall, \Cref{tab:app_ablation_wall}), or truncation survival ($0.89 \to 0.07/0.00$, \Cref{tab:app_ablation_context}). Omitting screening, calibration, or canonicalization breaks budget alignment or SNR (\Cref{tab:app_protocol_checks,tab:app_format}), while secondary choices form broad plateaus ($\epsilon \in [0.125,0.25]$, $20$-bit SimHash, $J{\ge}16$; \Cref{tab:app_eps_sweep,fig:mechanism_ablation}).

\subsection{Multi-Bit Attribution on SGD}
\label{sec:multibit_exp}

On SGD ($0.50\text{ pp}$ budget; \Cref{tab:multibit}), Constructions A and B cover complementary scales (\Cref{app:multibit}). Higher per-unit SNR lets Construction A absorb $2^L$-key Bonferroni penalties with the smallest audit sample ($G_{90}{=}106 \to 175$ fine), ${>}10\times$ lower $12$-bit BER at $G{=}106$ ($0.0018$ vs.\ $0.0200$--$0.2080$), and $0.000$ conditional BLER across all $551$ detected cells. Up to $32$ bits ($4.3{\times}10^9$ IDs), Construction B slots nodes key-blindly with invariant utility ($\Delta\text{Acc} \in [-0.37, -0.34]\text{ pp}$, $\text{Max }\Delta R{=}0.175$), $1.000$ Fisher presence, and $0.0127$ deterministic BER ($0.0166$ strict) at $G^*{=}424$ before finite slots ($N/L \approx 30$) motivate error correction (\Cref{app:boundary}).

\subsection{Cross-Architecture API Distillation}
\label{sec:distill_exp}

Across $16$ \texttt{DeBERTa-v3-base}~\cite{he2023debertav3} students distilled from SGD APIs ($0.50\text{ pp}$ budget; \Cref{app:distill}), PRF green lists~\cite{bellare_keying_1996, christ2024undetectable} are independent across unseen buckets, so ERM transfers no watermark to held-out queries ($0/5$ passive, $0/9$ active at $\alpha{=}10^{-6}$; $p_{\mathrm{hoeff}} \ge 0.434$). On extraction queries, students retain query-set memorization ($+12.5$--$15.3\text{ pp}$ over Clean, $+8.9$--$13.8\text{ pp}$ under \texttt{casepunct} shifts; Hard $\mathrm{CE} > \mathrm{Soft\ KL}$), yet identical-flip transfer matches \textsc{DAWN} within $\pm 1.4\text{ pp}$ and Clean-adjusted excess splits $3/6$ vs.\ $3/6$, confirming protection targets proxy resale and redistribution rather than model stealing (\Cref{app:boundary,app:distill}).

\section{Conclusion}
\label{sec:conclusion}

We introduced \textsc{B-TreeWM}, showing that SDM watermarking is governed by constrained decision geometry rather than sequential token entropy. Pairing key-blind min-marginal screening with exact Tree-DP in an $\epsilon$-trust region over node-local contexts yields $1.000$ passive power, up to $10^7\times$ stronger significance, zero schema violations or confident leakage, top truncation, noise, and probing resilience at sub-millisecond total cost, and $32$-bit attribution, safeguarding against proxy resale and redistribution (\Cref{app:boundary}).

\bibliography{B-TreeWM}
\bibliographystyle{icml2026}

%%%%%%%%%%%%%%%%%%%%%%%%%%%%%%%%%%%%%%%%%%%%%%%%%%%%%%%%%%%%%%%%%%%%%%%%%%%%%%%
% APPENDIX
%%%%%%%%%%%%%%%%%%%%%%%%%%%%%%%%%%%%%%%%%%%%%%%%%%%%%%%%%%%%%%%%%%%%%%%%%%%%%%%
\newpage
\appendix
\onecolumn

\section{Method Details, Algorithm, and Formal Proofs}
\label{app:method_details}

This appendix specifies the exact Joint Key Decoding procedure (\Cref{alg:jkd}), proves \Cref{thm:constructive,thm:verification}, and gives a minimal counterexample demonstrating unbounded regret under greedy sequential chaining.

\subsection{Joint Key Decoding Algorithm}

\begin{algorithm}[ht]
\caption{Joint Key Decoding via Min-Marginal Screening and Exact Tree-DP}
\label{alg:jkd}
\begin{algorithmic}[1]
\REQUIRE State $s$, queries $\mathbf{q} = (q_1,\dots,q_K)$, posteriors $\mathbf{p}$, factor tree $\mathcal{G}=(\mathcal{V},\mathcal{E})$ rooted at $r$, key $\kappa$, regret budget $\epsilon$.
\ENSURE Watermarked configuration $\hat{\mathbf{y}} \in \mathcal{F}_\epsilon(s,\mathbf{q})$.
\STATE Compute local regrets $r_k(y) = \max_{y'} p_k(y') - p_k(y)$ for all $k \in [K]$, $y \in \mathcal{Y}_k$ on a $2^{-40}$ fixed-point grid.
\STATE Run upward-downward min-sum pass on $\mathcal{G}$ to obtain $R(\mathbf{y}^\circ)$, $\mathbf{y}^\circ$, and min-marginals $M_k(y) = \min_{\mathbf{y} \in \mathcal{C}: y_k=y} R(\mathbf{y})$.
\STATE Extract informative nodes $I_\epsilon \gets \{ k \in [K] : |\{y \in \mathcal{Y}_k : M_k(y) \le R(\mathbf{y}^\circ) + \epsilon\}| \ge 2 \}$.
\IF{$I_\epsilon = \emptyset$}
    \STATE \textbf{return} $\hat{\mathbf{y}} \gets \mathbf{y}^\circ$ \COMMENT{Singleton trust-region short-circuit; no $\mathrm{PRF}_\kappa$ call}
\ENDIF
\STATE Compute public bucket $b(s) = \mathrm{SimHash}_b(\mathrm{canon}(s))$ and $\omega_k(y) = \mathrm{PRF}_\kappa((b(s),\mathrm{id}(q_k)), y)$ for all $k, y$.
\FOR{each node $v \in \mathcal{V}$ in post-order traversal}
    \STATE Initialize $T_v[y_v, \omega_v(y_v)] \gets r_v(y_v)$ for $y_v \in \mathcal{Y}_v$, and $+\infty$ for $m \neq \omega_v(y_v)$.
    \FOR{each child $u \in \mathrm{ch}(v)$}
        \STATE Compute projection $B_u[y_v, m] \gets \min_{y_u : \psi_{vu}(y_v, y_u)=1} T_u[y_u, m]$ for all $y_v, m$.
        \STATE Fold child via min-plus convolution: $T_v^{\mathrm{new}}[y_v, m] \gets \min_{m_1 + m_2 = m} (T_v[y_v, m_1] + B_u[y_v, m_2])$; $T_v \gets T_v^{\mathrm{new}}$.
    \ENDFOR
\ENDFOR
\STATE Let $m^* \gets \max \{ m : \min_{y_r \in \mathcal{Y}_r} T_r[y_r, m] \le R(\mathbf{y}^\circ) + \epsilon \}$ and $\hat{y}_r \gets \arg\min_{y_r} T_r[y_r, m^*]$.
\STATE Backtrack top-down from $(r, \hat{y}_r, m^*)$ to recover $\hat{\mathbf{y}} = (\hat{y}_1, \dots, \hat{y}_K)$ under $[\max W, \min R, \text{lex}]$ tie-breaking.
\STATE \textbf{return} $\hat{\mathbf{y}}$.
\end{algorithmic}
\end{algorithm}

\subsection{Proof of Theorem~\ref{thm:constructive}}
\begin{proof}
(1) By construction,~\eqref{eq:tree_dp} restricts $B_u[y_v, m]$ to compatible transitions $\psi_{vu}(y_v, y_u) = 1$ on every edge $(v, u) \in \mathcal{E}$, so any finite-regret backtracked tuple satisfies $\hat{\mathbf{y}} \in \mathcal{C}$ and $A(\hat{\mathbf{y}}) = \hat{\mathbf{y}}$.
(2) Root selection in \Cref{alg:jkd} restricts counts $m$ to $\min_{y_r} T_r[y_r, m] \le R(\mathbf{y}^\circ) + \epsilon$, so $R(\hat{\mathbf{y}}) - R(\mathbf{y}^\circ) \le \epsilon$ pointwise. When $|\mathcal{F}_\epsilon| = 1$ (equivalently $\Delta_{\mathcal{C}} > \epsilon$ or $I_\epsilon = \emptyset$), $\hat{\mathbf{y}} = \mathbf{y}^\circ$ with zero excess regret; taking expectations over inputs gives $\mathbb{E}[R(\hat{\mathbf{y}}) - R(\mathbf{y}^\circ)] \le \epsilon \Pr(|\mathcal{F}_\epsilon| \ge 2)$.
(3) Consider binary $K=2$ with $\mathcal{C} = \{(0,0), (1,1)\}$, posteriors $p_1 = (0.8, 0.2)$, $p_2 = (0.2, 0.8)$, and $\epsilon = 0.1$. Local regrets are $r_1 = (0, 0.6)$ and $r_2 = (0.6, 0)$, so $r_k^{(2)} = 0.6 > \epsilon$ everywhere and independent per-node gating has zero capacity. Globally, $R(0,0) = 0 + 0.6 = 0.6$ and $R(1,1) = 0.6 + 0 = 0.6$, which gives $|\mathcal{F}_\epsilon| = 2$ and triggers $\Phi_\epsilon$. Conversely, if $\mathbf{y}^* \in \mathcal{C}$, then $\mathbf{y}^\circ = \mathbf{y}^*$ with $R(\mathbf{y}^\circ)=0$, and when $\forall k,\, r_k^{(2)} > \epsilon$, every $\mathbf{y} \neq \mathbf{y}^*$ incurs regret at least $\min_k r_k^{(2)} > \epsilon$, forcing $\mathcal{F}_\epsilon = \{\mathbf{y}^*\}$; hence $\Phi_\epsilon \subseteq \{\mathbf{y}^* \notin \mathcal{C}\}$.
\end{proof}

\subsection{Unbounded Regret under Sequential Greedy Chaining}
\label{app:seq_counterexample}
Suppose $K=2$, $\epsilon = 0.05$, $\psi_{12}(0,0)=1$ and $\psi_{12}(1,y_2)=1$ for $y_2 \in \{1,2\}$ (all other pairs forbidden), with $p_1 = (0.52, 0.48)$ and $p_2 = (0.86, 0.08, 0.06)$. Sequential greedy chaining observes $r_1(1) = 0.04 \le \epsilon$ at the root and flips $y_1$ from $0$ to $1$ whenever $\omega_1(1)=1$; node $2$ is then forced into $\{1,2\}$, picking $y_2=1$ at local regret $r_2(1) = 0.78$ for a total regret of $0.82 = 16.4\epsilon$. In contrast, JKD evaluates $R(0,0)=0$ versus $R(1,1)=0.82 > 0.05$, excludes $(1,1)$ from $\mathcal{F}_{0.05}$, and returns $(0,0)$ with zero regret.

\subsection{Proof of Theorem~\ref{thm:verification}}
\begin{proof}
(1) Under $H_0$, because min-marginal screening~\eqref{eq:info_nodes} and active path selection are key-blind and deduplication retains each distinct $(b(s), \mathrm{id}(q_k), \hat{y}_k)$ payload once, retained green bits in $\mathcal{U}$ are i.i.d.\ $\mathrm{Bernoulli}(1/2)$ conditioned on $N=|\mathcal{U}|$. Thus $W \mid N \sim \mathrm{Bin}(N, 1/2)$ and $p_{\mathrm{hard}}$ is super-uniform for every $\alpha \in (0,1)$, eliminating duplicate-induced Type-I inflation ($23$--$29\times$ observed on unscreened logs without deduplication).
(2) Whenever $|\mathcal{F}_\epsilon| \ge 2$, let $\mathbf{y}^\circ, \mathbf{y}' \in \mathcal{F}_\epsilon$ differ on $D \subseteq I_\epsilon$ with $d = |D| \ge 1$, and agree on $I_\epsilon \setminus D$. Since every $\mathbf{y} \in \mathcal{F}_\epsilon$ is fixed to $y_k^\circ$ outside $I_\epsilon$, JKD maximization over $\mathcal{F}_\epsilon$ yields $\sum_{k \in I_\epsilon} \omega_k(\hat{y}_k) \ge Z + \max(X, X')$, where $Z = \sum_{k \in I_\epsilon \setminus D} \omega_k(y_k^\circ)$, $X = \sum_{k \in D} \omega_k(y_k^\circ)$, and $X' = \sum_{k \in D} \omega_k(y_k')$. Because $c_k$ contains $\mathrm{id}(q_k)$ and $y_k^\circ \neq y_k'$ on $D$, $Z \sim \mathrm{Bin}(|I_\epsilon|-d, 1/2)$ and $X, X' \stackrel{\text{i.i.d.}}{\sim} \mathrm{Bin}(d, 1/2)$ are mutually independent. Subtracting $|I_\epsilon|/2$ and using $\max(X, X') = \frac{X+X'}{2} + \frac{|X-X'|}{2}$ gives $\mathbb{E}\big[\sum_{k \in I_\epsilon} (\omega_k(\hat{y}_k) - \tfrac{1}{2})\big] \ge \frac{1}{2}\mathbb{E}|X-X'| \ge \frac{1}{4}$ (exact at $d=1$ and strictly increasing in $d$).
(3) Path-level hashes bind all $K$ labels jointly and survive independent coordinate retention with probability $o^K$, whereas factorizable node contexts remain independently verifiable with expected surviving count $oK$.
\end{proof}

\clearpage
\section{Experimental Protocol, Baseline Adaptations, and Search Grids}
\label{app:protocol}

To guarantee strict fairness and reproducibility across heterogeneous watermarking families, this appendix documents our dataset splits and audit sizing (\Cref{app:setup_table}), the exact adaptations enabling text, trajectory, and classification watermarks to operate legally on tree-constrained SDMs (\Cref{app:baselines}), the complete validation grid-search protocol (\Cref{app:grids}), and formal definitions of every evaluation metric (\Cref{app:metrics}).

\subsection{Dataset Splits, Temperature Calibration, and Audit Sizing}
\label{app:setup_table}

SGD uses its official validation and test splits ($2{,}363$ validation / $2{,}120$ test dialogues, $K \in [2,6]$). Because Aegis 2.0, LLMSQL, and Bitext lack canonical group-auditing splits, we deterministically hash-split each corpus into $30\%$ validation and $70\%$ test pools, evaluating disjoint non-overlapping test blocks of size $G^*$ ($3 \times 2{,}109$ groups on Aegis 2.0, $5 \times 345$ tables on LLMSQL, and $5 \times 2{,}505$ requests on Bitext). On validation data, we fit one scalar temperature per node role by minimizing negative log-likelihood~\cite{guo_calibration_2017} and freeze temperatures prior to test evaluation. To choose audit block size $G^*$ without peeking at test labels, we run an initial low-regret sizing pilot at $\epsilon = 0.05$ on validation, subtract one group-clustered jackknife standard error~\cite{efron_jackknife_1981} from the mean green rate across $100$ keys, invert the exact binomial tail at $\alpha = 10^{-6}$ for $0.90$ power to obtain $G_{\mathrm{frm}}$, and apply a $1.25\times$ margin $G^* = \lceil 1.25\,G_{\mathrm{frm}} \rceil$ ($G^* = 424 / 2{,}109 / 345 / 2{,}505$ for SGD, Aegis 2.0, LLMSQL, and Bitext). This pilot ($\epsilon=0.05$) is used solely to size $G^*$; all primary comparisons operate at validation-locked accuracy budgets ($0.25$, $0.50$, and $1.00\text{ pp}$).

\subsection{Baseline Adaptations to Constrained SDMs}
\label{app:baselines}

Because prior watermarking methods target single-label APIs, free-text generation, or sequential agent trajectories, we adapt each family to tree-constrained SDMs while preserving its official upstream mechanism verbatim and adding only the minimal scaffolding required to respect $\mathcal{C}$:
\begin{itemize}
    \item \textbf{\textsc{DAWN (origin)} and \textsc{DAWN}~\cite{szyller_dawn_2021}.} \textsc{DAWN (origin)} applies independent node-level green selection inside $\{y \in \mathcal{Y}_k : r_k(y) \le \epsilon\}$ without checking $\mathcal{C}$, returning the most probable green candidate (or $\arg\max p_k$ if none exists). Its schema-aware counterpart \textsc{DAWN} initializes at $\mathbf{y}^\circ$ and visits nodes in parent-before-child order: if node $k$'s label is not green under $c_k$, it switches to the highest-probability green label among candidates that remain compatible with all other fixed nodes and lie within $\epsilon$ of the best feasible candidate at node $k$. Both use exact binomial testing over node-local units.
    \item \textbf{\textsc{SeqWM (origin)} and \textsc{SeqWM}~\cite{an_sequential_2026}.} \textsc{SeqWM (origin)} invokes its official upstream multi-channel selection rule over lexicographically ordered feasible configuration strings as candidate actions, conditioning on the sliding window of previously selected request configurations and detecting with official random-key sliding-window calibration. Its schema-aware adaptation \textsc{SeqWM} first prunes labels without feasible subtree completions, then decodes top-down along $\mathcal{G}$, restricting each child to labels compatible with its chosen parent and selecting a green candidate within $\epsilon$ of the conditional optimum using ancestor-bound context $(b(s), \mathrm{id}(q_k), \mathbf{y}_{\mathrm{anc}(k)})$.
    \item \textbf{\textsc{KGW}~\cite{kirchenbauer_watermark_2024} and \textsc{SWEET}~\cite{lee_who_2024}.} Both preserve their official upstream logit-biasing rules, overriding only the green-list lookup to read from node-local PRF bits $\omega_k(y)$ at $\gamma=0.5$. Biased log-probabilities are converted to regrets and decoded via the same constrained tree min-sum solver as \textsc{B-TreeWM}, guaranteeing $0\%$ schema violations. \textsc{SWEET} additionally preserves its official entropy gate $\tau_H$, biasing and natively counting only nodes whose Shannon entropy exceeds $\tau_H$.
    \item \textbf{\textsc{SynthID-Text}~\cite{dathathri_scalable_2024}.} We enumerate feasible configurations $\mathbf{y} \in \mathcal{C}$ as the tournament vocabulary, construct the annealed target distribution $q_{\mathcal{C}}(\mathbf{y}) \propto \mathbb{1}[\mathbf{y} \in \mathcal{C}] \exp(-R(\mathbf{y})/T)$, apply the official $4$-layer tournament scoring update using path-level $g$-values derived from $(b(s), \mathbf{y})$, and sample deterministically via a public key-free uniform draw. Because configurations are full-tuple paths, evidence units require complete $K$-tuple retention. \textsc{SynthID-Text} is omitted on LLMSQL ($K=8$) and Bitext ($K=2$) due to combinatorial enumeration scaling in deep schemas.
    \item \textbf{\textsc{Gumbel-Max}~\cite{kuditipudi_robust_2024}.} Following the Gumbel-Max selection rule $\arg\max u_k(y)^{1/p_k(y)}$, we map nodewise uniforms $u_k(y) \sim \mathrm{PRF}_\kappa(c_k, y)$ to additive Gumbel-perturbed regrets $r_k(y) + T \log(-\log u_k(y))$ and solve the exact tree min-sum problem over $\mathcal{C}$. Detection uses the official Gamma tail over $-\sum_{u \in \mathcal{U}} \ln(1 - u)$.
\end{itemize}

\subsection{Validation Grid Search and Budget-Locking Protocol}
\label{app:grids}

For every method and dataset, hyperparameters are swept exclusively on the validation split over predetermined strength grids (\Cref{tab:app_grids}). Initial SGD calibration used a dense $0.25\text{ pp}$-spaced validation sweep; cross-domain runs use an $8$--$14$-point thinning covering the full $0.0$--$1.0\text{ pp}$ operating range (extended on Bitext when discrete thresholds stepped past a budget). At each target validation accuracy-loss budget ($0.25$, $0.50$, and $1.00\text{ pp}$), we select the grid point whose validation accuracy loss does not exceed the budget and yields the highest detection power (breaking ties by smallest median $p$-value). All selected parameters are locked before evaluating any test block.

\begin{table}[ht]
\centering
\caption{Hyperparameter search grids and validation-locked operating points across domains (matching the $0.50\text{ pp}$ operating budget; SGD also locks $0.25$ and $1.00\text{ pp}$).}
\label{tab:app_grids}
\footnotesize
\setlength{\tabcolsep}{4pt}
\resizebox{\textwidth}{!}{%
\begin{tabular}{@{}llcl@{}}
\toprule
Method & Tuned Parameter & Grid Size & Validation Search Grid (and Locked $0.50\text{ pp}$ Points: SGD / Aegis / LLMSQL / Bitext) \\
\midrule
\textbf{\textsc{B-TreeWM}} & Request regret budget $\epsilon$ & 8--10 & $\{0.03, 0.04, 0.05, 0.085, 0.125, 0.175, 0.2125, 0.275, 0.34, 0.4\}$ (0.175 / 0.175 / 0.125 / 0.05) \\
\textsc{DAWN} & Node regret budget $\epsilon$ & 8 & $\{0.05, 0.085, 0.125, 0.175, 0.2125, 0.275, 0.34, 0.4\}$ (0.2125 / 0.2125 / 0.175 / 0.2125) \\
\textsc{SeqWM} & Conditional node budget $\epsilon$ & 8 & $\{0.05, 0.085, 0.125, 0.175, 0.2125, 0.275, 0.34, 0.4\}$ (0.20 / 0.125 / 0.125 / 0.125) \\
\textsc{KGW} & Green-list logit bias $\delta$ & 7 & $\{0.2, 0.35, 0.5, 0.65, 0.75, 1.0, 1.5\}$ (0.5 / 0.5 / 0.5 / 0.35) \\
\textsc{SWEET} & Entropy $\tau_H$ $\times$ logit bias $\delta$ & 14--16 & $\tau_H \in \{0.3, 0.6\} \times \delta \in \{0.2, 0.3, 0.4, 0.5, 0.6, 0.775, 1.0, 1.5\}$ ((0.3, 0.5) / (0.3, 0.6) / (0.3, 0.5) / (0.3, 0.4)) \\
\textsc{Gumbel-Max} & Gumbel temperature $T$ & 7--10 & $\{0.005, 0.01, 0.015, 0.02, 0.03, 0.04, 0.055, 0.065, 0.075, 0.095\}$ (0.055 / 0.055 / 0.03 / 0.01) \\
\textsc{SynthID-Text} & Tournament temperature $T$ & 7 & $\{0.02, 0.035, 0.045, 0.055, 0.0675, 0.08, 0.1\}$ (0.055 / 0.055 / -- / --) \\
\bottomrule
\end{tabular}%
}
\end{table}

\subsection{Formal Metric Definitions}
\label{app:metrics}

Every quantitative metric in the paper and appendix is computed identically across all methods without method-specific branching:
\begin{itemize}
    \item \textbf{Utility Loss ($\Delta\text{Acc}$ and Max $\Delta R$).} Let $\mathrm{Acc}(\hat{\mathbf{y}})$ be exact joint match across all $K$ nodes and $\mathrm{Acc}(\mathbf{y}_{\mathrm{base}})$ be the accuracy of the method's unwatermarked counterpart. We report $\Delta\text{Acc} = 100(\mathrm{Acc}(\hat{\mathbf{y}}) - \mathrm{Acc}(\mathbf{y}_{\mathrm{base}}))$ in percentage points (pp) alongside $95\%$ confidence intervals from $2{,}000$ group-clustered bootstrap resamples~\cite{efron_bootstrap_1979}. Worst-case per-request distortion is $\text{Max }\Delta R = \max_i (R(\hat{\mathbf{y}}_i) - R(\mathbf{y}_{\mathrm{base}, i}))$.
    \item \textbf{Margin Strata and Confident Loss Share.} Ordering all requests by their key-independent clean constrained margin $\Delta_{\mathcal{C}}$, we partition each test set into three disjoint strata: \emph{Strong Boundary} (the bottom $10\%$ of requests with smallest $\Delta_{\mathcal{C}}$), \emph{Transition} (remaining requests with $\Delta_{\mathcal{C}} \le 0.25$), and \emph{Confident} (high-confidence requests with $\Delta_{\mathcal{C}} > 0.25$). Confident Loss Share is the fraction of total accuracy loss $\sum_{i \in \mathrm{Conf}} \Delta\text{Acc}_i / \sum_{i} \Delta\text{Acc}_i$ falling inside the Confident stratum.
    \item \textbf{Detection Power and Median $p$-value.} Under universal capacity screening ($J=16$ auxiliary keys independent of $\kappa$), an owner retains only nodes whose decoded label varies across auxiliary decodes and deduplicates $(b(s), \mathrm{id}(q_k), \hat{y}_k)$ payloads into $N = |\mathcal{U}|$ units per audit block. \textbf{Power} is the empirical rejection rate at $\alpha = 10^{-6}$ across $500$ block-key audits ($300$ on Aegis 2.0), paired with \textbf{Median $p$} (evaluated via exact binomial tail for all Bernoulli/green-list schemes and via Gamma tail over $-\sum_{u \in \mathcal{U}} \ln(1 - u)$ for \textsc{Gumbel-Max}).
    \item \textbf{Operational Resilience Metrics.} \emph{Mixed-log dilution} mixes watermarked traffic at fraction $f \in \{0.50, 0.25, 0.10\}$ with clean counterpart traffic. \emph{Selective audit screening} screens only a random fraction $p_{\mathrm{scr}} \in \{0.50, 0.25, 0.10\}$ of audit logs using the owner's clean model and discards unscreened records (contrasted with counting unscreened records unfiltered). \emph{Sub-problem retention} retains each node independently with probability $o \in \{0.8, 0.6, 0.4, 0.2\}$. \emph{Format perturbations} evaluate option reordering, whitespace jitter, and lexical/punctuation edits on block 1 before and after canonicalized SimHash.
    \item \textbf{Active Boundary Probing.} Evaluated across $3$ cross-validation folds $\times 100$ keys ($300$ trials) on pre-cached atomic edit path pools. \emph{White-box selection} queries distinct-bucket informative states ($I_\epsilon(s) \neq \emptyset$) found on the owner's clean model up to budget $q \in \{8, 16, 24, 32\}$. \emph{Black-box probing} executes \emph{Bisection}, \emph{MCTS} (key-blind UCT~\cite{kocsis_bandit_2006} over roots rewarding newly discovered flip buckets), or \emph{Uniform Random} queries up to budget $B \in \{128, 256, 512\}$, scoring deduplicated informative units from the submitted flip-pair endpoints ($\mathrm{AUC}$ and $\mathrm{TPR@1\%\,FPR}$). Deployment shifts evaluate temperature scaling ($\times 0.8$, $\times 1.25$) and system prompt rewriting.
    \item \textbf{Runtime Stages.} Measured single-threaded on CPU over $5$ rotated passes across the full test sets with garbage collection disabled during timing, splitting key-independent setup (\emph{Prepare}) from keyed optimization (\emph{Decode}).
\end{itemize}

\clearpage
\section{Clean Base Decoders and Unconstrained vs.\ Schema-Aware Baselines}
\label{app:clean}

\subsection{Unwatermarked Base Decoders and Chaining Pathology}

Before embedding any watermark, different method families decode relative to distinct unwatermarked baselines: unconstrained nodewise argmax (\emph{Clean Marginal}, base for \textsc{DAWN (origin)}), global constrained minimum-regret MAP (\emph{Clean Constrained}, base for \textsc{B-TreeWM}, \textsc{DAWN}, \textsc{KGW}, \textsc{SWEET}, \textsc{SynthID-Text}, and \textsc{Gumbel-Max}), and top-down greedy chaining (\emph{Clean Chained}, base for \textsc{SeqWM}). In \Cref{tab:app_clean}, unconstrained argmax violates domain schemas on $17.88\%$--$39.34\%$ of requests and forfeits $7.44$--$23.28\text{ pp}$ joint accuracy. Meanwhile, \emph{Clean Chained} incurs $1.60\times$--$2.00\times$ higher mean model regret $R(\mathbf{y})$ across every domain because greedy root commitment ignores downstream child likelihoods; even when correlated errors nudge joint match slightly upward on SGD or LLMSQL, per-node accuracy on LLMSQL drops ($89.88\%$ vs.\ $91.12\%$), and whenever child evidence disambiguates the root, chaining collapses ($-1.91\text{ pp}$ on Aegis 2.0 and $-17.33\text{ pp}$, losing $2{,}180$ requests, on Bitext). Reporting $\Delta\text{Acc}$ relative to each method's own clean counterpart therefore decouples watermark distortion from base-decoder biases.

\begin{table}[ht]
\centering
\caption{Comparison of unwatermarked base decoders across all four domains: Clean Marginal (unconstrained nodewise argmax), Clean Constrained (global MAP over $\mathcal{C}$), and Clean Chained (greedy root-to-leaf decoding).}
\label{tab:app_clean}
\footnotesize
\setlength{\tabcolsep}{4.5pt}
\resizebox{\textwidth}{!}{%
\begin{tabular}{@{}llcccccc@{}}
\toprule
Dataset (Reqs) & Base Decoder & Joint Acc & Node Acc & Root Acc & Non-Root Acc & Mean Regret $R(\mathbf{y})$ & Illegal Rate \\
\midrule
\multirow{3}{*}{\textbf{SGD} (21,398)}
 & Clean Marginal & 48.34\% & 73.88\% & 80.75\% & 71.05\% & 0.0000 & 39.34\% \\
 & Clean Constrained & 71.62\% & 81.07\% & 80.12\% & 81.47\% & \textbf{0.1602} & 0.00\% \\
 & Clean Chained & 73.15\% & 82.86\% & 80.75\% & 83.74\% & 0.2564 ($1.60\times$) & 0.00\% \\
\midrule
\multirow{3}{*}{\textbf{Aegis 2.0} (8,182)}
 & Clean Marginal & 56.70\% & 74.66\% & 74.74\% & 74.62\% & 0.0000 & 17.88\% \\
 & Clean Constrained & \textbf{64.14\%} & \textbf{75.67\%} & \textbf{75.63\%} & \textbf{75.69\%} & \textbf{0.0394} & 0.00\% \\
 & Clean Chained & 62.23\% & 73.62\% & 74.74\% & 73.06\% & 0.0788 ($2.00\times$) & 0.00\% \\
\midrule
\multirow{3}{*}{\textbf{LLMSQL} (5,311)}
 & Clean Marginal & 54.30\% & 88.12\% & 96.72\% & 86.90\% & 0.0000 & 34.74\% \\
 & Clean Constrained & 69.44\% & \textbf{91.12\%} & \textbf{96.84\%} & \textbf{90.31\%} & \textbf{0.2141} & 0.00\% \\
 & Clean Chained & 70.08\% & 89.88\% & 96.72\% & 88.90\% & 0.3471 ($1.62\times$) & 0.00\% \\
\midrule
\multirow{3}{*}{\textbf{Bitext} (12,525)}
 & Clean Marginal & 74.59\% & 86.48\% & 79.67\% & 93.29\% & 0.0000 & 21.20\% \\
 & Clean Constrained & \textbf{93.89\%} & \textbf{95.49\%} & \textbf{97.09\%} & \textbf{93.89\%} & \textbf{0.0962} & 0.00\% \\
 & Clean Chained & 76.56\% & 78.12\% & 79.67\% & 76.56\% & 0.1764 ($1.83\times$) & 0.00\% \\
\bottomrule
\end{tabular}%
}
\end{table}

\subsection{Original Unconstrained vs.\ Schema-Aware Baselines}
\label{app:tier1}

To verify empirically why prior classification and trajectory watermarks cannot be deployed unaltered on SDMs, \Cref{tab:app_tier1} contrasts the original constraint-unaware formulations (\textsc{DAWN (origin)} and \textsc{SeqWM (origin)}) against their schema-enforcing adaptations (\textsc{DAWN} and \textsc{SeqWM}) at the $0.50\text{ pp}$ budget. \textsc{DAWN (origin)} emits $18.5\%$--$39.7\%$ illegal outputs whose detection power collapses to $0.000$--$0.213$ once a downstream MAP consistency-repair filter is applied (or sacrifices up to $4.29\text{ pp}$ accuracy under minimum-Hamming feasible projection, labeled \textit{Ham}). Meanwhile, \textsc{SeqWM (origin)} degrades joint accuracy by $56.27$--$85.40\text{ pp}$, collapses under gateway request shuffling (\textit{shuf}, $0.010$--$0.050$ power) relative to request dropping (\textit{drop}), and fails on $K=8$ LLMSQL ($0.130$ power). Both original variants are therefore excluded from the main legal-baseline comparison in favor of their $100\%$-legal counterparts.

\begin{table}[ht]
\centering
\caption{Diagnostic contrasting original constraint-unaware formulations (\textsc{DAWN (origin)}, \textsc{SeqWM (origin)}) against $100\%$-legal schema-aware adaptations (\textsc{DAWN}, \textsc{SeqWM}) at the $0.50\text{ pp}$ budget.}
\label{tab:app_tier1}
\footnotesize
\setlength{\tabcolsep}{4pt}
\resizebox{\textwidth}{!}{%
\begin{tabular}{@{}llccccc@{}}
\toprule
Dataset & Family & Variant (Locked Param) & Illegal \% & Acc ($\Delta$ vs.\ Own) & Gap vs.\ Constrained MAP & Power / Post-Hoc Repair or Shuffle \\
\midrule
\multirow{4}{*}{\textbf{SGD}}
 & \textsc{DAWN} & \textsc{DAWN (origin)} (0.20) & \textbf{39.7\%} & 47.94\% ($-0.40$) & $-23.68\text{ pp}$ & 1.000 $\to$ MAP \textbf{0.020} / Ham $-2.73\text{ pp}$ \\
 & & \textsc{DAWN} (0.2125) & \textbf{0.0\%} & 71.26\% ($-0.35$) & $-0.35\text{ pp}$ & 1.000 (natively feasible) \\
 & \textsc{SeqWM} & \textsc{SeqWM (origin)} & free text & 11.83\% & $-59.79\text{ pp}$ & 1.000 / shuf \textbf{0.010} / drop 0.940 \\
 & & \textsc{SeqWM} (0.20) & \textbf{0.0\%} & 72.73\% ($-0.42$) & $+1.11\text{ pp}$ & 1.000 (max $\Delta R = 4.661$) \\
\midrule
\multirow{4}{*}{\textbf{Aegis 2.0}}
 & \textsc{DAWN} & \textsc{DAWN (origin)} (0.125) & \textbf{18.5\%} & 56.34\% ($-0.35$) & $-7.80\text{ pp}$ & 1.000 $\to$ MAP \textbf{0.213} / Ham $-1.21\text{ pp}$ \\
 & & \textsc{DAWN} (0.2125) & \textbf{0.0\%} & 63.68\% ($-0.47$) & $-0.47\text{ pp}$ & 1.000 (natively feasible) \\
 & \textsc{SeqWM} & \textsc{SeqWM (origin)} & free text & 7.87\% & $-56.27\text{ pp}$ & 1.000 / shuf \textbf{0.050} / drop 0.817 \\
 & & \textsc{SeqWM} (0.125) & \textbf{0.0\%} & 62.13\% ($-0.10$) & $-2.01\text{ pp}$ & 1.000 (max $\Delta R = 1.999$) \\
\midrule
\multirow{4}{*}{\textbf{LLMSQL}}
 & \textsc{DAWN} & \textsc{DAWN (origin)} (0.085) & \textbf{34.9\%} & 54.20\% ($-0.10$) & $-15.24\text{ pp}$ & 0.998 $\to$ MAP \textbf{0.000} / Ham \textbf{0.028} ($-4.29$) \\
 & & \textsc{DAWN} (0.175) & \textbf{0.0\%} & 69.09\% ($-0.35$) & $-0.35\text{ pp}$ & 1.000 (natively feasible) \\
 & \textsc{SeqWM} & \textsc{SeqWM (origin)} & free text & 0.22\% & $-69.22\text{ pp}$ & \textbf{0.130} / shuf \textbf{0.020} / drop \textbf{0.030} \\
 & & \textsc{SeqWM} (0.125) & \textbf{0.0\%} & 69.75\% ($-0.33$) & $+0.31\text{ pp}$ & 0.806 (max $\Delta R = 2.535$) \\
\midrule
\multirow{4}{*}{\textbf{Bitext}}
 & \textsc{DAWN} & \textsc{DAWN (origin)} (0.175) & \textbf{21.3\%} & 74.11\% ($-0.48$) & $-19.78\text{ pp}$ & 1.000 $\to$ MAP \textbf{0.010} / Ham 0.612 ($-3.44$) \\
 & & \textsc{DAWN} (0.2125) & \textbf{0.0\%} & 93.39\% ($-0.50$) & $-0.50\text{ pp}$ & 1.000 (natively feasible) \\
 & \textsc{SeqWM} & \textsc{SeqWM (origin)} & free text & 8.49\% & $-85.40\text{ pp}$ & 1.000 / shuf \textbf{0.010} / drop 0.570 \\
 & & \textsc{SeqWM} (0.125) & \textbf{0.0\%} & 76.26\% ($-0.30$) & $-17.63\text{ pp}$ & 1.000 (inherits base $-17.33\text{ pp}$) \\
\bottomrule
\end{tabular}%
}
\end{table}

\clearpage
\section{Multi-Budget Sensitivity, Margin-Stratified Protection, and Capacity Sources}
\label{app:budgets}

This section substantiates two claims from \Cref{sec:main_results}: (i) \textsc{B-TreeWM}'s detection significance and worst-case regret wall hold across tight ($0.25\text{ pp}$), matched ($0.50\text{ pp}$), and permissive ($1.00\text{ pp}$) validation budgets, and (ii) \textsc{B-TreeWM} extracts capacity from near-tie margins and topological constraint frustration without leaking errors into high-confidence queries.

\subsection{SGD Three-Budget Comparison and DSTC8 Sub-Metrics}

\Cref{tab:app_sgd_budgets} reports accuracy loss ($\Delta\text{Acc}$), detection power, median $p$-value, and worst-case extra regret ($\text{Max }\Delta R$) across all three validation-locked budgets on SGD. At every budget tier, \textsc{B-TreeWM} achieves $1.000$ detection power with the strongest median $p$-value ($9.52\times 10^{-26}$, $8.55\times 10^{-36}$, and $1.00\times 10^{-54}$) while strictly bounding $\text{Max }\Delta R \le \epsilon$ ($0.125$, $0.175$, and $0.250$). By contrast, \textsc{SeqWM} incurs worst-case regret up to $4.746$, and \textsc{KGW}, \textsc{SWEET}, and \textsc{Gumbel-Max} reach $0.628$--$1.597$. On official DSTC8 SGD sub-metrics at the $0.50\text{ pp}$ budget, \textsc{B-TreeWM} shifts intent, average slot, and joint slot accuracy by $-0.14$, $-0.17$, and $-0.41\text{ pp}$ (seen $-0.53\text{ pp}$, unseen $-0.31\text{ pp}$), matching \textsc{DAWN} ($-0.09 / -0.18 / -0.32$), \textsc{KGW} ($-0.06 / -0.19 / -0.28$), and \textsc{Gumbel-Max} ($-0.15 / -0.16 / -0.35$).

\begin{table}[ht]
\centering
\caption{SGD three-budget sensitivity comparison ($0.25$, $0.50$, and $1.00\text{ pp}$ validation budgets; universal screening $J=16$, $\alpha=10^{-6}$). $\Delta\text{Acc}$ reports test joint accuracy loss (pp) relative to each method's own clean counterpart.}
\label{tab:app_sgd_budgets}
\footnotesize
\setlength{\tabcolsep}{5pt}
\begin{tabular}{@{}llccccc@{}}
\toprule
Budget & Method & Param & Test $\Delta\text{Acc}$ Loss (pp) [95\% CI] & Power & Median $p$ & Max $\Delta R$ \\
\midrule
\multirow{7}{*}{\textbf{0.25 pp}}
 & \textbf{\textsc{B-TreeWM}} & 0.125 & $0.18$ [0.07, 0.28] & \textbf{1.000} & \textbf{9.52e-26} & \textbf{0.125} \\
 & \textsc{SWEET} & 0.4 & $0.19$ [0.07, 0.31] & 1.000 & 2.71e-20 & 0.653 \\
 & \textsc{KGW} & 0.35 & $0.14$ [0.04, 0.25] & 1.000 & 4.72e-19 & 0.628 \\
 & \textsc{DAWN} & 0.14 & $0.19$ [0.12, 0.25] & 1.000 & 1.93e-16 & 0.359 \\
 & \textsc{SeqWM} & 0.125 & $0.17$ [0.08, 0.27] & 0.998 & 5.24e-14 & 4.549 \\
 & \textsc{Gumbel-Max} & 0.04 & $0.15$ [0.04, 0.25] & 0.994 & 3.39e-13 & 0.727 \\
 & \textsc{SynthID-Text} & 0.035 & \textbf{0.05} [-0.06, 0.16] & 0.906 & 5.56e-10 & 0.517 \\
\midrule
\multirow{7}{*}{\textbf{0.50 pp}}
 & \textbf{\textsc{B-TreeWM}} & 0.175 & $0.36$ [0.23, 0.50] & \textbf{1.000} & \textbf{8.55e-36} & \textbf{0.175} \\
 & \textsc{DAWN} & 0.2125 & $0.35$ [0.26, 0.45] & 1.000 & 1.12e-28 & 0.565 \\
 & \textsc{KGW} & 0.5 & $0.27$ [0.14, 0.41] & 1.000 & 9.96e-27 & 0.905 \\
 & \textsc{SWEET} & 0.5 & $0.26$ [0.13, 0.40] & 1.000 & 1.08e-26 & 0.905 \\
 & \textsc{SeqWM} & 0.2 & $0.42$ [0.29, 0.55] & 1.000 & 1.97e-23 & 4.661 \\
 & \textsc{Gumbel-Max} & 0.055 & $0.33$ [0.20, 0.46] & 1.000 & 4.12e-19 & 1.055 \\
 & \textsc{SynthID-Text} & 0.055 & \textbf{0.18} [0.04, 0.32] & 0.998 & 3.08e-15 & 0.841 \\
\midrule
\multirow{7}{*}{\textbf{1.00 pp}}
 & \textbf{\textsc{B-TreeWM}} & 0.25 & $0.78$ [0.60, 0.94] & \textbf{1.000} & \textbf{1.00e-54} & \textbf{0.250} \\
 & \textsc{KGW} & 0.75 & $0.72$ [0.54, 0.89] & 1.000 & 2.90e-42 & 1.597 \\
 & \textsc{DAWN} & 0.275 & $0.63$ [0.52, 0.74] & 1.000 & 4.37e-42 & 0.780 \\
 & \textsc{SWEET} & 0.775 & $0.75$ [0.59, 0.93] & 1.000 & 5.63e-41 & 1.597 \\
 & \textsc{SeqWM} & 0.275 & $0.75$ [0.59, 0.90] & 1.000 & 1.18e-34 & 4.746 \\
 & \textsc{Gumbel-Max} & 0.075 & $0.75$ [0.59, 0.90] & 1.000 & 6.87e-29 & 1.416 \\
 & \textsc{SynthID-Text} & 0.08 & \textbf{0.60} [0.43, 0.78] & 1.000 & 1.06e-26 & 1.207 \\
\bottomrule
\end{tabular}
\end{table}

\subsection{Margin-Stratified Utility Isolation and Capacity Decomposition}

First, \Cref{tab:app_layers} tests whether watermarking distorts high-confidence predictions by stratifying accuracy losses by clean constrained margin $\Delta_{\mathcal{C}}$ across all $4$ domains $\times$ $3$ validation budgets ($12$ settings). \textsc{B-TreeWM} is the sole method maintaining strictly $0.0\%$ high-confidence accuracy loss across all $12/12$ cells. Even \textsc{DAWN}, which enforces single-node feasibility, leaks $6.5\%$--$22.2\%$ of its loss into confident traffic at the $1.00\text{ pp}$ budget because its per-node $\epsilon$ exceeds $0.25$ and permits multi-node sequential shifts, while logit and sampling baselines leak $9.1\%$--$46.1\%$.

Second, \Cref{tab:app_cap_sources} diagnoses \emph{why} \textsc{B-TreeWM} succeeds even when exact probability ties never happen: exact ties ($\Delta_{\mathcal{C}} = 0$) are $0.0\%$ on every dataset, and $92.5\%$--$94.1\%$ of high-entropy nodes ($H > 0.6$ nats) actually lie outside $\mathcal{F}_{0.05}$. To decompose where detection capacity resides, we classify requests at $\epsilon=0.05$ into single-node near-ties, constraint frustration ($\Phi_\epsilon$, globally valid tuples within $\epsilon$ despite locally confident marginals), and outer-margin queries ($\Delta_{\mathcal{C}} > 0.05$). At $\epsilon=0.05$, $41.1\%$--$78.7\%$ of verifiable evidence originates from constraint frustration; as the regret budget expands to the matched $0.50\text{ pp}$ operating points ($\epsilon=0.175$ on SGD/Aegis 2.0 and $0.125$ on LLMSQL), outer-margin near-ties enter the trust region while constraint frustration still supplies $13.7\%$--$53.9\%$ of evidence across the three main domains ($78.7\%$ on Bitext).

\begin{table}[ht]
\centering
\caption{High-confidence traffic accuracy loss share (\%) across all $4$ domains $\times$ $3$ validation budgets ($0.25 / 0.50 / 1.00\text{ pp}$), plus SGD $0.50\text{ pp}$ breakdown across Strong Boundary ($10.0\%$ of requests), Transition ($8.6\%$), and Confident ($81.4\%$) traffic.}
\label{tab:app_layers}
\footnotesize
\setlength{\tabcolsep}{4pt}
\resizebox{\textwidth}{!}{%
\begin{tabular}{@{}lcccc|c@{}}
\toprule
Method & SGD (0.25 / 0.50 / 1.00) & Aegis 2.0 (0.25 / 0.50 / 1.00) & LLMSQL (0.25 / 0.50 / 1.00) & Bitext (0.25 / 0.50 / 1.00) & SGD 0.50\,pp (Strong / Trans. / Conf.) \\
\midrule
\textbf{\textsc{B-TreeWM}} & \textbf{0.0 / 0.0 / 0.0} & \textbf{0.0 / 0.0 / 0.0} & \textbf{0.0 / 0.0 / 0.0} & \textbf{0.0 / 0.0 / 0.0} & 68.3\% / 31.7\% / \textbf{0.0\%} \\
\textsc{DAWN} & 0.0 / 0.0 / 11.9 & 0.0 / 0.0 / 10.4 & 0.0 / 0.0 / 6.5 & 0.0 / 0.0 / 22.2 & 61.6\% / 38.4\% / 0.0\% \\
\textsc{Gumbel-Max} & 7.2 / 17.5 / 31.9 & 8.3 / 13.7 / 24.3 & 0.0 / 0.5 / 9.1 & 0.0 / 0.0 / 0.0 & 49.8\% / 32.7\% / 17.5\% \\
\textsc{KGW} & -0.3 / 7.3 / 35.7 & 24.2 / 18.6 / 36.8 & 1.4 / 16.8 / 45.0 & 0.0 / -0.1 / 11.9 & 54.0\% / 38.7\% / 7.3\% \\
\textsc{SWEET} & 2.0 / 7.4 / 36.6 & 25.7 / 23.9 / 37.6 & 6.6 / 16.6 / 46.1 & 0.0 / 0.9 / 14.1 & 53.0\% / 39.6\% / 7.4\% \\
\textsc{SeqWM} & 24.3 / 30.2 / 38.0 & 21.4 / 21.4 / 39.2 & -7.7 / 2.0 / 14.6 & -30.9 / 19.0 / 24.0 & 39.1\% / 30.7\% / 30.2\% \\
\textsc{SynthID-Text} & 3.6 / 12.2 / 30.9 & 0.0 / 10.0 / 16.9 & -- & -- & 54.4\% / 33.5\% / 12.2\% \\
\bottomrule
\end{tabular}%
}
\end{table}

\begin{table}[ht]
\centering
\caption{Capacity source decomposition across domains: request share with capacity at $\epsilon=0.05$ and share of verifiable evidence units contributed by single-node near-ties, topological constraint frustration ($\Phi_{0.05}$), and outer margins ($\Delta_{\mathcal{C}} > 0.05$).}
\label{tab:app_cap_sources}
\footnotesize
\setlength{\tabcolsep}{4pt}
\resizebox{\textwidth}{!}{%
\begin{tabular}{@{}lcccc|cccc@{}}
\toprule
 & \multicolumn{4}{c|}{\textbf{$\epsilon = 0.05$} + Exact Ties} & \multicolumn{4}{c}{\textbf{Matched $0.50\text{ pp}$ Budget}} \\
Dataset & Exact Ties & Total In-Band Req. & Near-Tie Units & Frustration Units & Locked $\epsilon$ & Outer-Margin Units & Near-Tie Units & Frustration Units \\
\midrule
\textbf{SGD} & 0.0\% & 3.77\% & 39.6\% & \textbf{60.4\%} & 0.175 & 70.2\% & 12.6\% & 17.3\% \\
\textbf{Aegis 2.0} & 0.0\% & 6.06\% & 58.9\% & \textbf{41.1\%} & 0.175 & 66.1\% & 20.2\% & 13.7\% \\
\textbf{LLMSQL} & 0.0\% & 10.79\% & 22.5\% & \textbf{77.5\%} & 0.125 & 31.4\% & 14.7\% & \textbf{53.9\%} \\
\textbf{Bitext} & 0.0\% & 3.26\% & 21.3\% & \textbf{78.7\%} & 0.050 & 0.0\% & 21.3\% & \textbf{78.7\%} \\
\bottomrule
\end{tabular}%
}
\end{table}

\clearpage
\section{Operational Resilience: Dilution, Screening, Truncation, and Format Noise}
\label{app:robustness}

Real-world API auditing encounters mixed logs from watermarked and unwatermarked deployments, compute caps that limit how many logs can be screened with the owner's model, dropped sub-problem fields at gateways, and surface prompt edits. This appendix tests each operational threat systematically against all legal baselines.

\subsection{Mixed-Traffic Dilution and Compute-Limited Audit Screening}

\Cref{tab:app_screening} evaluates two deployment constraints at the matched $0.50\text{ pp}$ budget across SGD, Aegis 2.0, and LLMSQL: (i) \emph{Mixed-Traffic Dilution}, where only fraction $f \in \{0.50, 0.25\}$ of logged requests carry the watermark alongside clean traffic, and (ii) \emph{Compute-Limited Screening}, where the owner runs clean-model screening on only a random fraction $p_{\mathrm{scr}} \in \{0.50, 0.25, 0.10\}$ of logs. Discarding unscreened queries (\emph{Selective Screening}) decisively beats pooling unscreened confident traffic into the binomial sum (\emph{Unfiltered Pooling}) across every domain ($0.962$ vs.\ $0.078$ at $p_{\mathrm{scr}}=0.25$ on SGD; $0.928$ vs.\ $0.006$ at $p_{\mathrm{scr}}=0.50$ on LLMSQL). Moreover, \textsc{B-TreeWM} outperforms every constraint-aware baseline on both mixed-log dilution and selective screening across all three domains.

\begin{table}[ht]
\centering
\caption{Detection power ($\alpha=10^{-6}$) under mixed-log watermark dilution ($f \in \{0.50, 0.25\}$) and compute-limited audit screening ($p_{\mathrm{scr}} \in \{0.50, 0.25, 0.10\}$) at the matched $0.50\text{ pp}$ budget. Under full unscreened logs ($f{=}1$, no screening), \textsc{B-TreeWM} scores $0.030$ (SGD), $0.210$ (Aegis 2.0), and $0.000$ (LLMSQL).}
\label{tab:app_screening}
\footnotesize
\setlength{\tabcolsep}{3.8pt}
\resizebox{\textwidth}{!}{%
\begin{tabular}{@{}llcccc@{}}
\toprule
Dataset & Method (0.50\,pp) & Full Screened ($f{=}1$) & Mixed Log ($f{=}0.50 / 0.25$) & Selective Screening ($p_{\mathrm{scr}}{=}0.50 / 0.25 / 0.10$) & Unfiltered Pooling ($p_{\mathrm{scr}}{=}0.50 / 0.25 / 0.10$) \\
\midrule
\multirow{7}{*}{\textbf{SGD}}
 & \textbf{\textsc{B-TreeWM}} (0.175) & \textbf{1.000} & \textbf{0.898} / \textbf{0.074} & \textbf{1.000 / 0.962 / 0.192} & 0.298 / 0.078 / 0.044 \\
 & \textsc{DAWN} (0.2125) & 1.000 & 0.690 / 0.034 & 1.000 / 0.764 / 0.078 & 0.002 / 0.000 / 0.002 \\
 & \textsc{KGW} (0.5) & 1.000 & 0.638 / 0.020 & 0.998 / 0.744 / 0.080 & \textbf{0.436} / \textbf{0.158} / 0.104 \\
 & \textsc{SWEET} (0.5) & 1.000 & 0.624 / 0.020 & 0.998 / 0.736 / 0.070 & 0.420 / 0.156 / 0.098 \\
 & \textsc{SeqWM} (0.2) & 1.000 & 0.570 / 0.008 & 0.998 / 0.616 / 0.040 & 0.184 / 0.068 / 0.040 \\
 & \textsc{Gumbel-Max} (0.055) & 1.000 & 0.366 / 0.016 & 0.962 / 0.446 / 0.024 & 0.302 / \textbf{0.158} / \textbf{0.114} \\
 & \textsc{SynthID-Text} (0.055) & 0.998 & 0.190 / 0.002 & 0.810 / 0.206 / 0.006 & 0.066 / 0.026 / 0.024 \\
\midrule
\multirow{7}{*}{\textbf{Aegis 2.0}}
 & \textbf{\textsc{B-TreeWM}} (0.175) & 1.000 & \textbf{0.990} / \textbf{0.087} & \textbf{1.000 / 0.993 / 0.333} & 0.723 / 0.437 / 0.257 \\
 & \textsc{DAWN} (0.2125) & 1.000 & 0.977 / 0.083 & \textbf{1.000 / 0.993} / 0.343 & 0.403 / 0.167 / 0.083 \\
 & \textsc{SWEET} (0.6) & 1.000 & 0.970 / 0.073 & \textbf{1.000} / 0.973 / 0.313 & \textbf{0.973} / \textbf{0.840} / \textbf{0.737} \\
 & \textsc{SeqWM} (0.125) & 1.000 & 0.910 / 0.027 & 1.000 / 0.867 / 0.083 & 0.730 / 0.363 / 0.223 \\
 & \textsc{KGW} (0.5) & 1.000 & 0.860 / 0.043 & 1.000 / 0.857 / 0.197 & 0.783 / 0.540 / 0.370 \\
 & \textsc{Gumbel-Max} (0.055) & 1.000 & 0.737 / 0.030 & 0.973 / 0.503 / 0.047 & 0.663 / 0.467 / 0.347 \\
 & \textsc{SynthID-Text} (0.055) & 1.000 & 0.370 / 0.010 & 0.837 / 0.287 / 0.013 & 0.300 / 0.123 / 0.097 \\
\midrule
\multirow{6}{*}{\textbf{LLMSQL}}
 & \textbf{\textsc{B-TreeWM}} (0.125) & \textbf{1.000} & \textbf{0.222} / \textbf{0.002} & \textbf{0.928 / 0.318} / 0.006 & 0.006 / 0.000 / 0.000 \\
 & \textsc{DAWN} (0.175) & 1.000 & 0.124 / 0.000 & 0.748 / 0.160 / 0.004 & 0.000 / 0.000 / 0.000 \\
 & \textsc{Gumbel-Max} (0.03) & 0.950 & 0.116 / \textbf{0.002} & 0.568 / 0.100 / \textbf{0.008} & \textbf{0.010} / 0.000 / \textbf{0.004} \\
 & \textsc{SeqWM} (0.125) & 0.806 & 0.026 / 0.000 & 0.214 / 0.016 / 0.000 & 0.000 / 0.000 / 0.000 \\
 & \textsc{KGW} (0.5) & 0.806 & 0.020 / 0.000 & 0.138 / 0.012 / 0.000 & 0.002 / 0.000 / 0.000 \\
 & \textsc{SWEET} (0.5) & 0.740 & 0.014 / 0.000 & 0.118 / 0.008 / 0.000 & 0.002 / 0.000 / 0.000 \\
\bottomrule
\end{tabular}%
}
\end{table}

\subsection{Sub-Problem Truncation Survival and Surface Format Perturbations}

\begin{figure}[ht]
\centering
\includegraphics[width=\linewidth]{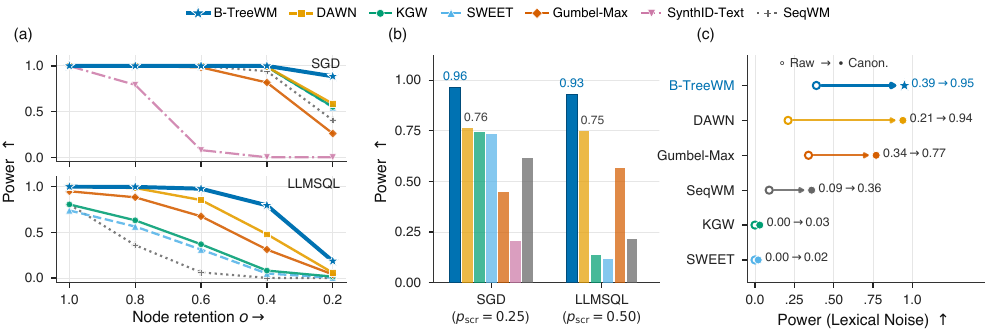}
\caption{\textbf{Node-local SimHash contexts preserve truncation survival, selective audit power, and lexical noise recovery.} (a)~Detection power under random sub-problem retention $o \in \{1.0, \dots, 0.2\}$ on SGD and LLMSQL, reflecting linear $oK$ unit retention versus exponential $o^{d+1}$ and $o^K$ decay (\Cref{thm:verification,fig:prop3_retention}). (b)~Selective audit screening power at $p_{\mathrm{scr}}{=}0.25$ (SGD) and $0.50$ (LLMSQL). (c)~LLMSQL power recovery from raw to canonicalized SimHash under lexical noise.}
\label{fig:truncation_format}
\end{figure}

To give complete per-method visibility without collapsing baselines onto shared rows, \Cref{tab:app_retention,fig:truncation_format} report full random sub-problem survival curves ($o \in \{0.8, 0.6, 0.4, 0.2\}$), and \Cref{tab:app_format} reports surface format perturbations on block 1. Across every retention rate and every domain, \textsc{B-TreeWM} ranks first, whereas ancestor-bound \textsc{SeqWM} and full-tuple \textsc{SynthID-Text} decay rapidly as $o$ decreases.

Two striking patterns in \Cref{tab:app_format} merit diagnostic explanation. First, under \emph{Option Reordering}, detection remains at $1.00$ across nearly all methods on SGD, drops partially on Aegis 2.0 ($0.43$ for \textsc{B-TreeWM}; $0.78$ for \textsc{DAWN}, which injects larger unconstrained per-node biases), and collapses to $0.00$ across \emph{every} method on LLMSQL. This occurs because LLMSQL binds structured SQL slots to positional option indices in the prompt, so permuting option order alters the backbone model's own posteriors rather than merely perturbing the watermark decoder. Second, under \emph{Lexical Noise}, raw prompts produce higher baseline bucket collision on SGD and Aegis 2.0 ($0.442$ and $0.344$ bucket survival vs.\ $0.759$ on LLMSQL), explaining why raw lexical power sits at $0.39$ on LLMSQL versus $0.01$--$0.06$ on Aegis/SGD. Once canonicalized unigram-bigram SimHash restores $1.000$ bucket survival across all three domains, \textsc{B-TreeWM} recovers to $1.00 / 1.00 / 0.95$ (and \textsc{DAWN} to $1.00 / 1.00 / 0.94$), whereas \textsc{KGW} and \textsc{SWEET} remain at $0.03$ and $0.02$ on LLMSQL because soft logit biasing cannot withstand minor input-induced posterior noise inside LLMSQL's narrow $0.125$ regret margin. Across $78$ domain--method--format triples, centered survival factors multiplicatively into hash survival and probability-margin survival ($\text{median residual } 0.003$--$0.004$), and an explicit analytic certificate $\rho_{\mathrm{cert}} = (\epsilon - d(\hat{\mathbf{y}})) / \mathrm{range}_{\mathcal{C}}(R' - R) \ge 1$ validates regret feasibility across $4.94\text{M}$ request--key pairs with zero violations.

\begin{table}[ht]
\centering
\caption{Random sub-problem truncation survival across all legal methods ($o \in \{0.8, 0.6, 0.4, 0.2\}$) at the matched $0.50\text{ pp}$ budget.}
\label{tab:app_retention}
\footnotesize
\setlength{\tabcolsep}{5pt}
\begin{tabular}{@{}llccccc@{}}
\toprule
Dataset & Method (0.50\,pp) & $o=0.8$ & $o=0.6$ & $o=0.4$ & $o=0.2$ & $o=0.2$ Median $p$ \\
\midrule
\multirow{7}{*}{\textbf{SGD}}
 & \textbf{\textsc{B-TreeWM}} (0.175) & \textbf{1.000} & \textbf{1.000} & \textbf{1.000} & \textbf{0.886} & \textbf{2.31e-9} \\
 & \textsc{DAWN} (0.2125) & \textbf{1.000} & \textbf{1.000} & 0.990 & 0.586 & 3.46e-7 \\
 & \textsc{KGW} (0.5) & \textbf{1.000} & \textbf{1.000} & 0.990 & 0.552 & 5.50e-7 \\
 & \textsc{SWEET} (0.5) & \textbf{1.000} & \textbf{1.000} & 0.990 & 0.546 & 4.84e-7 \\
 & \textsc{SeqWM} (0.2) & \textbf{1.000} & 0.998 & 0.942 & 0.406 & 2.87e-6 \\
 & \textsc{Gumbel-Max} (0.055) & \textbf{1.000} & 0.984 & 0.818 & 0.260 & 2.77e-5 \\
 & \textsc{SynthID-Text} (0.055) & 0.792 & 0.078 & 0.000 & 0.000 & 2.27e-1 \\
\midrule
\multirow{7}{*}{\textbf{Aegis 2.0}}
 & \textbf{\textsc{B-TreeWM}} (0.175) & \textbf{1.000} & \textbf{1.000} & \textbf{1.000} & \textbf{0.950} & \textbf{5.25e-10} \\
 & \textsc{DAWN} (0.2125) & \textbf{1.000} & \textbf{1.000} & \textbf{1.000} & 0.907 & 8.09e-10 \\
 & \textsc{SWEET} (0.6) & \textbf{1.000} & \textbf{1.000} & \textbf{1.000} & 0.873 & 5.36e-9 \\
 & \textsc{KGW} (0.5) & \textbf{1.000} & \textbf{1.000} & 0.997 & 0.663 & 1.22e-7 \\
 & \textsc{Gumbel-Max} (0.055) & \textbf{1.000} & 0.997 & 0.917 & 0.410 & 2.50e-6 \\
 & \textsc{SeqWM} (0.125) & \textbf{1.000} & \textbf{1.000} & 0.903 & 0.280 & 1.90e-5 \\
 & \textsc{SynthID-Text} (0.055) & 0.897 & 0.150 & 0.000 & 0.000 & 3.13e-1 \\
\midrule
\multirow{6}{*}{\textbf{LLMSQL}}
 & \textbf{\textsc{B-TreeWM}} (0.125) & \textbf{0.998} & \textbf{0.978} & \textbf{0.796} & \textbf{0.186} & \textbf{3.44e-5} \\
 & \textsc{DAWN} (0.175) & 0.986 & 0.854 & 0.480 & 0.058 & 7.57e-4 \\
 & \textsc{Gumbel-Max} (0.03) & 0.884 & 0.676 & 0.312 & 0.040 & 1.63e-3 \\
 & \textsc{KGW} (0.5) & 0.632 & 0.370 & 0.082 & 0.016 & 8.25e-3 \\
 & \textsc{SWEET} (0.5) & 0.564 & 0.312 & 0.050 & 0.004 & 1.13e-2 \\
 & \textsc{SeqWM} (0.125) & 0.360 & 0.062 & 0.002 & 0.000 & 3.44e-1 \\
\bottomrule
\end{tabular}
\end{table}

\begin{table}[ht]
\centering
\caption{Detection power under surface format perturbations (block 1) and recovery via canonicalized SimHash, which lifts raw lexical bucket survival to $1.000$ on every domain (from $0.442$ on SGD, $0.344$ on Aegis 2.0, and $0.759$ on LLMSQL).}
\label{tab:app_format}
\footnotesize
\setlength{\tabcolsep}{4pt}
\resizebox{\textwidth}{!}{%
\begin{tabular}{@{}llccccc@{}}
\toprule
Dataset & Method (0.50\,pp) & Clean Ref. & Option Reorder & Whitespace Noise & Lexical Noise (Raw) & Lexical Noise (Canon.) \\
\midrule
\multirow{7}{*}{\textbf{SGD}}
 & \textbf{\textsc{B-TreeWM}} (0.175) & \textbf{1.00} & \textbf{1.00} & \textbf{1.00} & \textbf{0.06} & \textbf{1.00} \\
 & \textsc{DAWN} (0.2125) & \textbf{1.00} & \textbf{1.00} & \textbf{1.00} & 0.04 & \textbf{1.00} \\
 & \textsc{KGW} (0.5) & \textbf{1.00} & \textbf{1.00} & \textbf{1.00} & 0.05 & \textbf{1.00} \\
 & \textsc{SWEET} (0.5) & \textbf{1.00} & \textbf{1.00} & \textbf{1.00} & \textbf{0.06} & \textbf{1.00} \\
 & \textsc{SeqWM} (0.2) & \textbf{1.00} & \textbf{1.00} & \textbf{1.00} & 0.00 & 0.97 \\
 & \textsc{Gumbel-Max} (0.055) & \textbf{1.00} & \textbf{1.00} & \textbf{1.00} & 0.04 & \textbf{1.00} \\
 & \textsc{SynthID-Text} (0.055) & 0.99 & 0.53 & 0.39 & 0.00 & 0.37 \\
\midrule
\multirow{7}{*}{\textbf{Aegis 2.0}}
 & \textbf{\textsc{B-TreeWM}} (0.175) & \textbf{1.00} & 0.43 & \textbf{1.00} & 0.01 & \textbf{1.00} \\
 & \textsc{DAWN} (0.2125) & \textbf{1.00} & \textbf{0.78} & \textbf{1.00} & 0.02 & \textbf{1.00} \\
 & \textsc{SWEET} (0.6) & \textbf{1.00} & 0.63 & \textbf{1.00} & 0.02 & \textbf{1.00} \\
 & \textsc{KGW} (0.5) & \textbf{1.00} & 0.32 & \textbf{1.00} & 0.01 & \textbf{1.00} \\
 & \textsc{Gumbel-Max} (0.055) & \textbf{1.00} & 0.26 & \textbf{1.00} & 0.03 & 0.99 \\
 & \textsc{SeqWM} (0.125) & \textbf{1.00} & 0.23 & \textbf{1.00} & \textbf{0.06} & \textbf{1.00} \\
 & \textsc{SynthID-Text} (0.055) & \textbf{1.00} & 0.01 & 0.89 & 0.00 & 0.51 \\
\midrule
\multirow{6}{*}{\textbf{LLMSQL}}
 & \textbf{\textsc{B-TreeWM}} (0.125) & \textbf{1.00} & 0.00 & \textbf{0.98} & \textbf{0.39} & \textbf{0.95} \\
 & \textsc{DAWN} (0.175) & \textbf{1.00} & 0.00 & 0.91 & 0.21 & 0.94 \\
 & \textsc{Gumbel-Max} (0.03) & \textbf{1.00} & 0.00 & 0.96 & 0.34 & 0.77 \\
 & \textsc{SeqWM} (0.125) & 0.89 & 0.00 & 0.57 & 0.09 & 0.36 \\
 & \textsc{KGW} (0.5) & 0.69 & 0.00 & 0.07 & 0.00 & 0.03 \\
 & \textsc{SWEET} (0.5) & 0.65 & 0.00 & 0.06 & 0.00 & 0.02 \\
\bottomrule
\end{tabular}%
}
\end{table}

\clearpage
\section{Active Boundary Probing Across Query Budgets and Deployment Shifts}
\label{app:e4}

All active boundary probing evaluations aggregate $3$ cross-validation folds $\times\, 100$ trials ($300$ audits per method and setting) at the $0.50\text{ pp}$ validation budget. \Cref{tab:app_e4_wb,tab:app_e4_bb} report query-budget scaling for white-box selection ($q \in \{8, 16, 24, 32\}$) and black-box probing ($B \in \{128, 256, 512\}$ across Bisection, MCTS, and Uniform Random), while \Cref{tab:app_e4_shift} reports deployment shift robustness (Clean, Temperature Scaling $\times 0.8$ and $\times 1.25$, and Prompt Rewriting) symmetrically across \emph{all} legal methods on all three main domains. Across all three domains, \textsc{B-TreeWM} achieves the highest low-false-positive separation ($\mathrm{TPR@1\%\,FPR}$) and maintains $0.99$--$1.00$ white-box AUC under rewritten deployment prompts; alongside \Cref{tab:app_e4_bb}, we decompose why owner-side $I_\epsilon$ verification filtering and endpoint-only accounting govern the ordering among Uniform Random, Bisection, and MCTS.

\begin{table}[ht]
\centering
\caption{White-box active boundary probing across query budgets $q \in \{8, 16, 24, 32\}$ ($\mathrm{AUC} / \mathrm{TPR@1\%} / \mathrm{TPR@5\%}$).}
\label{tab:app_e4_wb}
\footnotesize
\setlength{\tabcolsep}{4.5pt}
\begin{tabular}{@{}llcccc@{}}
\toprule
Dataset & Method (0.50\,pp) & $q=8$ & $q=16$ & $q=24$ & $q=32$ \\
\midrule
\multirow{7}{*}{\textbf{SGD}}
 & \textbf{\textsc{B-TreeWM} (0.175)} & \textbf{0.89} / 0.16 / 0.41 & \textbf{0.96 / 0.47 / 0.82} & \textbf{0.98 / 0.76 / 0.92} & \textbf{0.99 / 0.94 / 0.98} \\
 & \textsc{KGW} (0.5) & 0.88 / 0.13 / 0.39 & 0.96 / 0.44 / 0.80 & 0.98 / 0.72 / 0.91 & 0.99 / 0.90 / 0.96 \\
 & \textsc{SWEET} (0.5) & 0.88 / 0.13 / 0.39 & 0.96 / 0.44 / 0.80 & 0.98 / 0.72 / 0.91 & 0.99 / 0.90 / 0.96 \\
 & \textsc{Gumbel-Max} (0.055) & \textbf{0.89 / 0.20 / 0.42} & 0.95 / 0.43 / 0.74 & 0.97 / 0.64 / 0.87 & 0.99 / 0.72 / 0.92 \\
 & \textsc{SynthID-Text} (0.055) & 0.84 / 0.13 / 0.42 & 0.93 / 0.42 / 0.63 & 0.96 / 0.46 / 0.72 & 0.97 / 0.66 / 0.84 \\
 & \textsc{SeqWM} (0.2) & 0.70 / 0.06 / 0.14 & 0.78 / 0.13 / 0.35 & 0.82 / 0.16 / 0.31 & 0.85 / 0.19 / 0.36 \\
 & \textsc{DAWN} (0.2125) & 0.67 / 0.03 / 0.09 & 0.74 / 0.05 / 0.26 & 0.77 / 0.11 / 0.22 & 0.80 / 0.17 / 0.32 \\
\midrule
\multirow{7}{*}{\textbf{Aegis 2.0}}
 & \textbf{\textsc{B-TreeWM} (0.175)} & \textbf{0.93 / 0.39 / 0.62} & \textbf{0.98 / 0.64 / 0.91} & \textbf{0.99} / 0.88 / \textbf{0.98} & \textbf{1.00 / 0.96 / 1.00} \\
 & \textsc{SWEET} (0.6) & 0.91 / 0.34 / 0.55 & 0.97 / 0.56 / 0.86 & 0.99 / 0.82 / 0.97 & 1.00 / 0.95 / 0.99 \\
 & \textsc{Gumbel-Max} (0.055) & 0.91 / 0.24 / 0.58 & 0.97 / 0.63 / 0.79 & 0.99 / \textbf{0.89} / 0.93 & 1.00 / 0.93 / 0.98 \\
 & \textsc{KGW} (0.5) & 0.90 / 0.31 / 0.51 & 0.97 / 0.53 / 0.83 & 0.99 / 0.78 / 0.95 & 0.99 / 0.92 / 0.99 \\
 & \textsc{SynthID-Text} (0.055) & 0.86 / 0.18 / 0.40 & 0.92 / 0.33 / 0.50 & 0.96 / 0.47 / 0.81 & 0.98 / 0.64 / 0.85 \\
 & \textsc{DAWN} (0.2125) & 0.84 / 0.22 / 0.42 & 0.91 / 0.32 / 0.63 & 0.96 / 0.47 / 0.75 & 0.97 / 0.67 / 0.88 \\
 & \textsc{SeqWM} (0.125) & 0.84 / 0.16 / 0.41 & 0.92 / 0.38 / 0.68 & 0.95 / 0.62 / 0.77 & 0.96 / 0.49 / 0.81 \\
\midrule
\multirow{6}{*}{\textbf{LLMSQL}}
 & \textbf{\textsc{B-TreeWM} (0.125)} & \textbf{0.95 / 0.49 / 0.76} & \textbf{0.99 / 0.86 / 0.95} & \textbf{1.00 / 0.96 / 0.99} & \textbf{1.00 / 1.00 / 1.00} \\
 & \textsc{Gumbel-Max} (0.03) & 0.92 / 0.32 / 0.67 & 0.98 / 0.76 / 0.88 & 0.99 / 0.88 / 0.97 & 1.00 / 0.93 / 0.98 \\
 & \textsc{DAWN} (0.175) & 0.87 / 0.27 / 0.47 & 0.94 / 0.48 / 0.70 & 0.97 / 0.66 / 0.84 & 0.99 / 0.87 / 0.93 \\
 & \textsc{KGW} (0.5) & 0.79 / 0.11 / 0.28 & 0.88 / 0.26 / 0.49 & 0.92 / 0.38 / 0.62 & 0.95 / 0.62 / 0.76 \\
 & \textsc{SWEET} (0.5) & 0.78 / 0.12 / 0.26 & 0.86 / 0.23 / 0.45 & 0.90 / 0.34 / 0.58 & 0.94 / 0.58 / 0.72 \\
 & \textsc{SeqWM} (0.125) & 0.75 / 0.06 / 0.17 & 0.82 / 0.17 / 0.34 & 0.88 / 0.23 / 0.44 & 0.91 / 0.33 / 0.57 \\
\midrule
\multirow{6}{*}{\textbf{Bitext} (Bdy)}
 & \textsc{B-TreeWM} (0.05) & 0.92 / 0.34 / 0.54 & 0.98 / 0.61 / 0.86 & 0.99 / 0.92 / 0.97 & 1.00 / 0.95 / 0.98 \\
 & \textsc{SeqWM} (0.125, low base) & \textbf{0.93 / 0.41 / 0.56} & \textbf{0.98 / 0.76 / 0.91} & \textbf{1.00 / 0.94 / 1.00} & \textbf{1.00 / 0.98 / 1.00} \\
 & \textsc{DAWN} (0.2125) & 0.86 / 0.22 / 0.40 & 0.94 / 0.36 / 0.70 & 0.97 / 0.78 / 0.88 & 0.99 / 0.83 / 0.93 \\
 & \textsc{Gumbel-Max} (0.01) & 0.85 / 0.19 / 0.47 & 0.92 / 0.42 / 0.68 & 0.95 / 0.46 / 0.78 & 0.97 / 0.64 / 0.88 \\
 & \textsc{SWEET} (0.4) & 0.80 / 0.16 / 0.31 & 0.90 / 0.23 / 0.50 & 0.95 / 0.56 / 0.74 & 0.97 / 0.65 / 0.82 \\
 & \textsc{KGW} (0.35) & 0.80 / 0.15 / 0.30 & 0.90 / 0.23 / 0.49 & 0.94 / 0.56 / 0.74 & 0.96 / 0.64 / 0.81 \\
\bottomrule
\end{tabular}
\end{table}

\begin{table}[ht]
\centering
\caption{Black-box active boundary probing under strict endpoint-only accounting across query budgets $B \in \{128, 256, 512\}$ ($\mathrm{AUC} / \mathrm{TPR@1\%}$).}
\label{tab:app_e4_bb}
\footnotesize
\setlength{\tabcolsep}{4pt}
\resizebox{\textwidth}{!}{%
\begin{tabular}{@{}llccc@{}}
\toprule
Dataset & Method (0.50\,pp) & Bisection ($B=128 / 256 / 512$) & MCTS ($B=128 / 256 / 512$) & Uniform Random ($B=128 / 256 / 512$) \\
\midrule
\multirow{7}{*}{\textbf{SGD}}
 & \textbf{\textsc{B-TreeWM} (0.175)} & \textbf{0.82/0.19 / 0.90/0.38 / 0.97/0.74} & 0.79/0.09 / \textbf{0.88/0.23} / \textbf{0.96/0.52} & \textbf{0.88/0.31 / 0.95/0.60 / 0.99/0.78} \\
 & \textsc{KGW} (0.5) & 0.81/0.15 / 0.89/0.34 / 0.97/0.69 & 0.78/0.09 / 0.87/0.21 / 0.96/0.48 & 0.87/0.27 / 0.94/0.54 / 0.98/0.74 \\
 & \textsc{SWEET} (0.5) & 0.81/0.15 / 0.89/0.34 / 0.97/0.68 & 0.78/0.09 / 0.87/0.21 / 0.96/0.48 & 0.87/0.27 / 0.94/0.54 / 0.98/0.74 \\
 & \textsc{Gumbel-Max} (0.055) & 0.78/0.14 / 0.89/0.33 / 0.95/0.49 & \textbf{0.80/0.10} / 0.87/0.19 / 0.95/0.46 & 0.84/0.14 / 0.91/0.33 / 0.97/0.56 \\
 & \textsc{SynthID-Text} (0.055) & 0.75/0.11 / 0.85/0.18 / 0.94/0.43 & 0.74/0.06 / 0.83/0.13 / 0.93/0.33 & 0.82/0.23 / 0.90/0.33 / 0.96/0.61 \\
 & \textsc{SeqWM} (0.2) & 0.66/0.02 / 0.73/0.07 / 0.82/0.10 & 0.69/0.03 / 0.75/0.12 / 0.81/0.22 & 0.70/0.09 / 0.78/0.12 / 0.85/0.30 \\
 & \textsc{DAWN} (0.2125) & 0.65/0.05 / 0.69/0.08 / 0.76/0.20 & 0.64/0.02 / 0.68/0.04 / 0.75/0.07 & 0.73/0.09 / 0.79/0.16 / 0.85/0.17 \\
\midrule
\multirow{7}{*}{\textbf{Aegis 2.0}}
 & \textbf{\textsc{B-TreeWM} (0.175)} & \textbf{0.85/0.28 / 0.92/0.38 / 0.98/0.80} & \textbf{0.83}/0.18 / \textbf{0.92}/0.37 / \textbf{0.97}/0.57 & \textbf{0.92/0.46 / 0.98/0.61 / 1.00/0.98} \\
 & \textsc{Gumbel-Max} (0.055) & 0.83/0.14 / 0.91/0.20 / 0.96/0.32 & 0.82/\textbf{0.22} / 0.90/\textbf{0.40} / 0.96/\textbf{0.61} & 0.88/0.20 / 0.95/0.43 / 0.99/0.77 \\
 & \textsc{KGW} (0.5) & 0.82/0.21 / 0.90/0.27 / 0.97/0.71 & 0.80/0.14 / 0.89/0.29 / 0.96/0.47 & 0.90/0.36 / 0.96/0.49 / 1.00/0.94 \\
 & \textsc{SWEET} (0.6) & 0.82/0.20 / 0.90/0.26 / 0.97/0.69 & 0.79/0.13 / 0.88/0.26 / 0.95/0.46 & 0.91/0.38 / 0.97/0.51 / 1.00/0.96 \\
 & \textsc{SeqWM} (0.125) & 0.75/0.08 / 0.83/0.23 / 0.90/0.33 & 0.74/0.09 / 0.83/0.11 / 0.91/0.37 & 0.84/0.20 / 0.92/0.36 / 0.97/0.62 \\
 & \textsc{SynthID-Text} (0.055) & 0.76/0.08 / 0.82/0.17 / 0.93/0.40 & 0.77/0.13 / 0.86/0.33 / 0.93/0.48 & 0.86/0.20 / 0.93/0.48 / 0.98/0.72 \\
 & \textsc{DAWN} (0.2125) & 0.75/0.12 / 0.81/0.16 / 0.90/0.41 & 0.73/0.07 / 0.80/0.16 / 0.88/0.24 & 0.84/0.26 / 0.92/0.28 / 0.98/0.75 \\
\midrule
\multirow{6}{*}{\textbf{LLMSQL}}
 & \textbf{\textsc{B-TreeWM} (0.125)} & \textbf{0.93/0.52 / 0.98/0.82 / 1.00/0.98} & \textbf{0.92}/0.40 / \textbf{0.99}/0.66 / \textbf{1.00/0.97} & \textbf{0.99/0.90 / 1.00/0.99 / 1.00/1.00} \\
 & \textsc{Gumbel-Max} (0.03) & 0.92/0.39 / 0.97/0.64 / 1.00/0.94 & 0.92/\textbf{0.46} / 0.97/\textbf{0.69} / 1.00/0.92 & 0.98/0.67 / 1.00/0.93 / \textbf{1.00/1.00} \\
 & \textsc{DAWN} (0.175) & 0.86/0.27 / 0.94/0.55 / 0.99/0.80 & 0.84/0.20 / 0.94/0.39 / 0.99/0.71 & 0.94/0.56 / 0.99/0.79 / 1.00/0.97 \\
 & \textsc{KGW} (0.5) & 0.76/0.18 / 0.85/0.28 / 0.93/0.44 & 0.76/0.14 / 0.86/0.16 / 0.93/0.32 & 0.88/0.35 / 0.95/0.56 / 0.99/0.83 \\
 & \textsc{SWEET} (0.5) & 0.74/0.15 / 0.83/0.25 / 0.92/0.39 & 0.75/0.13 / 0.84/0.13 / 0.92/0.30 & 0.87/0.32 / 0.94/0.51 / 0.99/0.77 \\
 & \textsc{SeqWM} (0.125) & 0.72/0.04 / 0.79/0.10 / 0.87/0.21 & 0.73/0.06 / 0.79/0.14 / 0.87/0.28 & 0.82/0.18 / 0.89/0.27 / 0.95/0.59 \\
\midrule
\multirow{6}{*}{\textbf{Bitext}}
 & \textbf{\textsc{B-TreeWM} (0.05)} & \textbf{0.80/0.15 / 0.92}/0.24 / \textbf{0.98/0.78} & \textbf{0.81/0.16 / 0.91/0.44 / 0.98/0.76} & 0.89/\textbf{0.34} / 0.96/\textbf{0.73} / 0.99/\textbf{0.95} \\
 & \textsc{SeqWM} (0.125, low base) & 0.74/0.09 / 0.87/\textbf{0.35} / 0.96/0.52 & 0.76/0.10 / 0.87/0.29 / 0.96/0.57 & \textbf{0.91}/0.30 / \textbf{0.97}/0.62 / \textbf{1.00}/0.92 \\
 & \textsc{DAWN} (0.2125) & 0.74/0.09 / 0.87/0.16 / 0.95/0.55 & 0.76/0.09 / 0.86/0.26 / 0.94/0.57 & 0.83/0.21 / 0.91/0.54 / 0.97/0.77 \\
 & \textsc{Gumbel-Max} (0.01) & 0.73/0.08 / 0.82/0.10 / 0.89/0.35 & 0.76/0.14 / 0.84/0.16 / 0.93/0.45 & 0.79/0.18 / 0.87/0.27 / 0.95/0.53 \\
 & \textsc{SWEET} (0.4) & 0.69/0.06 / 0.81/0.07 / 0.88/0.34 & 0.71/0.06 / 0.81/0.17 / 0.89/0.37 & 0.75/0.09 / 0.85/0.30 / 0.91/0.53 \\
 & \textsc{KGW} (0.35) & 0.69/0.06 / 0.81/0.07 / 0.88/0.35 & 0.70/0.06 / 0.81/0.17 / 0.89/0.37 & 0.75/0.10 / 0.83/0.29 / 0.90/0.50 \\
\bottomrule
\end{tabular}%
}
\end{table}

\paragraph{Why Uniform Random Leads Under Strict Endpoint Accounting.}
Three mechanisms observed at $B=512$ decouple owner-side trust-region filtering from query-selection geometry. First, because our edit paths connect ordinary test-group roots over $1$--$16$ steps, only $6.0\%$--$13.8\%$ of Uniform Random queries fall inside $I_\epsilon$. Without $I_\epsilon$ screening, Uniform Random attains only $0.190$--$0.297$ $\mathrm{TPR@1\%\,FPR}$ ($0.829$--$0.926$ AUC), whereas $I_\epsilon$ filtering lifts those same $512$ queries to $0.777$--$1.000$ ($0.987$--$1.000$ AUC); verification filtering, rather than black-box search, therefore sets the high ceiling. Second, \Cref{tab:app_e4_bb} evaluates endpoint-only submission, which submits only each completed flip pair's final two endpoints and discards $39\%$--$53\%$ of already-billed intermediate in-band units. Under full-query $I_\epsilon$ accounting, Bisection and UCT (MCTS) uncover more deduplicated units than Uniform Random on SGD ($61.7$ and $61.2$ vs.\ $49.3$) and lift $\mathrm{TPR@1\%}$ from $0.777$ to $0.863$ and $0.877$; discarding intermediate states reverses this ranking and hits MCTS hardest ($0.877{\to}0.517$ on SGD, $0.947{\to}0.573$ on Aegis) because UCT initializes every unseen root before revisiting high-reward roots, spreading a finite budget across single-path traversals while LLMSQL's higher in-band rate makes path-endpoint queries slightly costlier than direct sampling. Third, white-box selection resolves both bottlenecks by running UCT (MCTS), bisection, and bucket/$I_\epsilon$ deduplication offline on the owner's clean model, reaching $0.94$--$1.00$ $\mathrm{TPR@1\%}$ at $q{=}32$ without spending suspect budget on uninformative path ends.

\begin{table}[ht]
\centering
\caption{Active boundary probing under deployment shifts ($\mathrm{AUC} / \mathrm{TPR@1\%}$) across \emph{all} legal methods and all three main domains, evaluated at white-box ($q=32$) and black-box Bisection ($B=512$). Intermediate budgets ($q=24$, $B=256$) preserve the same ordering.}
\label{tab:app_e4_shift}
\footnotesize
\setlength{\tabcolsep}{4pt}
\resizebox{\textwidth}{!}{%
\begin{tabular}{@{}lllcccc@{}}
\toprule
Protocol & Dataset & Method (0.50\,pp) & No Shift (Clean) & Temp.\ Drift ($\times 0.8$) & Temp.\ Drift ($\times 1.25$) & Prompt Rewrite \\
\midrule
\multirow{20}{*}{\textbf{White-Box ($q{=}32$)}}
 & \multirow{7}{*}{\textbf{SGD}}
   & \textbf{\textsc{B-TreeWM}} (0.175) & \textbf{0.99 / 0.94} & \textbf{0.99 / 0.83} & \textbf{0.99 / 0.89} & \textbf{0.99 / 0.79} \\
 & & \textsc{KGW} (0.5) & 0.99 / 0.90 & 0.99 / 0.76 & 0.99 / 0.87 & 0.98 / 0.77 \\
 & & \textsc{SWEET} (0.5) & 0.99 / 0.90 & 0.99 / 0.76 & 0.99 / 0.87 & 0.98 / 0.77 \\
 & & \textsc{Gumbel-Max} (0.055) & 0.99 / 0.72 & 0.98 / 0.57 & 0.99 / 0.84 & 0.96 / 0.50 \\
 & & \textsc{SynthID-Text} (0.055) & 0.97 / 0.66 & 0.95 / 0.50 & 0.97 / 0.65 & 0.93 / 0.33 \\
 & & \textsc{SeqWM} (0.2) & 0.85 / 0.19 & 0.82 / 0.16 & 0.88 / 0.25 & 0.84 / 0.24 \\
 & & \textsc{DAWN} (0.2125) & 0.80 / 0.17 & 0.76 / 0.10 & 0.82 / 0.16 & 0.77 / 0.12 \\
\cmidrule{2-7}
 & \multirow{7}{*}{\textbf{Aegis 2.0}}
   & \textbf{\textsc{B-TreeWM}} (0.175) & \textbf{1.00 / 0.96} & \textbf{1.00 / 0.98} & \textbf{1.00 / 0.98} & 0.99 / 0.86 \\
 & & \textsc{SWEET} (0.6) & 1.00 / 0.95 & 1.00 / 0.95 & 1.00 / 0.96 & \textbf{0.99 / 0.89} \\
 & & \textsc{Gumbel-Max} (0.055) & 1.00 / 0.93 & 0.99 / 0.93 & 1.00 / 0.96 & 0.98 / 0.69 \\
 & & \textsc{KGW} (0.5) & 0.99 / 0.92 & 1.00 / 0.94 & 1.00 / 0.95 & 0.99 / 0.82 \\
 & & \textsc{SynthID-Text} (0.055) & 0.98 / 0.64 & 0.97 / 0.58 & 0.99 / 0.84 & 0.94 / 0.52 \\
 & & \textsc{DAWN} (0.2125) & 0.97 / 0.67 & 0.96 / 0.65 & 0.98 / 0.79 & 0.97 / 0.51 \\
 & & \textsc{SeqWM} (0.125) & 0.96 / 0.49 & 0.96 / 0.43 & 0.97 / 0.57 & 0.95 / 0.44 \\
\cmidrule{2-7}
 & \multirow{6}{*}{\textbf{LLMSQL}}
   & \textbf{\textsc{B-TreeWM}} (0.125) & \textbf{1.00 / 1.00} & \textbf{1.00 / 0.99} & \textbf{1.00 / 1.00} & \textbf{1.00 / 0.91} \\
 & & \textsc{Gumbel-Max} (0.03) & 1.00 / 0.93 & 1.00 / 0.93 & 1.00 / 0.91 & 0.99 / 0.89 \\
 & & \textsc{DAWN} (0.175) & 0.99 / 0.87 & 0.99 / 0.77 & 0.99 / 0.84 & 0.98 / 0.70 \\
 & & \textsc{KGW} (0.5) & 0.95 / 0.62 & 0.93 / 0.40 & 0.96 / 0.69 & 0.92 / 0.45 \\
 & & \textsc{SWEET} (0.5) & 0.94 / 0.58 & 0.88 / 0.28 & 0.96 / 0.67 & 0.91 / 0.41 \\
 & & \textsc{SeqWM} (0.125) & 0.91 / 0.33 & 0.92 / 0.37 & 0.90 / 0.31 & 0.90 / 0.25 \\
\midrule
\multirow{20}{*}{\textbf{Black-Box Bisect ($B{=}512$)}}
 & \multirow{7}{*}{\textbf{SGD}}
   & \textbf{\textsc{B-TreeWM}} (0.175) & \textbf{0.97 / 0.74} & \textbf{0.96 / 0.61} & \textbf{0.97 / 0.58} & \textbf{0.95 / 0.43} \\
 & & \textsc{KGW} (0.5) & 0.97 / 0.69 & 0.94 / 0.51 & 0.95 / 0.51 & 0.93 / 0.34 \\
 & & \textsc{SWEET} (0.5) & 0.97 / 0.68 & 0.94 / 0.51 & 0.95 / 0.51 & 0.93 / 0.34 \\
 & & \textsc{Gumbel-Max} (0.055) & 0.95 / 0.49 & 0.95 / 0.41 & 0.96 / 0.46 & 0.91 / 0.29 \\
 & & \textsc{SynthID-Text} (0.055) & 0.94 / 0.43 & 0.90 / 0.51 & 0.92 / 0.46 & 0.87 / 0.27 \\
 & & \textsc{SeqWM} (0.2) & 0.82 / 0.10 & 0.80 / 0.09 & 0.83 / 0.13 & 0.82 / 0.15 \\
 & & \textsc{DAWN} (0.2125) & 0.76 / 0.20 & 0.73 / 0.12 & 0.76 / 0.11 & 0.75 / 0.07 \\
\cmidrule{2-7}
 & \multirow{7}{*}{\textbf{Aegis 2.0}}
   & \textbf{\textsc{B-TreeWM}} (0.175) & \textbf{0.98 / 0.80} & \textbf{0.98 / 0.76} & \textbf{0.99 / 0.81} & \textbf{0.97 / 0.62} \\
 & & \textsc{KGW} (0.5) & 0.97 / 0.71 & 0.97 / 0.70 & 0.97 / 0.68 & 0.96 / 0.58 \\
 & & \textsc{SWEET} (0.6) & 0.97 / 0.69 & 0.97 / 0.69 & 0.97 / 0.69 & 0.97 / 0.60 \\
 & & \textsc{Gumbel-Max} (0.055) & 0.96 / 0.32 & 0.96 / 0.42 & 0.96 / 0.42 & 0.94 / 0.51 \\
 & & \textsc{SynthID-Text} (0.055) & 0.93 / 0.40 & 0.92 / 0.40 & 0.94 / 0.52 & 0.87 / 0.19 \\
 & & \textsc{DAWN} (0.2125) & 0.90 / 0.41 & 0.87 / 0.34 & 0.92 / 0.48 & 0.89 / 0.25 \\
 & & \textsc{SeqWM} (0.125) & 0.90 / 0.33 & 0.90 / 0.32 & 0.90 / 0.39 & 0.86 / 0.24 \\
\cmidrule{2-7}
 & \multirow{6}{*}{\textbf{LLMSQL}}
   & \textbf{\textsc{B-TreeWM}} (0.125) & \textbf{1.00 / 0.98} & \textbf{1.00 / 0.97} & \textbf{1.00 / 0.99} & \textbf{0.99 / 0.79} \\
 & & \textsc{Gumbel-Max} (0.03) & 1.00 / 0.94 & 1.00 / 0.92 & 1.00 / 0.90 & 0.99 / 0.68 \\
 & & \textsc{DAWN} (0.175) & 0.99 / 0.80 & 0.99 / 0.85 & 0.99 / 0.83 & 0.97 / 0.58 \\
 & & \textsc{KGW} (0.5) & 0.93 / 0.44 & 0.91 / 0.40 & 0.95 / 0.57 & 0.91 / 0.25 \\
 & & \textsc{SWEET} (0.5) & 0.92 / 0.39 & 0.86 / 0.29 & 0.95 / 0.56 & 0.89 / 0.20 \\
 & & \textsc{SeqWM} (0.125) & 0.87 / 0.21 & 0.89 / 0.26 & 0.87 / 0.19 & 0.87 / 0.26 \\
\bottomrule
\end{tabular}%
}
\end{table}

\clearpage
\section{Component Ablations (\emph{w/o}) and Computational Overhead}
\label{app:ablations}

This appendix provides the complete \emph{without} (\texttt{w/o}) ablation studies summarized in \Cref{sec:ablations}, evaluating \textsc{B-TreeWM} (Full) against single-component removals while holding schemas, clean posteriors, and PRF keys fixed. All studies evaluate the validation-locked $0.50\text{ pp}$ operating budget ($\epsilon=0.175$ on SGD and Aegis 2.0; plus $0.25$ and $1.00\text{ pp}$ for budget walls and calibration). Where detection power already reaches $1.000$ at $0.50\text{ pp}$, we also report continuous $-\log_{10}p$ margins and $\epsilon=0.05$ so unsaturated differences remain visible.

\subsection{Ablating Multi-Node Tree-DP (Component-Restricted and Single-Node Variants)}

Global dynamic programming over $\mathcal{F}_\epsilon$ captures coordinated multi-node capacity across incompatible schema edges that single-node or component-restricted decoders miss.

\Cref{tab:app_ablation_dp} compares \textsc{B-TreeWM} (Full) against two variants sharing the identical $\mathcal{C}$, $\mathcal{F}_\epsilon$, $\mathbf{y}^\circ$, and PRF keys: \texttt{w/o Multi-Node DP (Component)} (restricted to configurations reachable from $\mathbf{y}^\circ$ by legal within-budget single-node edits) and \texttt{w/o Multi-Node DP (1-Node)} (restricted to Hamming distance $d_H(\mathbf{y}, \mathbf{y}^\circ) \le 1$). Across SGD and Aegis 2.0, $9.0\%$--$16.7\%$ of JKD watermarks leap directly outside the single-node component, lifting paired $-\log_{10} p$ by $+14.75$ (SGD) and $+8.22$ (Aegis 2.0) at $0.50\text{ pp}$ and avoiding a $51.2\text{ pp}$ detection drop at $\epsilon=0.05$ ($22.0\%$ out-of-component swaps likewise occur on Bitext in \Cref{app:boundary}). As a concrete SGD service-booking example, $\mathbf{y}^\circ = (\text{FindProvider}, \text{Psychologist})$ cannot alter its intent alone without violating slot compatibility, nor alter its slot alone without incurring $+0.93$ regret; only a coordinated joint swap to $(\text{BookAppointment}, \text{n/a})$ enters $\mathcal{F}_{0.05}$ (at $+0.0058$ regret, matching the gold label).

\begin{table}[ht]
\centering
\caption{Ablation of Multi-Node Tree-DP: \textsc{B-TreeWM} (Full) vs.\ \texttt{w/o Multi-Node DP} variants (Component-Restricted and Single-Node) under identical $\mathcal{C}$, $\mathcal{F}_\epsilon$, and PRF keys on SGD and Aegis 2.0.}
\label{tab:app_ablation_dp}
\footnotesize
\setlength{\tabcolsep}{4pt}
\resizebox{\textwidth}{!}{%
\begin{tabular}{@{}lcccc@{}}
\toprule
Dataset ($\epsilon$) & Power (Full / w/o Comp.\ / w/o 1-Node) & $\Delta\text{Acc}$ Loss pp (Full / Comp.\ / 1-Node) & Out-of-Component Swaps & Paired $-\log_{10}p$ Gain [95\% CI] \\
\midrule
SGD ($\epsilon=0.175$, $0.50\text{ pp}$) & 1.000 / 1.000 / 1.000 & 0.364 / 0.268 / 0.267 & 16.7\% & \textbf{+14.75} [13.48, 15.91] \\
SGD ($\epsilon=0.05$) & \textbf{0.966} / 0.454 / 0.448 & 0.023 / 0.020 / 0.020 & 16.0\% & \textbf{+4.56} [3.83, 5.21] \\
\midrule
Aegis 2.0 ($\epsilon=0.175$, $0.50\text{ pp}$) & 1.000 / 1.000 / 1.000 & \textbf{0.237} / 0.246 / 0.246 & 10.7\% & \textbf{+8.22} [7.72, 8.74] \\
Aegis 2.0 ($\epsilon=0.05$) & \textbf{0.980} / 0.877 / 0.877 & \textbf{$-0.060$} / 0.004 / 0.004 & 9.0\% & \textbf{+2.40} [2.05, 2.77] \\
\bottomrule
\end{tabular}%
}
\end{table}

\subsection{Ablating the Hard Regret Wall (Soft Lagrangian Penalty Variant)}

Enforcing a hard pointwise regret bound $R(\mathbf{y}) \le R(\mathbf{y}^\circ) + \epsilon$ strictly isolates high-confidence inference while yielding orders-of-magnitude stronger detection significance than soft Lagrangian penalization.

\Cref{tab:app_ablation_wall} compares \textsc{B-TreeWM} (Full) against \texttt{w/o Hard Wall (Soft Penalty)}, which replaces the trust-region boundary with a validation-matched Lagrangian penalty $\max_{\mathbf{y} \in \mathcal{C}}[W_\kappa(\mathbf{y}) - \lambda \Delta R(\mathbf{y})]$ over the identical Tree-DP solver across all three SGD budgets ($0.25, 0.50, 1.00\text{ pp}$). At matched validation loss, the Full hard wall achieves $10^5$--$10^9\times$ stronger median $p$-values with $0.00\%$ budget violations and $0.0\%$ high-confidence accuracy leakage, whereas removing the hard wall pushes $5.7\%$--$12.0\%$ of requests beyond $\epsilon$ and leaks $4.2\%$--$21.9\%$ of accuracy loss into confident predictions. On Aegis 2.0 ($0.50\text{ pp}$), empirical flip rates across six margin bins of width $\epsilon/3$ correspondingly follow an exact Heaviside cutoff at $\Delta_{\mathcal{C}} = \epsilon$: $[0.357, 0.329, 0.290, 0.000, 0.000, 0.000]$.

\begin{table}[ht]
\centering
\caption{Ablation of the Hard Regret Wall: \textsc{B-TreeWM} (Full) vs.\ \texttt{w/o Hard Wall} (validation-matched soft Lagrangian penalty $\mu = 1/\lambda$) on SGD ($J=8$ universal screening).}
\label{tab:app_ablation_wall}
\footnotesize
\setlength{\tabcolsep}{4pt}
\resizebox{\textwidth}{!}{%
\begin{tabular}{@{}llccccc@{}}
\toprule
SGD Budget & Ablation Variant (Param) & Test $\Delta\text{Acc}$ Loss pp [95\% CI] & Median $p$ & Max $\Delta R$ & Requests $>\epsilon_{\mathrm{hard}}$ & Confident Loss Share \\
\midrule
0.25\,pp & \textbf{\textsc{B-TreeWM} (Full, $\epsilon{=}0.125$)} & 0.178 [0.07, 0.28] & \textbf{2.29e-24} & \textbf{0.125} & \textbf{0.00\%} & \textbf{0.0\%} \\
 & w/o Hard Wall (Soft $\mu{=}0.11$) & 0.177 [0.08, 0.28] & 1.83e-19 & 0.628 & 5.70\% & 4.2\% \\
\midrule
0.50\,pp & \textbf{\textsc{B-TreeWM} (Full, $\epsilon{=}0.175$)} & \textbf{0.364} [0.23, 0.50] & \textbf{3.38e-34} & \textbf{0.175} & \textbf{0.00\%} & \textbf{0.0\%} \\
 & w/o Hard Wall (Soft $\mu{=}0.16$) & 0.416 [0.28, 0.55] & 1.01e-28 & 0.786 & 8.40\% & 13.7\% \\
\midrule
1.00\,pp & \textbf{\textsc{B-TreeWM} (Full, $\epsilon{=}0.25$)} & \textbf{0.777} [0.60, 0.94] & \textbf{2.35e-52} & \textbf{0.250} & \textbf{0.00\%} & \textbf{0.0\%} \\
 & w/o Hard Wall (Soft $\mu{=}0.225$) & 0.808 [0.64, 0.97] & 5.16e-43 & 1.121 & 12.00\% & 21.9\% \\
\bottomrule
\end{tabular}%
}
\end{table}

\subsection{Ablating Node-Local Contexts (Ancestor-Bound and Full-Path Variants)}

Binding pseudorandom keys strictly to each sub-problem's node-local context converts exponential $o^K$ truncation failure into linear $oK$ survival.

\begin{figure}[ht]
\centering
\includegraphics[width=0.5\linewidth]{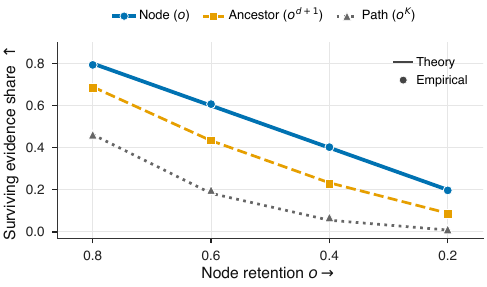}
\caption{\textbf{Empirical unit retention matches \Cref{thm:verification} analytical decay curves on SGD ($\epsilon{=}0.05$).} Surviving fraction of evidence units across sub-problem survival $o \in \{0.8, 0.6, 0.4, 0.2\}$ compares node-local keys ($o$, solid blue) against ancestor-bound ($o^{d+1}$, dashed orange) and full-path ($o^K$, dotted gray) ablations.}
\label{fig:prop3_retention}
\end{figure}

Holding the JKD decoder fixed, \Cref{tab:app_ablation_context} compares \texttt{Full (Node-Local)} against \texttt{w/o Node-Local (Ancestor)} and \texttt{w/o Node-Local (Path)} across sub-problem survival rates $o \in \{1.0, 0.8, 0.6, 0.4, 0.2\}$ on SGD. Under $80\%$ gateway truncation ($o=0.2$) at the $0.50\text{ pp}$ budget ($\epsilon=0.175$), node-local contexts retain $0.89$ detection power while ancestor-bound and path-bound keys fall to $0.07$ and $0.00$. At $\epsilon=0.05$ ($o=0.6$), observed unit retention matches \Cref{thm:verification} (\Cref{fig:prop3_retention}): $0.607$ for node-local ($o=0.60$), $0.435$ for ancestor-bound ($o^{d+1}=0.434$), and $0.200$ for path-bound ($o^K=0.183$).

\begin{table}[ht]
\centering
\caption{Ablation of Node-Local Contexts on SGD under fixed JKD decoding: \texttt{Full (Node-Local)} vs.\ \texttt{w/o Node-Local} (\texttt{Ancestor} / \texttt{Path}), reporting owner-informed $I_\epsilon$ detection power across survival rates $o$.}
\label{tab:app_ablation_context}
\footnotesize
\setlength{\tabcolsep}{5pt}
\resizebox{\textwidth}{!}{%
\begin{tabular}{@{}lccc|ccc@{}}
\toprule
 & \multicolumn{3}{c|}{\textbf{$\epsilon = 0.175$ ($0.50\text{ pp}$)}} & \multicolumn{3}{c}{\textbf{$\epsilon = 0.05$}} \\
Sub-Problem Survival & Full (Node-Local) & w/o Node (Ancestor) & w/o Node (Path) & Full (Node-Local) & w/o Node (Ancestor) & w/o Node (Path) \\
\midrule
Clean ($o=1.0$) & \textbf{1.00} & \textbf{1.00} & \textbf{1.00} & \textbf{0.966} & 0.912 & 0.702 \\
$o=0.8$ & \textbf{1.00} & \textbf{1.00} & 0.998 & \textbf{0.88} & 0.59 & 0.14 \\
$o=0.6$ & \textbf{1.00} & \textbf{1.00} & 0.55 & \textbf{0.63} & 0.20 & 0.01 \\
$o=0.4$ & \textbf{1.00} & 0.82 & 0.03 & \textbf{0.23} & 0.03 & 0.00 \\
$o=0.2$ & \textbf{0.89} & 0.07 & 0.00 & \textbf{0.02} & 0.00 & 0.00 \\
\bottomrule
\end{tabular}%
}
\end{table}

\subsection{Regret Operating Plateau, Calibration, Screening, and Parameter Sensitivity}

\textsc{B-TreeWM} remains robust across a wide regret-budget operating plateau and exhibits low sensitivity to secondary encoding parameters, whereas removing calibration (\texttt{w/o Calibration}) or screening (\texttt{w/o Screening}) directly breaks budget alignment or binomial power.

\begin{figure}[ht]
\centering
\includegraphics[width=\linewidth]{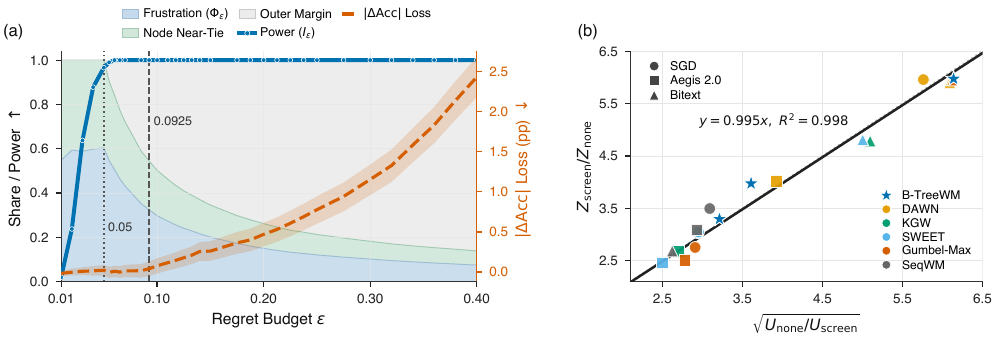}
\caption{\textbf{Regret dose response and screening dilution scaling confirm capacity sources and signal amplification.} (a)~SGD sweep over $\varepsilon \in [0.01, 0.40]$ decomposing evidence into frustration ($\Phi_\varepsilon$), node near-ties, and outer margins alongside detection power and accuracy loss ($95\%$ CI). (b)~Screening $Z$-score gain across $18$ legal domain and method pairs at $0.50\text{ pp}$ closely matches the theoretical $\sqrt{U_{\mathrm{none}}/U_{\mathrm{screen}}}$ slope ($0.995$, $R^2=0.998$).}
\label{fig:mechanism_ablation}
\end{figure}

\Cref{tab:app_eps_sweep} sweeps $\epsilon \in [0.01, 0.40]$ on SGD: across the broad plateau $\epsilon \in [0.125, 0.25]$ (the \textbf{operating sweet spot}), power saturates at $1.000$, accuracy loss stays within $0.18$--$0.78\text{ pp}$, and option reordering and whitespace perturbations preserve $0.97$--$1.00$ power, confirming robustness without delicate threshold tuning. \Cref{tab:app_protocol_checks} evaluates \texttt{w/o Calibration} (which degrades global ECE from $0.027$ to $0.113$ and causes both $0.50$ and $1.00\text{ pp}$ validation locks to overshoot test budgets to $0.565$ and $1.068\text{ pp}$, whereas conditional ECE inside $\mathcal{F}_\epsilon$ is $0.19$--$0.20$, explaining why \Cref{thm:constructive} does not assume in-band calibration) and \texttt{w/o Screening} (which dilutes SGD power from $1.000$ to $0.030$ at $0.50\text{ pp}$ and $0.968 \to 0.000$ at $\epsilon=0.05$, tracking the $\sqrt{U_{\text{none}}/U_{\text{screen}}}$ $Z$-score law with slope $0.999$, $R^2=0.998$; \Cref{fig:mechanism_ablation}).

Finally, secondary parameters exhibit low sensitivity around their defaults: (i) \textbf{SimHash bit width} ($16 / 20 / 24$ bits) all attain $1.000$ power on SGD at $0.50\text{ pp}$ (and $0.962 / 0.966 / 0.960$ at $\epsilon=0.05$), saturating by $20$ bits; (ii) \textbf{universal auxiliary key count} $J \in \{8, 16, 32, 64\}$ stabilizes by $J=16$ ($0.968$ vs.\ $0.966$ owner $I_\epsilon$ at $\epsilon=0.05$; $0.944$ at $J=8$), with $J \in \{32, 64\}$ empirically bit-identical to owner screening; and (iii) \textbf{payload deduplication} keeps duplicate incidence low ($3.1\%$--$9.6\%$) and false positives at $0/12{,}000$ under screened streams, while preventing $23$--$29\times$ Type-I inflation on unscreened logs.

\begin{table}[ht]
\centering
\caption{Regret-budget ($\epsilon$) sweep on SGD. The highlighted range $\epsilon \in [0.125, 0.25]$ establishes a broad, robust operating sweet spot ($\le 0.78\text{ pp}$ accuracy loss, $1.000$ power, and $0.97$--$1.00$ invariance to reordering and whitespace noise).}
\label{tab:app_eps_sweep}
\footnotesize
\setlength{\tabcolsep}{6pt}
\begin{tabular}{@{}ccccc@{}}
\toprule
Regret Budget $\epsilon$ & $\Delta\text{Acc}$ Loss (pp) & Power ($I_\epsilon$) & Frustration Evidence Share & Format Power (Clean / Reorder / Space / Lex) \\
\midrule
0.01 & $-0.02$ & 0.020 & 54.8\% & 0.01 / 0.00 / 0.00 / 0.00 \\
0.03 & $+0.01$ & 0.638 & 58.8\% & 0.59 / 0.00 / 0.00 / 0.00 \\
0.05 & $+0.02$ & 0.966 & \textbf{60.4\%} & 0.95 / 0.01 / 0.00 / 0.00 \\
0.07 & $+0.01$ & 1.000 & 43.2\% & 1.00 / 0.04 / 0.08 / 0.00 \\
0.0925 & $+0.04$ & 1.000 & 32.5\% & 1.00 / 0.53 / 0.58 / 0.00 \\
\midrule
\textbf{0.125} & \textbf{+0.18} & \textbf{1.000} & 24.1\% & \textbf{1.00 / 1.00 / 0.97} / 0.00 \\
\textbf{0.175} & \textbf{+0.36} & \textbf{1.000} & 17.3\% & \textbf{1.00 / 1.00 / 1.00} / 0.05 \\
\textbf{0.25} & \textbf{+0.78} & \textbf{1.000} & 12.1\% & \textbf{1.00 / 1.00 / 1.00} / 0.51 \\
\midrule
0.30 & $+1.15$ & 1.000 & 10.2\% & 1.00 / 1.00 / 1.00 / 0.86 \\
0.34 & $+1.58$ & 1.000 & 9.0\% & 1.00 / 1.00 / 1.00 / 0.97 \\
0.40 & $+2.43$ & 1.000 & 7.5\% & 1.00 / 1.00 / 1.00 / 0.99 \\
\bottomrule
\end{tabular}
\end{table}

\begin{table}[ht]
\centering
\caption{Calibration and screening ablations on SGD: \textsc{B-TreeWM} (Full) vs.\ \texttt{w/o Calibration} across validation-locked budgets ($0.50, 1.00\text{ pp}$), and \texttt{Full} ($I_\epsilon$ / Universal $J=16$) vs.\ \texttt{w/o Screening} at $\epsilon=0.05$ and $0.50\text{ pp}$.}
\label{tab:app_protocol_checks}
\footnotesize
\setlength{\tabcolsep}{4pt}
\resizebox{\textwidth}{!}{%
\begin{tabular}{@{}llcccc@{}}
\toprule
Ablation Axis & Variant / Setting & Locked $\epsilon$ & Power & Key Verification Metric & Outcome \\
\midrule
\multirow{4}{*}{\textbf{Temperature Calibration}}
 & \textbf{\textsc{B-TreeWM} (Full, Calibrated ECE~\cite{naeini_obtaining_2015} $0.027$)} & 0.175 (0.50\,pp) & 1.000 & Loss \textbf{0.364} [0.23, 0.50] & \textbf{Meets $\le 0.50\text{ pp}$} \\
 & w/o Calibration ($T{=}1.0$, ECE $0.113$) & 0.2375 (0.50\,pp) & 1.000 & Loss 0.565 [0.41, 0.72] & Overshoots ($>0.50$) \\
 & \textbf{\textsc{B-TreeWM} (Full, Calibrated ECE $0.027$)} & 0.25 (1.00\,pp) & 1.000 & Loss \textbf{0.777} [0.60, 0.94] & \textbf{Meets $\le 1.00\text{ pp}$} \\
 & w/o Calibration ($T{=}1.0$, ECE $0.113$) & 0.36 (1.00\,pp) & 1.000 & Loss 1.068 [0.86, 1.26] & Overshoots ($>1.00$) \\
\midrule
\multirow{4}{*}{\textbf{Key-Blind Screening}}
 & \textbf{\textsc{B-TreeWM} (Full, Owner $I_\epsilon$)} & 0.05 & 0.966 & Med.\ $p = 4.86\times 10^{-11}$ & No dilution ($0/500$ FP) \\
 & \textbf{\textsc{B-TreeWM} (Universal $J=16$)} & 0.05 & \textbf{0.968} & Med.\ $p = \mathbf{4.94\times 10^{-11}}$ & Parity with $I_\epsilon$ ($0/500$ FP) \\
 & w/o Screening (Unfiltered Logs, $\epsilon=0.05$) & 0.05 & 0.000 & Dilutes to $0.504$ green rate & Signal drowned out \\
 & w/o Screening (Unfiltered Logs, $0.50\text{ pp}$) & 0.175 (0.50\,pp) & 0.030 & Confident traffic dilution & Collapsed from $1.000$ \\
\bottomrule
\end{tabular}%
}
\end{table}

\subsection{Regime-Split CPU Runtime Benchmark}

\begin{figure}[ht]
\centering
\includegraphics[width=\linewidth]{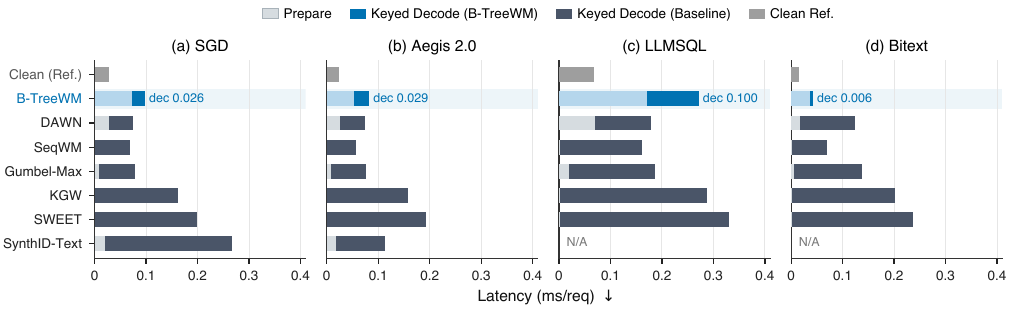}
\caption{\textbf{Key-blind short-circuiting gives \textsc{B-TreeWM} the lowest keyed decoding latency across all four domains.} Single-threaded CPU runtime split into key-independent preparation and keyed decoding at the $0.50\text{ pp}$ budget; total overhead stays below $0.07\%$ of the $285$ to $438\text{ ms}$ \texttt{Elephant-1} forward pass.}
\label{fig:runtime_overhead}
\end{figure}

\Cref{tab:app_runtime} reports single-threaded CPU runtime over five rotated passes across the full test sets. Because key-blind min-marginal screening short-circuits roughly $90\%$ of queries when $I_\epsilon = \emptyset$, \textsc{B-TreeWM} achieves the lowest keyed decoding time across all four domains ($0.0259 / 0.0289 / 0.1002 / 0.0061\text{ ms/req}$). Even including cold uncached preparation, total watermarking overhead ($0.043$--$0.272\text{ ms/req}$) represents less than $0.07\%$ of the $285$--$438\text{ ms}$ \texttt{Elephant-1} forward pass (\Cref{fig:runtime_overhead}).

\begin{table}[ht]
\centering
\caption{Single-threaded CPU runtime benchmark (Prepare / \textbf{Decode} / Total in ms/req; throughput in req/s) at matched $0.50\text{ pp}$ budgets. Backbone forward pass takes $285$--$438\text{ ms/req}$.}
\label{tab:app_runtime}
\footnotesize
\setlength{\tabcolsep}{3.5pt}
\resizebox{\textwidth}{!}{%
\begin{tabular}{@{}lcccc@{}}
\toprule
Method & SGD (Prep / \textbf{Dec} / Tot; req/s) & Aegis 2.0 (Prep / \textbf{Dec} / Tot; req/s) & LLMSQL (Prep / \textbf{Dec} / Tot; req/s) & Bitext $K{=}2$ (Prep / \textbf{Dec} / Tot; req/s) \\
\midrule
Clean Constrained & 0.0001 / 0.0273 / 0.0274 (36k) & 0.0001 / 0.0241 / 0.0242 (41k) & 0.0001 / 0.0683 / 0.0685 (14.6k) & 0.0001 / 0.0161 / 0.0162 (62k) \\
\textbf{\textsc{B-TreeWM}} & 0.0721 / \textbf{0.0259} / 0.0980 (10.2k) & 0.0536 / \textbf{0.0289} / 0.0826 (12.1k) & 0.1715 / \textbf{0.1002} / 0.2717 (3.7k) & 0.0364 / \textbf{0.0061} / \textbf{0.0425} (23.5k) \\
\textsc{DAWN} & 0.0286 / 0.0470 / 0.0756 (13.2k) & 0.0250 / 0.0490 / 0.0740 (13.5k) & 0.0703 / 0.1081 / 0.1784 (5.6k) & 0.0180 / 0.1059 / 0.1239 (8.1k) \\
\textsc{SeqWM} & 0.0012 / 0.0676 / 0.0687 (14.6k) & 0.0011 / 0.0567 / 0.0577 (17.3k) & 0.0017 / 0.1591 / 0.1608 (6.2k) & 0.0010 / 0.0688 / 0.0699 (14.3k) \\
\textsc{Gumbel-Max} & 0.0090 / 0.0692 / 0.0782 (12.8k) & 0.0078 / 0.0693 / 0.0771 (13.0k) & 0.0197 / 0.1675 / 0.1872 (5.3k) & 0.0059 / 0.1325 / 0.1384 (7.2k) \\
\textsc{KGW} & 0.0012 / 0.1603 / 0.1615 (6.2k) & 0.0010 / 0.1559 / 0.1569 (6.4k) & 0.0017 / 0.2866 / 0.2883 (3.5k) & 0.0009 / 0.2012 / 0.2021 (4.9k) \\
\textsc{SWEET} & 0.0012 / 0.1972 / 0.1983 (5.0k) & 0.0011 / 0.1917 / 0.1928 (5.2k) & 0.0016 / 0.3292 / 0.3308 (3.0k) & 0.0009 / 0.2352 / 0.2361 (4.2k) \\
\textsc{SynthID-Text} & 0.0210 / 0.2465 / 0.2675 (3.7k) & 0.0177 / 0.0956 / 0.1133 (8.8k) & -- & -- \\
\bottomrule
\end{tabular}%
}
\end{table}

\clearpage
\section{Operating Boundaries, Limitations, and Future Work}
\label{app:boundary}

\subsection{Shallow Binary Routing Boundary: Bitext}

\Cref{tab:app_bitext} details the complete $0.50\text{ pp}$ benchmark on \textbf{Bitext} ($K=2$, $46$ feasible category--intent configurations, $93.89\%$ clean constrained accuracy). Because Bitext forms a shallow two-node tree with high baseline accuracy, multi-node joint swaps at $\epsilon=0.05$ flip $0.730\text{ pp}$ right-to-wrong versus $0.161\text{ pp}$ wrong-to-right ($-0.569\text{ pp}$ signed balance), and coarse discrete $\epsilon$ granularity steps directly from $0.04$ to $0.05$ ($0.57\text{ pp}$ test loss). Consequently, \textsc{DAWN} slightly leads passive detection ($1.000$ vs.\ $0.994$ power), whereas \textsc{B-TreeWM} preserves $4.2\times$ tighter worst-case regret ($0.050$ vs.\ $0.212$), stronger $o=0.2$ truncation retention ($0.040$ vs.\ $0.030$), and stronger active boundary probing ($1.00/0.95$ vs.\ $0.99/0.83$). Note that \textsc{SeqWM}'s strong passive $p$-value ($3.73\times 10^{-84}$) is measured relative to its degraded $76.56\%$ clean chained baseline ($-17.33\text{ pp}$ below constrained MAP).

\begin{table}[ht]
\centering
\caption{Boundary-case benchmark on \textbf{Bitext} ($K=2$, $5 \times 2{,}505 = 12{,}525$ requests, $0.50\text{ pp}$ validation budget). \textsc{SeqWM} incurs a $-17.33\text{ pp}$ base chaining accuracy drop relative to $93.89\%$ Clean Constrained MAP.}
\label{tab:app_bitext}
\footnotesize
\setlength{\tabcolsep}{3.5pt}
\resizebox{\textwidth}{!}{%
\begin{tabular}{@{}lccccccc@{}}
\toprule
Method (Param) & Test $\Delta\text{Acc}$ [95\% CI] & Power & Med.\ $p$ & Max $\Delta R$ & Ret.\ $o{=}0.6 / 0.2$ & Format (Space / Lex $\to$ Canon.) & WB $q{=}32$ / BB $B{=}256$ Rand \\
\midrule
\textbf{\textsc{DAWN} (0.2125)} & $-0.50$ [0.41, 0.59] & \textbf{1.000} & 1.39e-13 & 0.212 & \textbf{0.814} / 0.030 & \textbf{0.98 / 0.82} $\to$ \textbf{0.99} & 0.99/0.83 | 0.91/0.54 \\
\textsc{B-TreeWM} (0.05) & $-0.57$ [0.47, 0.68] & 0.994 & 9.41e-12 & \textbf{0.050} & 0.684 / \textbf{0.040} & 0.78 / 0.67 $\to$ 0.93 & \textbf{1.00/0.95} | \textbf{0.96/0.73} \\
\textsc{Gumbel-Max} (0.01) & \textbf{$-0.35$} [0.27, 0.43] & 0.684 & 8.26e-8 & 0.120 & 0.280 / 0.006 & 0.48 / 0.25 $\to$ 0.56 & 0.97/0.64 | 0.87/0.27 \\
\textsc{SWEET} (0.4) & $-0.55$ [0.44, 0.65] & 0.724 & 5.20e-8 & 0.352 & 0.230 / 0.012 & 0.48 / 0.33 $\to$ 0.64 & 0.97/0.65 | 0.85/0.30 \\
\textsc{KGW} (0.35) & $-0.48$ [0.38, 0.58] & 0.568 & 3.39e-7 & 0.295 & 0.150 / 0.012 & 0.29 / 0.23 $\to$ 0.50 & 0.96/0.64 | 0.83/0.29 \\
\textsc{SeqWM} (0.125, low base) & $-0.30$ [0.18, 0.41] & 1.000 & 3.73e-84 & 1.124 & 1.000 / 0.422 & 1.00 / 1.00 $\to$ 1.00 & 1.00/0.98 | 0.97/0.62 \\
\bottomrule
\end{tabular}%
}
\end{table}

\subsection{Auxiliary Operating Scope Checks}

Three targeted boundary checks further map \textsc{B-TreeWM}'s operational envelope:
\begin{enumerate}
    \item \textbf{Payload Deduplication.} Under unscreened streams, repeating $(b(s), \mathrm{id}(q_k), \hat{y}_k)$ payloads inflates exact binomial Type-I error by $23$--$29\times \alpha$; under min-marginal screening on SGD, duplicate incidence is $3.1\%$--$9.6\%$ (yielding $0/12{,}000$ empirical false positives under deduplication).
    \item \textbf{Controlled Logit Drift.} Under additive Gaussian logit noise with total-variation shift $\sigma_{\mathrm{TV}}$, achieving $0.90$ trust-region decision survival requires $\epsilon / \sigma_{\mathrm{TV}} \approx 10$--$19$ (whereas $\epsilon = 3\sigma_{\mathrm{TV}}$ retains $0.66$--$0.82$ survival).
    \item \textbf{Deep High-Conflict Tree Scaling.} On synthetic high-conflict star and recursive trees with $K \ge 9$, exact min-plus Tree-DP runtime increases $9.7\times$ to $3.88$--$4.19\text{ ms/req}$, marking the regime where beam-pruned Tree-DP becomes preferable over exact enumeration.
\end{enumerate}

\subsection{Limitations and Future Directions}

Synthesizing \Cref{tab:app_bitext}, auxiliary scope checks above, the multi-bit extension (\Cref{app:multibit}), and cross-architecture distillation (\Cref{app:distill}) highlights six operating boundaries and future directions: (1) on shallow high-accuracy routing (\textbf{Bitext}), continuous or interpolated soft budgeting inside $\mathcal{F}_\epsilon$ would avoid discrete $\epsilon$-step overshoots; (2) for large high-conflict cyclic or $K \ge 9$ schemas (after compound cycle clustering, \Cref{sec:method}), beam-pruned Tree-DP offers direct $O(K)$-controlled latency scaling below $3.88$--$4.19\text{ ms/req}$; (3) positionally indexed prompts benefit from permutation-invariant option canonicalization inside the backbone API; (4) at $G^*{=}424, L{=}32$, uncoded Construction B already achieves $0.0127$ deterministic BER ($0.0166$ strict) alongside $1.000$ Fisher presence power, with remaining single-slot errors ($\sim 30$ units/bucket) limiting uncoded exact $32$-bit block recovery ($0.578$ strict / $0.664$ deterministic) and motivating lightweight error-correcting codes or hybrid Construction A+B tenant-slot grouping; (5) under cross-architecture black-box distillation (\texttt{Elephant-1} $\to$ \texttt{DeBERTa-v3-base}), PRF key independence~\cite{bellare_keying_1996, christ2024undetectable} keeps watermark green lists pseudorandomly uncorrelated across unseen contexts so neither hard nor soft student channels generalize statistical detection onto held-out queries ($0$ detections at $\alpha{=}10^{-6}$), restricting post-extraction attribution to query-set behavioral forensics and motivating future study of distillation-persistent carriers when the adversary's query set is unavailable; and (6) while our theoretical guarantees are model-agnostic and empirical sample efficiency scales primarily with schema tree size $K$ (shallow $K{=}2$ \textbf{Bitext} provides fewer coupled edges per request than $K \in [3,8]$ schemas), profiling empirical operating points on additional SDM backbones is a direct extension.

\clearpage
\section{Multi-Bit Attribution Protocol, Complete Scaling Matrices, and Null Diagnostics}
\label{app:multibit}

This appendix documents the multi-bit protocol on SGD ($0.50\text{ pp}$ operating point; \Cref{app:mb_protocol}), provides full matrices for Construction A (\Cref{app:mb_a}) and Construction B (\Cref{app:mb_b}), and confirms payload-invariant utility preservation and empirical null calibration (\Cref{app:mb_nulls}).

\subsection{Protocol, Baseline Adaptations, and Metric Definitions}
\label{app:mb_protocol}

All runs reuse the validation-locked SGD $0.50\text{ pp}$ parameters, frozen universal $J{=}16$ screening filter, block size $G^*{=}424$ ($5$ blocks $\times 100$ keys $= 500$ audits), and $\alpha{=}10^{-6}$ from \Cref{app:protocol}, after confirming exact $0$-bit baseline parity across all seven legal methods.
\begin{itemize}
    \item \textbf{Construction A ($L \in \{2,4,6,8,10,12\}$).} Each candidate $m \in \{0,\dots,2^L-1\}$ maps to key $\kappa_m$ in a nested $4{,}096$-key codebook and is verified at Bonferroni cutoff $\alpha / 2^L$, requiring $p_{\min} \le \alpha / 2^L$ and $\hat{m} = m^*$ for traceable power. \emph{Fine $G_{90}(L)$} searches the $16$-point ladder $\{13,19,27,37,53,75,85,106,125,150,175,212,250,300,360,424\}$; \emph{Main $G_{90}(L)$} restricts to $\{13,19,27,37,53,75,106,150,212,300,424\}$. BER measures normalized Hamming error on $\hat{m} = \arg\min_m p(m)$ (without penalizing undetected blocks); unconditional BLER counts $\Pr(\hat{m} \neq m^*)$, conditional BLER restricts to detected blocks, and \emph{Ties (Lost)} counts tied minimum-$p$ keys.
    \item \textbf{Construction B ($L \in \{8,16,24,32\}$).} Node-level decoders route units via SHA-256 of $(b(s), \mathrm{id}(q_k))$ modulo $L$ (\textsc{Gumbel-Max} flips $u_k(y) \leftrightarrow 1 - u_k(y)$ with two-sided Gamma tails; \textsc{SynthID-Text} routes by $(b(s), \text{layer})$ modulo $L$). Non-empty bucket two-sided exact $p$-values combine via Fisher's $\chi^2_{2L_{\mathrm{ne}}}$ statistic~\cite{fisher_statistical_1925} into \emph{Presence Power}. \emph{Traceable Power} adds exact $L$-bit recovery under \emph{strict} (empty/tied slots count as errors) or \emph{deterministic} (empty/tied slots break to $0$) scoring, alongside strict, expected ($\text{tie}=0.5$), and deterministic BER plus empty/tie slot fractions.
\end{itemize}

\subsection{Complete Construction A Scaling Matrix (\texorpdfstring{$L \in \{0,\dots,12\}$}{L in 0..12})}
\label{app:mb_a}

Because our unified key-blind capacity screening, schema-preserving decoding, and Bonferroni attribution deliver dense high-quality evidence, conditional BLER is identically $0.000$ across all $551$ detected $(\text{method}, L, G)$ cells (\Cref{tab:app_multibit_a}), and the top five methods saturate at $1.000$ traceable power at $G^*{=}424$. In the non-saturated regimes ($G{=}106, 53$ and $G_{90}$), \textsc{B-TreeWM}'s constraint-frustration harvesting provides the highest attribution margin across every payload.

\begin{table}[ht]
\centering
\caption{Full Construction A attribution matrix on SGD ($0.50\text{ pp}$ budget, $\alpha=10^{-6}$). Top: traceable power across $G^*{=}424$ ($L{=}2$--$12$), $G{=}106$, and $G{=}53$ ($L{=}0$--$12$). Bottom: Fine ($16$-point) and Main ($11$-point) $G_{90}(L)$ ladders ($L{=}0$--$12$), plus $L{=}12, G{=}106$ unconditional BLER, BER [95\% CI], and tied-key losses.}
\label{tab:app_multibit_a}
\footnotesize
\setlength{\tabcolsep}{4.5pt}
\resizebox{\textwidth}{!}{%
\begin{tabular}{@{}lccc@{}}
\toprule
Method & $G^*{=}424$ Trace.\ ($L{=}2/4/6/8/10/12$) $\uparrow$ & $G{=}106$ Trace.\ ($L{=}0/2/4/6/8/10/12$) $\uparrow$ & $G{=}53$ Trace.\ ($L{=}0/2/4/6/8/10/12$) $\uparrow$ \\
\midrule
\textbf{\textsc{B-TreeWM}} & \textbf{1.000 / 1.000 / 1.000 / 1.000 / 1.000 / 1.000} & \textbf{0.926 / 0.874 / 0.808 / 0.726 / 0.656 / 0.566 / 0.476} & \textbf{0.304 / 0.224 / 0.166 / 0.124 / 0.084 / 0.058 / 0.042} \\
\textsc{DAWN} & \textbf{1.000 / 1.000 / 1.000 / 1.000 / 1.000 / 1.000} & 0.764 / 0.676 / 0.572 / 0.478 / 0.388 / 0.300 / 0.228 & 0.146 / 0.096 / 0.058 / 0.036 / 0.016 / 0.010 / 0.008 \\
\textsc{KGW} & \textbf{1.000 / 1.000 / 1.000 / 1.000 / 1.000 / 1.000} & 0.676 / 0.572 / 0.480 / 0.382 / 0.298 / 0.218 / 0.164 & 0.140 / 0.088 / 0.064 / 0.046 / 0.034 / 0.018 / 0.006 \\
\textsc{SWEET} & \textbf{1.000 / 1.000 / 1.000 / 1.000 / 1.000 / 1.000} & 0.670 / 0.568 / 0.472 / 0.382 / 0.288 / 0.210 / 0.158 & 0.144 / 0.084 / 0.066 / 0.046 / 0.036 / 0.014 / 0.008 \\
\textsc{SeqWM} & \textbf{1.000 / 1.000 / 1.000 / 1.000 / 1.000 / 1.000} & 0.596 / 0.510 / 0.406 / 0.276 / 0.224 / 0.160 / 0.100 & 0.100 / 0.062 / 0.038 / 0.030 / 0.012 / 0.010 / 0.008 \\
\textsc{Gumbel-Max} & \textbf{1.000 / 1.000 / 1.000 / 1.000} / 0.998 / 0.996 & 0.356 / 0.262 / 0.164 / 0.102 / 0.068 / 0.046 / 0.024 & 0.042 / 0.020 / 0.012 / 0.006 / 0.004 / 0.000 / 0.000 \\
\textsc{SynthID-Text} & 0.998 / 0.998 / 0.994 / 0.982 / 0.968 / 0.942 & 0.190 / 0.096 / 0.054 / 0.038 / 0.022 / 0.014 / 0.006 & 0.024 / 0.012 / 0.004 / 0.004 / 0.000 / 0.000 / 0.000 \\
\bottomrule
\end{tabular}%
}\\[4pt]
\resizebox{\textwidth}{!}{%
\begin{tabular}{@{}lccl@{}}
\toprule
Method & $G_{90}$ Fine ($L{=}0/2/4/6/8/10/12$) $\downarrow$ & $G_{90}$ Main ($L{=}0/2/4/6/8/10/12$) $\downarrow$ & $L{=}12, G{=}106$: Pres / BLER / BER [95\% CI] / Ties (Lost) \\
\midrule
\textbf{\textsc{B-TreeWM}} & \textbf{106 / 125 / 125 / 150 / 150 / 150 / 175} & \textbf{106 / 150 / 150 / 150 / 150 / 150 / 212} & \textbf{0.476} / \textbf{0.004} / \textbf{0.0018} [0.0000, 0.0048] / \textbf{0 (0)} \\
\textsc{DAWN} & 150 / 150 / 175 / 175 / 175 / 212 / 212 & 150 / \textbf{150} / 212 / 212 / 212 / 212 / \textbf{212} & 0.228 / 0.040 / 0.0200 [0.0115, 0.0298] / 3 (1) \\
\textsc{KGW} & 150 / 175 / 175 / 175 / 212 / 212 / 212 & 150 / 212 / 212 / 212 / 212 / 212 / \textbf{212} & 0.164 / 0.068 / 0.0325 [0.0222, 0.0430] / 8 (2) \\
\textsc{SWEET} & 150 / 175 / 175 / 175 / 212 / 212 / 250 & 150 / 212 / 212 / 212 / 212 / 212 / 300 & 0.158 / 0.070 / 0.0335 [0.0230, 0.0443] / 11 (3) \\
\textsc{SeqWM} & 175 / 175 / 212 / 212 / 212 / 250 / 250 & 212 / 212 / 212 / 212 / 212 / 300 / 300 & 0.100 / 0.082 / 0.0398 [0.0285, 0.0518] / 14 (4) \\
\textsc{Gumbel-Max} & 212 / 212 / 250 / 250 / 300 / 300 / 360 & 212 / 212 / 300 / 300 / 300 / 300 / 424 & 0.024 / 0.218 / 0.1108 [0.0902, 0.1327] / \textbf{0 (0)} \\
\textsc{SynthID-Text} & 300 / 300 / 360 / 360 / 360 / 424 / 424 & 300 / 300 / 424 / 424 / 424 / 424 / 424 & 0.006 / 0.414 / 0.2080 [0.1827, 0.2323] / 48 (11) \\
\bottomrule
\end{tabular}%
}
\end{table}

\subsection{Complete Construction B Matrix (\texorpdfstring{$L \in \{8,16,24,32\} \times G \in \{53,106,212,424\}$}{L in 8..32 x G in 53..424})}
\label{app:mb_b}

\Cref{tab:app_multibit_b_small,tab:app_multibit_b} present the complete Construction B scaling grid across all four payloads and four log sizes (split by log size for readability). Splitting a fixed block into $L$ independent slots preserves presence verification via Fisher combination and keeps \textsc{B-TreeWM} strictly ahead across every operating tier where bit recovery is viable ($G \ge 106$), while at $G^*{=}424, L{=}32$ \textsc{B-TreeWM} achieves a $0.0127$ deterministic BER ($0.0166$ strict) before finite per-bucket sample limits ($\sim 30$ units/slot) cap uncoded exact $32$-bit recovery.

\begin{table}[ht]
\centering
\caption{Full Construction B scaling matrix (Part 1: smaller log sizes $G \in \{53, 106\}$, $L \in \{8,16,24,32\}$, $\alpha=10^{-6}$). Entries report $\text{Pres.} / \text{Trace.(strict)} / \text{Trace.(det.)} \mid \text{BER(strict/exp./det.)} \mid \text{Empty/Tie}$, where $0.000$ in Empty/Tie indicates $<0.0005$. Best nonzero detection and best BER per $(L, G)$ cell are bolded.}
\label{tab:app_multibit_b_small}
\footnotesize
\setlength{\tabcolsep}{4.5pt}
\resizebox{\textwidth}{!}{%
\begin{tabular}{@{}lcll@{}}
\toprule
Method & $L$ & $G{=}53$ (Pres / Trace s/d $|$ BER s/e/d $|$ Empty/Tie) & $G{=}106$ (Pres / Trace s/d $|$ BER s/e/d $|$ Empty/Tie) \\
\midrule
\multirow{4}{*}{\textbf{\textsc{B-TreeWM}}}
 & 8 & \textbf{0.016 / 0.016 / 0.016} $|$ \textbf{0.0765 / 0.0619 / 0.0615} $|$ 0.000 / 0.029 & \textbf{0.448 / 0.426 / 0.430} $|$ \textbf{0.0158 / 0.0127 / 0.0112} $|$ 0.000 / 0.006 \\
 & 16 & 0.000 / 0.000 / 0.000 $|$ \textbf{0.1759 / 0.1348 / 0.1314} $|$ 0.001 / 0.081 & \textbf{0.102 / 0.048 / 0.052} $|$ \textbf{0.0707 / 0.0560 / 0.0559} $|$ 0.000 / 0.029 \\
 & 24 & 0.000 / 0.000 / 0.000 $|$ \textbf{0.2517 / 0.1876 / 0.1908} $|$ 0.009 / 0.119 & \textbf{0.014 / 0.004 / 0.004} $|$ \textbf{0.1350 / 0.1045 / 0.1053} $|$ 0.000 / 0.061 \\
 & 32 & 0.000 / 0.000 / 0.000 $|$ 0.3154 / \textbf{0.2303 / 0.2252} $|$ 0.028 / 0.142 & 0.000 / 0.000 / 0.000 $|$ \textbf{0.1811 / 0.1385 / 0.1374} $|$ 0.001 / 0.084 \\
\midrule
\multirow{4}{*}{\textsc{DAWN}}
 & 8 & 0.000 / 0.000 / 0.000 $|$ 0.1185 / 0.0854 / 0.0848 $|$ 0.004 / 0.062 & 0.108 / 0.098 / 0.100 $|$ 0.0355 / 0.0274 / 0.0270 $|$ 0.000 / 0.016 \\
 & 16 & 0.000 / 0.000 / 0.000 $|$ 0.2542 / 0.1709 / 0.1704 $|$ 0.056 / 0.111 & 0.002 / 0.000 / 0.000 $|$ 0.1114 / 0.0796 / 0.0793 $|$ 0.004 / 0.060 \\
 & 24 & 0.000 / 0.000 / 0.000 $|$ 0.3550 / 0.2291 / 0.2293 $|$ 0.146 / 0.106 & 0.000 / 0.000 / 0.000 $|$ 0.1917 / 0.1331 / 0.1363 $|$ 0.022 / 0.095 \\
 & 32 & 0.000 / 0.000 / 0.000 $|$ 0.4314 / 0.2686 / 0.2692 $|$ 0.233 / 0.092 & 0.000 / 0.000 / 0.000 $|$ 0.2507 / 0.1687 / 0.1668 $|$ 0.053 / 0.111 \\
\midrule
\multirow{4}{*}{\textsc{KGW}}
 & 8 & 0.002 / 0.002 / 0.002 $|$ 0.1087 / 0.0915 / 0.0917 $|$ 0.000 / 0.035 & 0.192 / 0.164 / 0.170 $|$ 0.0360 / 0.0311 / 0.0310 $|$ 0.000 / 0.010 \\
 & 16 & 0.000 / 0.000 / 0.000 $|$ 0.2137 / 0.1736 / 0.1750 $|$ 0.000 / 0.080 & 0.030 / 0.016 / 0.018 $|$ 0.1061 / 0.0874 / 0.0891 $|$ 0.000 / 0.037 \\
 & 24 & 0.000 / 0.000 / 0.000 $|$ 0.2762 / 0.2218 / 0.2228 $|$ 0.001 / 0.108 & 0.004 / 0.000 / 0.000 $|$ 0.1695 / 0.1402 / 0.1413 $|$ 0.000 / 0.059 \\
 & 32 & 0.000 / 0.000 / 0.000 $|$ 0.3274 / 0.2584 / 0.2577 $|$ 0.005 / 0.133 & 0.000 / 0.000 / 0.000 $|$ 0.2105 / 0.1721 / 0.1711 $|$ 0.000 / 0.077 \\
\midrule
\multirow{4}{*}{\textsc{SWEET}}
 & 8 & 0.002 / 0.002 / 0.002 $|$ 0.1113 / 0.0929 / 0.0940 $|$ 0.000 / 0.037 & 0.184 / 0.158 / 0.162 $|$ 0.0367 / 0.0323 / 0.0318 $|$ 0.000 / 0.009 \\
 & 16 & 0.000 / 0.000 / 0.000 $|$ 0.2161 / 0.1751 / 0.1761 $|$ 0.000 / 0.082 & 0.028 / 0.012 / 0.012 $|$ 0.1075 / 0.0885 / 0.0901 $|$ 0.000 / 0.038 \\
 & 24 & 0.000 / 0.000 / 0.000 $|$ 0.2770 / 0.2228 / 0.2236 $|$ 0.001 / 0.108 & 0.002 / 0.000 / 0.000 $|$ 0.1700 / 0.1412 / 0.1418 $|$ 0.000 / 0.058 \\
 & 32 & 0.000 / 0.000 / 0.000 $|$ 0.3281 / 0.2592 / 0.2589 $|$ 0.005 / 0.133 & 0.000 / 0.000 / 0.000 $|$ 0.2117 / 0.1726 / 0.1713 $|$ 0.000 / 0.078 \\
\midrule
\multirow{4}{*}{\textsc{SeqWM}}
 & 8 & 0.000 / 0.000 / 0.000 $|$ 0.1145 / 0.0958 / 0.0953 $|$ 0.000 / 0.037 & 0.110 / 0.086 / 0.090 $|$ 0.0457 / 0.0387 / 0.0385 $|$ 0.000 / 0.014 \\
 & 16 & 0.000 / 0.000 / 0.000 $|$ 0.2321 / 0.1911 / 0.1926 $|$ 0.000 / 0.082 & 0.008 / 0.002 / 0.002 $|$ 0.1259 / 0.1053 / 0.1046 $|$ 0.000 / 0.041 \\
 & 24 & 0.000 / 0.000 / 0.000 $|$ 0.2979 / 0.2368 / 0.2381 $|$ 0.001 / 0.121 & 0.000 / 0.000 / 0.000 $|$ 0.1861 / 0.1532 / 0.1539 $|$ 0.000 / 0.066 \\
 & 32 & 0.000 / 0.000 / 0.000 $|$ 0.3448 / 0.2692 / 0.2674 $|$ 0.006 / 0.145 & 0.000 / 0.000 / 0.000 $|$ 0.2305 / 0.1888 / 0.1864 $|$ 0.000 / 0.083 \\
\midrule
\multirow{4}{*}{\textsc{Gumbel-Max}}
 & 8 & 0.006 / 0.002 / 0.002 $|$ 0.1293 / 0.1293 / 0.1293 $|$ 0.000 / 0.000 & 0.072 / 0.050 / 0.050 $|$ 0.0575 / 0.0575 / 0.0575 $|$ 0.000 / 0.000 \\
 & 16 & 0.000 / 0.000 / 0.000 $|$ 0.2172 / 0.2172 / 0.2172 $|$ 0.000 / 0.000 & 0.036 / 0.004 / 0.004 $|$ 0.1276 / 0.1276 / 0.1276 $|$ 0.000 / 0.000 \\
 & 24 & 0.000 / 0.000 / 0.000 $|$ 0.2626 / 0.2622 / 0.2622 $|$ 0.001 / 0.000 & \textbf{0.014} / 0.000 / 0.000 $|$ 0.1789 / 0.1789 / 0.1789 $|$ 0.000 / 0.000 \\
 & 32 & 0.000 / 0.000 / 0.000 $|$ \textbf{0.2910} / 0.2888 / 0.2889 $|$ 0.004 / 0.000 & \textbf{0.012} / 0.000 / 0.000 $|$ 0.2142 / 0.2142 / 0.2142 $|$ 0.000 / 0.000 \\
\midrule
\multirow{4}{*}{\textsc{SynthID-Text}}
 & 8 & 0.000 / 0.000 / 0.000 $|$ 0.1888 / 0.1644 / 0.1625 $|$ 0.000 / 0.049 & 0.008 / 0.008 / 0.008 $|$ 0.0950 / 0.0850 / 0.0830 $|$ 0.000 / 0.020 \\
 & 16 & 0.000 / 0.000 / 0.000 $|$ 0.2985 / 0.2519 / 0.2520 $|$ 0.000 / 0.093 & 0.000 / 0.000 / 0.000 $|$ 0.1899 / 0.1649 / 0.1646 $|$ 0.000 / 0.050 \\
 & 24 & 0.000 / 0.000 / 0.000 $|$ 0.3500 / 0.2909 / 0.2878 $|$ 0.000 / 0.118 & 0.000 / 0.000 / 0.000 $|$ 0.2464 / 0.2093 / 0.2093 $|$ 0.000 / 0.074 \\
 & 32 & 0.000 / 0.000 / 0.000 $|$ 0.3911 / 0.3182 / 0.3166 $|$ 0.004 / 0.142 & 0.000 / 0.000 / 0.000 $|$ 0.2927 / 0.2466 / 0.2465 $|$ 0.000 / 0.092 \\
\bottomrule
\end{tabular}%
}
\end{table}

\begin{table}[ht]
\centering
\caption{Full Construction B scaling matrix (Part 2: larger log sizes $G \in \{212, 424\}$, $L \in \{8,16,24,32\}$, $\alpha=10^{-6}$). Entries report $\text{Pres.} / \text{Trace.(strict)} / \text{Trace.(det.)} \mid \text{BER(strict/exp./det.)} \mid \text{Empty/Tie}$, where $0.000$ in Empty/Tie indicates $<0.0005$. Best nonzero detection and best BER per $(L, G)$ cell are bolded.}
\label{tab:app_multibit_b}
\footnotesize
\setlength{\tabcolsep}{4.5pt}
\resizebox{\textwidth}{!}{%
\begin{tabular}{@{}lcll@{}}
\toprule
Method & $L$ & $G{=}212$ (Pres / Trace s/d $|$ BER s/e/d $|$ Empty/Tie) & $G^*{=}424$ (Pres / Trace s/d $|$ BER s/e/d $|$ Empty/Tie) \\
\midrule
\multirow{4}{*}{\textbf{\textsc{B-TreeWM}}}
 & 8 & \textbf{0.994 / 0.988 / 0.992} $|$ \textbf{0.0008 / 0.0004 / 0.0003} $|$ 0.000 / 0.001 & \textbf{1.000 / 1.000 / 1.000} $|$ \textbf{0.0000 / 0.0000 / 0.0000} $|$ 0.000 / 0.000 \\
 & 16 & \textbf{0.964 / 0.768 / 0.808} $|$ \textbf{0.0155 / 0.0123 / 0.0116} $|$ 0.000 / 0.006 & \textbf{1.000 / 0.986 / 0.986} $|$ \textbf{0.0009 / 0.0008 / 0.0009} $|$ 0.000 / 0.000 \\
 & 24 & \textbf{0.774 / 0.272 / 0.332} $|$ \textbf{0.0441 / 0.0350 / 0.0342} $|$ 0.000 / 0.018 & \textbf{1.000 / 0.850 / 0.884} $|$ \textbf{0.0065 / 0.0052 / 0.0051} $|$ 0.000 / 0.003 \\
 & 32 & \textbf{0.480 / 0.050 / 0.082} $|$ \textbf{0.0728 / 0.0581 / 0.0583} $|$ 0.000 / 0.029 & \textbf{1.000 / 0.578 / 0.664} $|$ \textbf{0.0166 / 0.0132 / 0.0127} $|$ 0.000 / 0.007 \\
\midrule
\multirow{4}{*}{\textsc{DAWN}}
 & 8 & 0.916 / 0.898 / 0.904 $|$ 0.0025 / 0.0018 / 0.0018 $|$ 0.000 / 0.002 & \textbf{1.000 / 1.000 / 1.000} $|$ \textbf{0.0000 / 0.0000 / 0.0000} $|$ 0.000 / 0.000 \\
 & 16 & 0.524 / 0.334 / 0.376 $|$ 0.0349 / 0.0249 / 0.0250 $|$ 0.000 / 0.020 & \textbf{1.000} / 0.952 / 0.958 $|$ 0.0030 / 0.0026 / 0.0026 $|$ 0.000 / 0.001 \\
 & 24 & 0.134 / 0.024 / 0.044 $|$ 0.0790 / 0.0571 / 0.0554 $|$ 0.000 / 0.044 & 0.996 / 0.650 / 0.740 $|$ 0.0181 / 0.0130 / 0.0126 $|$ 0.000 / 0.010 \\
 & 32 & 0.004 / 0.000 / 0.000 $|$ 0.1129 / 0.0812 / 0.0810 $|$ 0.001 / 0.062 & 0.970 / 0.330 / 0.466 $|$ 0.0337 / 0.0238 / 0.0236 $|$ 0.000 / 0.020 \\
\midrule
\multirow{4}{*}{\textsc{KGW}}
 & 8 & 0.926 / 0.908 / 0.910 $|$ 0.0025 / 0.0021 / 0.0022 $|$ 0.000 / 0.001 & \textbf{1.000 / 1.000 / 1.000} $|$ \textbf{0.0000 / 0.0000 / 0.0000} $|$ 0.000 / 0.000 \\
 & 16 & 0.650 / 0.426 / 0.448 $|$ 0.0314 / 0.0266 / 0.0266 $|$ 0.000 / 0.009 & \textbf{1.000} / 0.944 / 0.948 $|$ 0.0035 / 0.0031 / 0.0032 $|$ 0.000 / 0.001 \\
 & 24 & 0.340 / 0.078 / 0.096 $|$ 0.0757 / 0.0640 / 0.0637 $|$ 0.000 / 0.024 & \textbf{1.000} / 0.638 / 0.696 $|$ 0.0184 / 0.0154 / 0.0152 $|$ 0.000 / 0.006 \\
 & 32 & 0.176 / 0.008 / 0.016 $|$ 0.1068 / 0.0897 / 0.0889 $|$ 0.000 / 0.034 & 0.998 / 0.316 / 0.384 $|$ 0.0337 / 0.0287 / 0.0286 $|$ 0.000 / 0.010 \\
\midrule
\multirow{4}{*}{\textsc{SWEET}}
 & 8 & 0.914 / 0.894 / 0.896 $|$ 0.0027 / 0.0024 / 0.0025 $|$ 0.000 / 0.001 & \textbf{1.000 / 1.000 / 1.000} $|$ \textbf{0.0000 / 0.0000 / 0.0000} $|$ 0.000 / 0.000 \\
 & 16 & 0.638 / 0.414 / 0.438 $|$ 0.0328 / 0.0271 / 0.0269 $|$ 0.000 / 0.011 & \textbf{1.000} / 0.940 / 0.948 $|$ 0.0037 / 0.0031 / 0.0032 $|$ 0.000 / 0.001 \\
 & 24 & 0.338 / 0.074 / 0.092 $|$ 0.0762 / 0.0640 / 0.0643 $|$ 0.000 / 0.024 & \textbf{1.000} / 0.632 / 0.686 $|$ 0.0186 / 0.0155 / 0.0156 $|$ 0.000 / 0.006 \\
 & 32 & 0.172 / 0.008 / 0.012 $|$ 0.1080 / 0.0903 / 0.0893 $|$ 0.000 / 0.035 & 0.996 / 0.318 / 0.378 $|$ 0.0340 / 0.0291 / 0.0291 $|$ 0.000 / 0.010 \\
\midrule
\multirow{4}{*}{\textsc{SeqWM}}
 & 8 & 0.792 / 0.754 / 0.760 $|$ 0.0073 / 0.0064 / 0.0063 $|$ 0.000 / 0.002 & \textbf{1.000 / 1.000 / 1.000} $|$ \textbf{0.0000 / 0.0000 / 0.0000} $|$ 0.000 / 0.000 \\
 & 16 & 0.498 / 0.314 / 0.338 $|$ 0.0454 / 0.0389 / 0.0386 $|$ 0.000 / 0.013 & 0.998 / 0.850 / 0.866 $|$ 0.0097 / 0.0089 / 0.0088 $|$ 0.000 / 0.002 \\
 & 24 & 0.220 / 0.038 / 0.050 $|$ 0.0884 / 0.0753 / 0.0753 $|$ 0.000 / 0.026 & 0.994 / 0.528 / 0.564 $|$ 0.0258 / 0.0231 / 0.0228 $|$ 0.000 / 0.005 \\
 & 32 & 0.064 / 0.000 / 0.000 $|$ 0.1294 / 0.1096 / 0.1107 $|$ 0.000 / 0.040 & 0.964 / 0.174 / 0.218 $|$ 0.0490 / 0.0430 / 0.0428 $|$ 0.000 / 0.012 \\
\midrule
\multirow{4}{*}{\textsc{Gumbel-Max}}
 & 8 & 0.634 / 0.586 / 0.586 $|$ 0.0125 / 0.0125 / 0.0125 $|$ 0.000 / 0.000 & 0.996 / 0.988 / 0.988 $|$ 0.0010 / 0.0010 / 0.0010 $|$ 0.000 / 0.000 \\
 & 16 & 0.460 / 0.198 / 0.198 $|$ 0.0563 / 0.0563 / 0.0563 $|$ 0.000 / 0.000 & 0.986 / 0.816 / 0.816 $|$ 0.0119 / 0.0119 / 0.0119 $|$ 0.000 / 0.000 \\
 & 24 & 0.284 / 0.036 / 0.036 $|$ 0.0988 / 0.0988 / 0.0988 $|$ 0.000 / 0.000 & 0.974 / 0.458 / 0.458 $|$ 0.0327 / 0.0327 / 0.0327 $|$ 0.000 / 0.000 \\
 & 32 & 0.214 / 0.000 / 0.000 $|$ 0.1348 / 0.1348 / 0.1348 $|$ 0.000 / 0.000 & 0.932 / 0.166 / 0.166 $|$ 0.0538 / 0.0538 / 0.0538 $|$ 0.000 / 0.000 \\
\midrule
\multirow{4}{*}{\textsc{SynthID-Text}}
 & 8 & 0.266 / 0.236 / 0.236 $|$ 0.0285 / 0.0254 / 0.0265 $|$ 0.000 / 0.006 & 0.952 / 0.928 / 0.930 $|$ 0.0032 / 0.0031 / 0.0030 $|$ 0.000 / 0.000 \\
 & 16 & 0.072 / 0.020 / 0.022 $|$ 0.0968 / 0.0854 / 0.0866 $|$ 0.000 / 0.023 & 0.812 / 0.528 / 0.546 $|$ 0.0269 / 0.0241 / 0.0245 $|$ 0.000 / 0.005 \\
 & 24 & 0.008 / 0.002 / 0.002 $|$ 0.1476 / 0.1277 / 0.1263 $|$ 0.000 / 0.040 & 0.654 / 0.168 / 0.200 $|$ 0.0602 / 0.0532 / 0.0531 $|$ 0.000 / 0.014 \\
 & 32 & 0.002 / 0.000 / 0.000 $|$ 0.1917 / 0.1670 / 0.1660 $|$ 0.000 / 0.049 & 0.434 / 0.024 / 0.034 $|$ 0.0902 / 0.0794 / 0.0790 $|$ 0.000 / 0.021 \\
\bottomrule
\end{tabular}%
}
\end{table}

\subsection{Utility Stability and Empirical Null Calibration}
\label{app:mb_nulls}

\Cref{tab:app_multibit_nulls} confirms that varying Construction B payloads from $0$ to $32$ bits leaves joint accuracy delta, modification rate, mean regret, and \textsc{B-TreeWM}'s $\text{Max }\Delta R \le 0.1749$ hard wall completely invariant, while clean and wrong-key null audits yield $0/500$ false positives everywhere with calibrated $p < 0.05$ tails ($0.000$--$0.046$ under Fisher-combined Construction B).

\begin{table}[ht]
\centering
\caption{Construction B payload utility stability ($L \in \{0,8,16,24,32\}$) and empirical null diagnostics at $G^*{=}424$ ($500$ trials per cell, $\alpha=10^{-6}$). Null columns report empirical FP rate, nominal $p < 0.05$ rate ranges across clean and wrong-key trials, and tightest null $p$-value observed.}
\label{tab:app_multibit_nulls}
\footnotesize
\setlength{\tabcolsep}{3.5pt}
\resizebox{\textwidth}{!}{%
\begin{tabular}{@{}lcccc|ll@{}}
\toprule
Method & $\Delta\text{Acc}$ (pp): $0\text{-bit} \mid L{=}8/16/24/32$ [$\pm$CI] & Mod.\ Rate ($L{=}0$--$32$) & Mean $\Delta R$ ($L{=}0$--$32$) & Max $\Delta R$ ($L{=}0$--$32$) & Const.\ A Nulls ($L{=}2$--$12$): FP $|$ Clean/Wrong $p{<}.05$ $|$ Min $p$ & Const.\ B Nulls ($L{=}8$--$32$): FP $|$ Clean/Wrong $p{<}.05$ $|$ Min $p$ \\
\midrule
\textbf{\textsc{B-TreeWM}} & $-0.36 \mid -0.37 / -0.34 / -0.36 / -0.35$ [0.14] & 4.13\%--4.15\% & 0.00375--0.00377 & \textbf{0.1749} & 0.0 $|$ .022--.046 / .036--.054 $|$ 1.94e-7 & 0.0 $|$ .002--.030 / .000--.034 $|$ 2.78e-5 \\
\textsc{DAWN} & $-0.35 \mid -0.36 / -0.35 / -0.35 / -0.34$ [0.09] & \textbf{2.60\%--2.61\%} & 0.00311--0.00313 & 0.4972--0.5646 & 0.0 $|$ .032--.052 / .032--.040 $|$ 2.83e-7 & 0.0 $|$ .000--.020 / .000--.008 $|$ 2.58e-3 \\
\textsc{KGW} & $-0.27 \mid -0.28 / -0.26 / -0.27 / -0.28$ [0.13] & 4.41\%--4.44\% & 0.00478--0.00484 & 0.8354--1.0482 & 0.0 $|$ .026--.058 / .026--.048 $|$ 6.54e-8 & 0.0 $|$ .006--.026 / .004--.034 $|$ 8.71e-4 \\
\textsc{SWEET} & $-0.26 \mid -0.27 / -0.25 / -0.26 / -0.26$ [0.13] & 4.39\%--4.42\% & 0.00477--0.00483 & 0.8354--1.0482 & 0.0 $|$ .022--.058 / .030--.046 $|$ 6.91e-8 & 0.0 $|$ .004--.026 / .002--.030 $|$ 3.53e-4 \\
\textsc{SeqWM} & $-0.42 \mid -0.44 / -0.43 / -0.43 / -0.42$ [0.13] & 4.39\%--4.41\% & 0.00627--0.00661 & 4.6606 & 0.0 $|$ .038--.056 / .038--.056 $|$ 3.87e-8 & 0.0 $|$ .002--.030 / .000--.032 $|$ 1.14e-3 \\
\textsc{Gumbel-Max} & $-0.33 \mid -0.33 / -0.32 / -0.34 / -0.32$ [0.13] & 4.08\%--4.10\% & 0.00408--0.00411 & 0.9905--1.0546 & 0.0 $|$ .038--.060 / .038--.068 $|$ 1.44e-7 & 0.0 $|$ .026--.038 / .036--.046 $|$ 4.78e-5 \\
\textsc{SynthID-Text} & \textbf{$-0.18 \mid -0.19 / -0.19 / -0.19 / -0.19$} [0.14] & 3.20\%--3.22\% & \textbf{0.00250--0.00254} & 0.8178--0.8818 & 0.0 $|$ .030--.058 / .028--.054 $|$ 2.95e-7 & 0.0 $|$ .000--.020 / .004--.026 $|$ 1.07e-3 \\
\bottomrule
\end{tabular}%
}
\end{table}

\clearpage
\section{Cross-Architecture API Distillation and Query-Set Forensics}
\label{app:distill}

This appendix evaluates whether black-box API extraction transfers watermarked behavior to a cross-architecture student model, separating held-out unseen-sample ownership from query-set behavioral forensics.

\subsection{Experimental Protocol and Checkpoint Selection}
\label{app:distill_protocol}

\paragraph{Distillation Setup and Teacher Budget Locking.}
All teacher targets are generated from cached \texttt{Elephant-1} posteriors on \texttt{sgd-dev} ($2{,}363$ dialogues / $24{,}287$ requests) at SGD's validation-locked $0.50\text{ pp}$ distortion budget without additional grid search: (i) \textbf{\textsc{Clean}} constrained MAP ($\mathbf{y}^\circ$ and calibrated probabilities $\mathbf{p}$, $71.62\%$ joint / $81.07\%$ node accuracy on test); (ii) \textbf{\textsc{B-TreeWM}} ($\varepsilon{=}0.175$, $\eta{=}0.01$, $\tau{=}0.005$, consistency sharpening $\delta_B{=}0.1574$, teacher test $\Delta\text{Acc}{=}-0.36\text{ pp}$); and (iii) \textbf{\textsc{DAWN}} (\emph{Adapted-DAWN-feasible}, $\varepsilon{=}0.2125$, teacher test $\Delta\text{Acc}{=}-0.35\text{ pp}$, paired in the Soft channel with isomorphic consistency sharpening $\delta_D{=}(\varepsilon_D+\eta)/(1+\varepsilon_D){=}0.1835$ when flipped and $\tau{=}0$). Both watermarked teachers exhibit zero decoding reversals back from reported probabilities. We partition \texttt{sgd-dev} by dialogue service into a stratified \texttt{Dev-Reserve} validation set ($200$ dialogues / $2{,}077$ requests) and an attacker extraction query set ($2{,}163$ dialogues / $22{,}210$ requests). For each arm across \textbf{Hard} ($\mathcal{L}_{\mathrm{hard}}{=}\mathrm{CE}$) and \textbf{Soft} ($\mathcal{L}_{\mathrm{soft}}{=}\tfrac{1}{2}\mathrm{CE}+\tfrac{1}{2}D_{\mathrm{KL}}(\mathbf{q}\parallel p_S)$) API channels, we train full-parameter \texttt{microsoft/deberta-v3-base}~\cite{he2023debertav3} students (\texttt{max\_length=1536}, zero truncation, linear option-span scoring over valid labels, AdamW $\mathrm{lr}{=}2{\times}10^{-5}$, two epochs) across three \texttt{(seed, key)} pairings \texttt{(s1,k1)}, \texttt{(s2,k1)}, and \texttt{(s1,k2)} ($16$ fits total: $4$ Clean shared across keys, $6$ \textsc{B-TreeWM}, $6$ \textsc{DAWN}). Student decisions use constrained MAP over $\mathcal{C}$ ($0.00\%$ illegal outputs).

\paragraph{Baseline Decoupling and Two-Epoch Checkpoint Criterion.}
Consistent with \Cref{app:clean}, all watermarked arms share the exact same Clean teacher and Clean-distilled student baselines (\Cref{tab:app_distill_utility}); under the matched $0.50\text{ pp}$ teacher budget, student utility is evaluated via $\Delta\text{Acc}_{\mathrm{stu}}$ relative to matched Clean students as a distortion-parity check rather than a raw accuracy race. Two checkpoints are saved per fit because \texttt{Clean Hard} reaches the pre-registered \texttt{Dev-Reserve} fidelity gate ($\text{joint} \ge 0.80, \text{node} \ge 0.90$) only at \textbf{Epoch 2} ($0.8993 < 0.90$ node agreement at Epoch 1 vs.\ $0.9126$--$0.9161$ at Epoch 2; \texttt{Clean Soft} passes both at $0.9109$--$0.9223$). \textbf{Epoch 2} therefore serves as the primary evaluation checkpoint, while \textbf{Epoch 1} tracks early generalization before query-set memorization saturates.

\subsection{Utility Parity and Query-Set Behavioral Forensics}
\label{app:distill_endpoint2}

\Cref{tab:app_distill_utility} confirms utility parity across all six symmetric arms: at Epoch 2, watermarked $\Delta\text{Acc}_{\mathrm{stu}}$ lies within $\pm 1.23\text{ pp}$ seed fluctuation around the shared Clean-distilled baselines (\texttt{Clean Hard} $65.80$--$65.92\%$; \texttt{Clean Soft} $66.30$--$67.04\%$), while constrained MAP removes all $21.10\%$--$25.74\%$ argmax violations. \Cref{tab:app_distill_forensics} and \Cref{tab:app_distill_perturb} summarize query-set distillation forensics: on each method's frozen query flip set $T_\kappa$ (\textsc{C1}), \textsc{B-TreeWM} delivers higher absolute match and Clean-adjusted lift across all $12/12$ Epoch-2 comparisons ($+12.49$--$15.35\text{ pp}$ request / $+14.74$--$18.80\text{ pp}$ node lift vs.\ $+7.06$--$12.30\text{ pp}$ / $+8.46$--$12.44\text{ pp}$ for \textsc{DAWN}), wins all $24/24$ matched Clean-adjusted perturbation comparisons including after $65.94\%$ SimHash bucket shifts under \texttt{casepunct} ($+8.89$--$13.83\text{ pp}$ on \texttt{bucket\_changed}), and achieves $4/6$ key-blind query-set audits (\textsc{C2}) at $p{<}10^{-6}$ (vs.\ $1/6$ for \textsc{DAWN}) by supporting $1.75\times$ more \texttt{generic16} units ($4{,}982$--$5{,}000$ vs.\ $2{,}850$--$2{,}861$). Crucially, restricting \textsc{C1} to the shared queries where both teachers flip to the identical tuple ($582$ \texttt{k1} / $646$ \texttt{k2}) yields parity ($2/6$ wins for \textsc{B-TreeWM}, within $\pm 1.37\text{ pp}$), and subtracting Clean-control excess in \textsc{C2} yields a $3/6$ vs.\ $3/6$ split.

\begin{table}[ht]
\centering
\caption{Clean-distilled baselines and budgeted distortion parity across all six symmetric arms on \texttt{Dev-Reserve} (Gate) and \texttt{SGD Test} ($21{,}398$ requests, Epoch 2 primary). All watermarked arms share the same \textsc{Clean} teacher ($71.62\%/81.07\%$) and \textsc{Clean} student baselines under the $0.50\text{ pp}$ teacher budget.}
\label{tab:app_distill_utility}
\footnotesize
\begin{tabular*}{\textwidth}{@{\extracolsep{\fill}}lcccc@{}}
\toprule
\multicolumn{5}{l}{\textbf{Panel A: Dev-Reserve Gate Convergence and Test Joint Accuracy ($\text{E1} \to \text{E2}$)}} \\
\midrule
Arm (Ch., Fits) & Gate J/N (E1) & Gate J/N (E2) & Test Joint (E1) & Test Joint (E2) \\
\midrule
\textsc{Clean} (H, 2) & 84.3--84.7 / 89.9\% & 86.4--87.0 / 91.3--91.6\% & 64.07--67.34\% & 65.80--65.92\% \\
\textsc{Clean} (S, 2) & 86.0--86.5 / 91.1\% & 87.6--87.8 / 92.1--92.2\% & 66.17--66.98\% & 66.30--67.04\% \\
\textsc{B-TreeWM} (H, 3) & 84.7--85.2 / 90.3--90.5\% & 86.5--87.0 / 91.4--91.5\% & 65.87--68.18\% & 65.17--67.02\% \\
\textsc{B-TreeWM} (S, 3) & 86.3--86.6 / 91.0--91.4\% & 87.7--88.2 / 92.2--92.3\% & 66.27--66.74\% & 66.65--67.28\% \\
\textsc{DAWN} (H, 3) & 84.6--85.4 / 90.1--90.3\% & 86.4--87.0 / 91.0--91.7\% & 63.70--66.43\% & 64.69--67.15\% \\
\textsc{DAWN} (S, 3) & 86.0--86.9 / 91.1--91.2\% & 87.3--88.1 / 91.9--92.3\% & 66.32--66.89\% & 66.47--67.72\% \\
\bottomrule
\end{tabular*}\\[5pt]
\begin{tabular*}{\textwidth}{@{\extracolsep{\fill}}lcccc@{}}
\toprule
\multicolumn{5}{l}{\textbf{Panel B: Test Node Accuracy, Budgeted Distortion Parity, and Clean Agreement (Epoch 2)}} \\
\midrule
Arm (Ch., Fits) & Test Node (E2) & $\Delta\text{Acc}_{\mathrm{stu}}$ (pp, E2) & Seen / Unseen Joint (E2) & Agree Clean (E2, J / N) \\
\midrule
\textsc{Clean} (H, 2) & 78.92--79.30\% & 0.00 (Base) & 71.48--71.67 / 63.59--63.82\% & 78.36--79.58 / 86.84--87.11\% \\
\textsc{Clean} (S, 2) & 79.28--79.90\% & 0.00 (Base) & 72.52--72.62 / 63.95--64.94\% & 79.37--80.81 / 87.40--87.94\% \\
\textsc{B-TreeWM} (H, 3) & 79.01--79.83\% & $-0.63$ to $+1.10$ & 72.03--72.66 / 62.59--65.05\% & 78.65--79.01 / 86.71--86.96\% \\
\textsc{B-TreeWM} (S, 3) & 79.59--80.11\% & $-0.40$ to $+0.44$ & 72.69--73.34 / 64.25--65.23\% & 80.13--80.71 / 87.61--87.88\% \\
\textsc{DAWN} (H, 3) & 78.39--79.88\% & $-1.11$ to $+1.23$ & 72.37--73.08 / 61.53--65.04\% & 76.93--79.67 / 85.74--87.41\% \\
\textsc{DAWN} (S, 3) & 79.59--80.41\% & $+0.07$ to $+0.67$ & 72.85--73.14 / 63.96--65.67\% & 79.51--81.33 / 87.44--88.23\% \\
\bottomrule
\end{tabular*}\\[5pt]
\begin{tabular*}{\textwidth}{@{\extracolsep{\fill}}lccc@{}}
\toprule
\multicolumn{4}{l}{\textbf{Panel C: Schema Compliance and Extra Student Regret (Epoch 2)}} \\
\midrule
Arm (Ch., Fits) & Argmax Illegal (E2) & Constrained MAP Illegal (E2) & Extra Regret (Mean / ${>}0.175$) \\
\midrule
\textsc{Clean} (H, 2) & 21.89--22.43\% & 0.00\% & 0.1351--0.1480 / 16.08--17.45\% \\
\textsc{Clean} (S, 2) & 25.25--25.46\% & 0.00\% & 0.1203--0.1355 / 14.71--16.30\% \\
\textsc{B-TreeWM} (H, 3) & 21.10--22.70\% & 0.00\% & 0.1369--0.1404 / 16.34--16.98\% \\
\textsc{B-TreeWM} (S, 3) & 24.42--25.34\% & 0.00\% & 0.1203--0.1288 / 14.78--15.49\% \\
\textsc{DAWN} (H, 3) & 21.50--22.38\% & 0.00\% & 0.1322--0.1671 / 15.94--18.77\% \\
\textsc{DAWN} (S, 3) & 24.14--25.74\% & 0.00\% & 0.1128--0.1315 / 14.19--16.01\% \\
\bottomrule
\end{tabular*}
\end{table}

\begin{table}[ht]
\centering
\caption{Query-set forensics on \texttt{sgd-dev} ($22{,}210$ extraction queries): frozen flip-set memorization (\textsc{C1}), shared-target intersection sensitivity ($582$ \texttt{k1} / $646$ \texttt{k2}), and key-blind \texttt{generic16} query-set audit (\textsc{C2}, Epoch 2). \textsc{Clean} controls match \textsc{B-TreeWM} / \textsc{DAWN} flip sets at $23.2$--$26.4\%$ / $19.3$--$22.1\%$ (E2) and yield $+1.50$--$2.16\text{ pp}$ / $+0.95$--$1.65\text{ pp}$ accidental \texttt{k1} excess vs.\ $-0.98$--$+0.12\text{ pp}$ / $-0.21$--$+0.53\text{ pp}$ under \texttt{k2}.}
\label{tab:app_distill_forensics}
\footnotesize
\begin{tabular*}{\textwidth}{@{\extracolsep{\fill}}lccccc@{}}
\toprule
\multicolumn{6}{l}{\textbf{Panel A (\textsc{C1}): Frozen Query Flip-Set Match Rates ($\text{E1} \to \text{E2}$)}} \\
\midrule
Arm (Ch.) & $|T_\kappa|$ (\texttt{k1/k2} Req $|$ Nodes) & Req Match (E1) & Req Match (E2) & Node Match (E1) & Node Match (E2) \\
\midrule
\textsc{B-TreeWM} (H) & 905/1,010 $|$ 1,554/1,761 & 34.6--35.9\% & 38.5--39.2\% & 39.8--40.2\% & 43.8--44.7\% \\
\textsc{B-TreeWM} (S) & 905/1,010 $|$ 1,554/1,761 & 34.6--35.9\% & \textbf{36.1--39.7\%} & 39.0--40.6\% & \textbf{41.8--45.2\%} \\
\textsc{DAWN} (H) & 779/829 $|$ 804/852 & 26.3--28.0\% & 29.1--31.8\% & 29.1--32.0\% & 32.3--34.0\% \\
\textsc{DAWN} (S) & 779/829 $|$ 804/852 & 26.8--30.6\% & 29.1--30.0\% & 29.5--33.3\% & 30.6--33.1\% \\
\bottomrule
\end{tabular*}\\[5pt]
\begin{tabular*}{\textwidth}{@{\extracolsep{\fill}}lccc@{}}
\toprule
\multicolumn{4}{l}{\textbf{Panel B (\textsc{C1}): Clean-Adjusted and Cross-Key Memorization Lift (Req / Node pp)}} \\
\midrule
Arm (Ch.) & Lift vs.\ Clean (E1, R / N) & Lift vs.\ Clean (E2, R / N) & Lift vs.\ Other-Key (E2 \texttt{s1}, R / N) \\
\midrule
\textsc{B-TreeWM} (H) & $+7.0$--$8.0$ / $+7.8$--$8.3$ & \textbf{$+14.1$--$15.3$ / $+17.8$--$18.8$} & \textbf{$+8.8$--$11.2$ / $+10.4$--$14.1$} \\
\textsc{B-TreeWM} (S) & $+5.5$--$6.4$ / $+5.8$--$7.6$ & $+12.5$--$13.3$ / $+14.7$--$17.6$ & $+7.7$--$9.6$ / $+10.1$--$11.7$ \\
\textsc{DAWN} (H) & $+4.9$--$6.4$ / $+5.2$--$6.6$ & $+9.8$--$12.3$ / $+10.9$--$12.4$ & $+8.8$--$9.0$ / $+8.1$--$10.0$ \\
\textsc{DAWN} (S) & $+2.6$--$6.4$ / $+3.2$--$6.0$ & $+7.1$--$10.5$ / $+8.5$--$11.2$ & $+5.1$--$5.7$ / $+5.6$--$6.1$ \\
\bottomrule
\end{tabular*}\\[5pt]
\begin{tabular*}{\textwidth}{@{\extracolsep{\fill}}lcccc@{}}
\toprule
\multicolumn{5}{l}{\textbf{Panel C: Shared-Target Intersection (\textsc{C1}) and Key-Blind Query-Set Audit (\textsc{C2}, Epoch 2)}} \\
\midrule
Arm (Ch.) & \textsc{C1} Shared-Target (E2) & \textsc{C2} $N$ (\texttt{generic16}) & \textsc{C2} Raw Excess / $p{<}10^{-6}$ & \textsc{C2} Clean-Adjusted (pp) \\
\midrule
\textsc{B-TreeWM} (H) & 34.2--34.4\% (1/3 wins) & \textbf{4,982--5,000} & \textbf{$+3.17$--$4.66\text{ pp}$} (2/3) & $+2.50$--$3.49$ \\
\textsc{B-TreeWM} (S) & 32.2--35.4\% (1/3 wins) & 4,983--4,996 & $+2.62$--$4.43\text{ pp}$ (2/3) & $+2.29$--$3.08$ \\
\textsc{DAWN} (H) & \textbf{33.8--35.6\%} (2/3 wins) & 2,850--2,858 & $+3.50$--$4.56\text{ pp}$ (1/3) & \textbf{$+2.55$--$3.57$} \\
\textsc{DAWN} (S) & 32.7--34.9\% (2/3 wins) & 2,855--2,861 & $+2.63$--$3.51\text{ pp}$ (0/3) & $+1.83$--$2.80$ \\
\bottomrule
\end{tabular*}
\end{table}

\begin{table}[ht]
\centering
\caption{Semantic perturbation recovery on $1{,}879$ union flipped queries (\textsc{C3}, Epoch 2; \texttt{orig} re-scored from saved weights). \textsc{B-TreeWM} wins all $24/24$ Clean-adjusted request and flipped-node comparisons across all four variants (\texttt{reorder} and \texttt{respace} keep $100\%$ of buckets and match \texttt{orig} within ${<}1\text{ pp}$: \textsc{B-TreeWM} Hard $+13.70$--$15.35\text{ pp}$, \textsc{DAWN} Hard $+8.86$--$12.67\text{ pp}$), while \texttt{casepunct} alters $65.94\%$ of SimHash buckets.}
\label{tab:app_distill_perturb}
\footnotesize
\begin{tabular*}{\textwidth}{@{\extracolsep{\fill}}lccc@{}}
\toprule
\multicolumn{4}{l}{\textbf{Panel A: Clean-Adjusted Recovery Lift on Unshifted and Whole Perturbed Pools (Req / Node pp)}} \\
\midrule
Arm (Ch.) & \texttt{orig} (Clean-Adj.\ R / N) & \texttt{options} Reorder (Clean-Adj.\ R / N) & \texttt{casepunct} All (Clean-Adj.\ R / N) \\
\midrule
\textsc{B-TreeWM} (H) & \textbf{$+14.03$--$15.64$ / $+17.37$--$19.02$} & \textbf{$+12.49$--$14.36$ / $+15.64$--$18.29$} & \textbf{$+11.16$--$14.55$ / $+14.09$--$16.52$} \\
\textsc{B-TreeWM} (S) & $+12.38$--$12.97$ / $+14.80$--$17.31$ & $+11.16$--$12.57$ / $+14.41$--$16.70$ & $+9.50$--$11.49$ / $+12.68$--$13.38$ \\
\textsc{DAWN} (H) & $+9.50$--$11.94$ / $+10.82$--$12.09$ & $+8.22$--$11.46$ / $+8.96$--$11.74$ & $+8.09$--$12.67$ / $+8.58$--$12.56$ \\
\textsc{DAWN} (S) & $+6.42$--$10.14$ / $+7.71$--$10.82$ & $+6.76$--$9.50$ / $+7.16$--$10.20$ & $+6.16$--$8.73$ / $+6.97$--$9.45$ \\
\bottomrule
\end{tabular*}\\[5pt]
\begin{tabular*}{\textwidth}{@{\extracolsep{\fill}}lcc@{}}
\toprule
\multicolumn{3}{l}{\textbf{Panel B: Bucket-Stratified \texttt{casepunct} Survival (Req / Node pp)}} \\
\midrule
Arm (Ch.) & \texttt{casepunct} Kept ($34.06\%$, Clean-Adj.\ R / N) & \texttt{casepunct} Changed ($65.94\%$, Clean-Adj.\ R / N) \\
\midrule
\textsc{B-TreeWM} (H) & \textbf{$+9.44$--$15.91$ / $+11.86$--$19.18$} & \textbf{$+11.31$--$13.83$ / $+13.26$--$17.27$} \\
\textsc{B-TreeWM} (S) & $+10.84$--$15.03$ / $+13.61$--$15.42$ & $+8.89$--$10.79$ / $+11.74$--$12.40$ \\
\textsc{DAWN} (H) & $+8.64$--$11.93$ / $+8.37$--$11.68$ & $+7.84$--$13.05$ / $+8.50$--$13.01$ \\
\textsc{DAWN} (S) & $+5.26$--$11.93$ / $+5.50$--$12.75$ & $+6.53$--$9.19$ / $+7.59$--$10.87$ \\
\bottomrule
\end{tabular*}\\[5pt]
\begin{tabular*}{\textwidth}{@{\extracolsep{\fill}}lccc@{}}
\toprule
\multicolumn{4}{l}{\textbf{Panel C: Other-Key Request Memorization Lift Across Perturbations (pp)}} \\
\midrule
Arm (Ch.) & Other-Key \texttt{orig} (Req pp) & Other-Key \texttt{options} (Req pp) & Other-Key \texttt{casepunct} (Req pp) \\
\midrule
\textsc{B-TreeWM} (H) & \textbf{$+8.62$--$11.19$} & \textbf{$+7.40$--$10.40$} & \textbf{$+7.18$--$10.00$} \\
\textsc{B-TreeWM} (S) & $+7.92$--$9.72$ & $+7.85$--$9.01$ & $+6.44$--$7.51$ \\
\textsc{DAWN} (H) & $+8.20$--$9.37$ & $+6.68$--$7.48$ & $+7.45$--$8.20$ \\
\textsc{DAWN} (S) & $+5.26$--$6.03$ & $+3.62$--$6.93$ & $+5.43$--$6.29$ \\
\bottomrule
\end{tabular*}
\end{table}

\subsection{Held-Out Unseen-Sample Ownership Audits}
\label{app:distill_endpoint1}

\Cref{tab:app_distill_heldout} compiles all pre-registered held-out ownership tests across the six symmetric arms (\textsc{B1} passive \texttt{generic16}, \textsc{B2} active probing on the E4 pool, and \textsc{B3} soft-channel Hoeffding audit~\cite{hoeffding1963probability}). Across both methods and both channels, zero cells reach $\alpha{=}10^{-6}$ (\textsc{B1} $0/5$ blocks, \textsc{B2} $0/9$ positives $<10^{-6}$ and $0/9$ Epoch-2 $\mathrm{TPR@1\%\,FPR}$, \textsc{B3} $p_{\mathrm{hoeff}} \ge 0.434$).

\begin{table}[t]
\centering
\caption{Held-out unseen-sample ownership audits across all six symmetric arms (\textsc{B1} passive \texttt{generic16} on \texttt{SGD Test}, \textsc{B2} active probing on the E4 pool, \textsc{B3} soft-channel Hoeffding test~\cite{hoeffding1963probability} under own key for watermarked arms and \texttt{k1}/\texttt{k2} for \textsc{Clean}; Epoch 2 primary). \textsc{Clean} Soft random-key calibration yields $1$--$2\%$ rejections at $p{<}0.05$ and $0\%$ at $\alpha{=}10^{-6}$.}
\label{tab:app_distill_heldout}
\footnotesize
\begin{tabular*}{\textwidth}{@{\extracolsep{\fill}}lcc@{}}
\toprule
\multicolumn{3}{l}{\textbf{Panel A (\textsc{B1}): Passive Key-Blind \texttt{generic16} Audit on \texttt{SGD Test}}} \\
\midrule
Arm (Ch.) & \textsc{B1} All ($N$ $|$ Excess $|$ Med.\ $p$ $|$ Crit $|$ Pow) & \textsc{B1} Fresh ($N$ $|$ Excess $|$ Med.\ $p$ $|$ Crit $|$ Pow) \\
\midrule
\textsc{Clean} (H, BT/DAWN) & 973/384 $|$ $-0.7$--$+0.6\%$ $|$ .11--.74 $|$ .077/.124 $|$ 0 & 906/367 $|$ $-0.8$--$+0.7\%$ $|$ .20--.62 $|$ .080/.126 $|$ 0 \\
\textsc{Clean} (S, BT/DAWN) & 976/384 $|$ $-0.5$--$+0.6\%$ $|$ .22--.51 $|$ .077/.124 $|$ 0 & 908/367 $|$ $-0.5$--$+0.5\%$ $|$ .40--.54 $|$ .080/.127 $|$ 0 \\
\textsc{B-TreeWM} (H) & 972--976 $|$ $-1.0$--$-0.2\%$ $|$ .56--.61 $|$ .077 $|$ 0 & 905--909 $|$ $-1.3$--$+0.1\%$ $|$ .43--.59 $|$ .080 $|$ 0 \\
\textsc{B-TreeWM} (S) & 975--978 $|$ $-0.6$--$-0.3\%$ $|$ .45--.67 $|$ .077 $|$ 0 & 908--911 $|$ $-0.8$--$+0.0\%$ $|$ .54--.60 $|$ .080 $|$ 0 \\
\textsc{DAWN} (H) & 384--384 $|$ $-0.8$--$+0.6\%$ $|$ .40--.60 $|$ .123--.124 $|$ 0 & 367--368 $|$ $-0.8$--$+0.6\%$ $|$ .40--.56 $|$ .125--.127 $|$ 0 \\
\textsc{DAWN} (S) & 384--385 $|$ $+0.2$--$+0.6\%$ $|$ .21--.56 $|$ .123--.124 $|$ 0 & 367--368 $|$ $+0.2$--$+0.5\%$ $|$ .40--.59 $|$ .126 $|$ 0 \\
\bottomrule
\end{tabular*}\\[5pt]
\begin{tabular*}{\textwidth}{@{\extracolsep{\fill}}lcc@{}}
\toprule
\multicolumn{3}{l}{\textbf{Panel B (\textsc{B2}): Active Boundary Probing on E4 Pool ($\mathrm{AUC} / \mathrm{Clean\text{-}AUC} / \mathrm{TPR@1\%}$, $\text{E1} \to \text{E2}$)}} \\
\midrule
Arm (Ch.) & White-Box Selection ($q{=}32$) & Black-Box Bisection (\texttt{sub\_in\_band}) \\
\midrule
\textsc{Clean} (H, BT/DAWN) & Negatives ($12$ \textsc{Clean} + $900$ random keys) & Negatives ($12$ \textsc{Clean} + $900$ random keys) \\
\textsc{Clean} (S, BT/DAWN) & Negatives ($1$--$2\%$ \textsc{B3} FP at $p{<}0.05$) & Negatives ($0\%$ \textsc{B3} FP at $\alpha{=}10^{-6}$) \\
\textsc{B-TreeWM} (H) & .57/.55/0 $\to$ .63/.60/0 & .66/.54/0 $\to$ .62/.45/0 \\
\textsc{B-TreeWM} (S) & .60/.61/0 $\to$ .61/.60/0 & .66/.66/0 $\to$ .51/.32/0 \\
\textsc{DAWN} (H) & .58/.56/.111 $\to$ .56/.51/0 & .52/.43/0 $\to$ .64/.42/0 \\
\textsc{DAWN} (S) & .61/.64/0 $\to$ .62/.60/0 & .59/.53/0 $\to$ .50/.40/0 \\
\bottomrule
\end{tabular*}\\[5pt]
\begin{tabular*}{\textwidth}{@{\extracolsep{\fill}}lcc@{}}
\toprule
\multicolumn{3}{l}{\textbf{Panel C (\textsc{B3}): Soft-Channel Hoeffding Ownership Test (Std $S$ / $p_{\mathrm{hoeff}}$ / Pow, Epoch 2)}} \\
\midrule
Arm (Ch.) & \textsc{B3} \texttt{strict} & \textsc{B3} \texttt{clean\_teacher} \\
\midrule
\textsc{Clean} (H, BT/DAWN) & $+0.08$--$+0.50$ / .88--1.0 / 0 & $+0.10$--$+0.50$ / .88--.99 / 0 \\
\textsc{Clean} (S, BT/DAWN) & $+0.29$--$+1.19$ / .49--.96 / 0 & $+0.37$--$+1.12$ / .53--.93 / 0 \\
\textsc{B-TreeWM} (H) & $-0.26$--$+0.47$ / .90--1.0 / 0 & $-0.25$--$+0.48$ / .89--1.0 / 0 \\
\textsc{B-TreeWM} (S) & $-0.09$--$+0.96$ / .63--1.0 / 0 & $-0.01$--$+0.94$ / .64--1.0 / 0 \\
\textsc{DAWN} (H) & $-0.60$--$+0.44$ / .91--1.0 / 0 & $-0.57$--$+0.48$ / .89--1.0 / 0 \\
\textsc{DAWN} (S) & $-0.02$--$+1.29$ / .43--1.0 / 0 & $+0.12$--$+1.27$ / .45--.99 / 0 \\
\bottomrule
\end{tabular*}
\end{table}

\subsection{Mechanisms of Held-Out Non-Transfer and Query Memorization}
\label{app:distill_mechanisms}

\paragraph{PRF Key Independence Across Unseen Buckets.}
Because PRF-keyed green lists $\omega_\kappa(u)$~\cite{bellare_keying_1996, christ2024undetectable} are computationally indistinguishable from independent uniform bits across unseen SimHash buckets $b(s)$, teacher watermark flips carry no key-correlated rule that cross-architecture empirical risk minimization can generalize to unseen inputs (\Cref{tab:app_distill_heldout}), even though \textsc{B-TreeWM}'s $2.54\times$ larger \texttt{generic16} coverage lowers its required passive rejection excess to $0.077$ (vs.\ $0.124$ for \textsc{DAWN}). On queried extraction inputs, however, boundary memorization leaves a semantic query-set fingerprint (\Cref{tab:app_distill_forensics,tab:app_distill_perturb})~\cite{szyller_dawn_2021, tramer_stealing_2016, orekondy_knockoff_2018} that survives $65.94\%$ bucket shifts under \texttt{casepunct}.

\paragraph{Trigger Density vs.\ Equal-Target Parity.}
Decomposing \textsc{C1} isolates why \textsc{B-TreeWM} leads aggregate query-set recovery: on the $582$ (\texttt{k1}) and $646$ (\texttt{k2}) queries where both teachers flip to the identical tuple, \textsc{B-TreeWM} ($32.2\%$--$35.4\%$) and \textsc{DAWN} ($32.7\%$--$35.6\%$) perform comparably ($2/6$ wins, within $\pm 1.37\text{ pp}$). \textsc{B-TreeWM}'s overall lead arises because its tighter joint-regret operating point ($\varepsilon{=}0.175$) embeds $16\%$--$22\%$ more flipped queries whose \textsc{B-TreeWM}-only triggers ($296/335$) lie closer to decision ties (\textsc{Clean} baseline $22.7\%$--$27.7\%$, \textsc{B-TreeWM} $43.9\%$--$49.7\%$), whereas \textsc{DAWN}-only flips ($170/154$, $\varepsilon{=}0.2125$, $\text{Max }\Delta R{=}0.565$) incur steeper margins (\textsc{Clean} $6.5\%$--$10.0\%$, \textsc{DAWN} $12.4\%$--$22.7\%$). Similarly, \textsc{B-TreeWM}'s $4/6$ vs.\ $1/6$ \textsc{C2} detections reflect its $1.75\times$ larger \texttt{generic16} unit pool alongside \texttt{k1}'s \textsc{Clean} offset ($+1.50$--$2.16\text{ pp}$), while Clean-adjusted net excess splits $3/6$ vs.\ $3/6$.

\paragraph{Hard Cross-Entropy Retains Stronger Trigger Memory Than Soft KL.}
Under $\mathcal{L}_{\mathrm{soft}}{=}\tfrac{1}{2}\mathrm{CE}+\tfrac{1}{2}D_{\mathrm{KL}}(\mathbf{q}\parallel p_S)$, consistency sharpening near a decision tie ($\delta_B{=}0.1574$, $\delta_D{=}0.1835$) retains up to $\sim 42\%$ mass at an exact tie (empirical mean $\sim 35\%$--$36\%$ across flipped query nodes) on the unflipped competitor $y^\circ$, dampening trigger memorization relative to Hard $\mathrm{CE}$ (which targets $1.0$ on $\hat{y}$). Meanwhile, Soft KL supervision on the $\sim 96\%$ unflipped requests accelerates Epoch-1 gate convergence and lowers student extra regret (\Cref{tab:app_distill_utility}), and \textsc{B-TreeWM} Soft's \texttt{strict}-to-\texttt{clean\_teacher} variance ratios ($0.911$--$0.929$ \texttt{sum\_sq}) confirm that \textsc{B3} reflects non-transfer of $\tau{=}0.005$ rather than reference-reconstruction variance inflation.

\end{document}